\documentclass[11pt]{article}
\usepackage[margin=1in]{geometry}
\usepackage{amsmath,amssymb}
\usepackage{booktabs}
\usepackage{graphicx}
\usepackage{xcolor}
\usepackage[numbers]{natbib}
\usepackage[colorlinks=true,linkcolor=blue!50!black,citecolor=blue!50!black,urlcolor=blue!50!black]{hyperref}

\newcommand{\res}{R}
\title{Hard for Whom? How Hard Failure-Filtered Benchmarks Stay\\for Models Outside the Filter}
\author{Abhishek Anand\\Meta\\\texttt{abhianand@meta.com}}
\date{}

\begin{document}
\maketitle

\begin{abstract}
Hard benchmarks often keep problems reference models fail, which tests difficulty only for those models. We
estimate any model's accuracy on the set a multi-model failure filter keeps by replaying the filter over all attempt
choices, for seven open-weight models (four families, three related to Qwen) on 1,073 integer-key math
problems. At 8,192 tokens, on the set a single model keeps after four failed attempts, the filter model scores
3.9--6.8\% and the other six 7.8--42.7\% on average, mostly as they are stronger; the set stays near the filter model's
level mainly for models over ten points weaker (2--9\% on this pool; exploratory). For the strongest filter model the
gap is inconclusive at 8,192 tokens (1.6 [$-0.6$, 4.1]); across analyses (post hoc, overlapping, parse-sensitive), models within five
points weaker than one of the two strongest filter models outscored it by 4.6--9.5 points in five of six pairs,
but the one near the strongest model we ran, at 32,768 tokens, by only 2.4 [$-0.8$, 6.2]. Sets kept at 8,192 tokens by
long-reasoning models grow much easier at 32,768, so validate filters at the evaluation token budget. A Rasch model fitted
on other models predicts kept-set accuracy within about three points on average (leave-one-model-out), no
better than a constant for weaker models at 8,192 tokens, and, fitted only on models no stronger than the filter, overstates stronger ones. At equal kept shares (exploratory), choosing a two-model filter, versus a mix of chosen one-model filters, lowered held-out accuracy by about 1.5 points for kept sets of 15--20\% at 32,768 tokens (robust only at 20\%), by 0.6--1.5 at 25--35\% (point estimates) and not at 40\%; at 8,192 tokens it was within noise. Of four hypotheses written mid-generation (unregistered), H1 held on point
estimates, H2 and H3 held (H3 not stably once strength is matched) and H4 failed; sensitivity analyses largely agree.
\end{abstract}

\section{Introduction}

Hard benchmarks are often built by keeping the candidate problems that reference models fail. Humanity's Last
Exam tests candidate questions against frontier models and rejects those they answer correctly \citep{phan2025hle}, and
MathArena Apex keeps competition problems that no attempt solves when each is tested four times with a set of four
frontier models \citep{matharena2025apex}. When reference models sample their answers, a single failure is a noisy signal: the
reference model itself solves part of the kept set on fresh attempts, and this residual accuracy can be estimated
and controlled by requiring several failed attempts \citep{anand2026filter}.

A benchmark, however, is used to evaluate models other than the ones that built it. A problem that one model fails
may be easy for another, so a kept set can be much easier for a model outside the filter than the filter suggests.
That filtering against a model can hurt that model disproportionately has been noted qualitatively
\citep{phang2021adversarial}, and MathArena notes that its Apex problems were ``chosen precisely such that they are not
solved by some of these models'', advises against drawing conclusions from the ranking, and reports that the highest
score came from a model not used for selection \citep{matharena2025apex}. What a builder needs is quantitative: how hard does
a kept set stay for models that were not in the filter, and how should the filter be designed (how many reference
models, which ones, and how many attempts each) to keep it hard?

We answer these questions for filters built from sampled attempts. Our contributions are:
\begin{enumerate}
  \item An estimator of any model's accuracy on the set kept by a multi-model filter in which each filter model must
  fail a given number of sampled attempts: a ratio of U-statistics built from standard unbiased estimates, equal to pooled replay over all splits of the
  attempts (Section~\ref{sec:est}).
  \item Leave-one-model-out measurements on seven open-weight models from four families sharing 1,073 problems, with
  four hypotheses, weak tests, written before the analysis in a dated but unregistered plan whose timing rests on
  local records (Section~\ref{sec:setup}). Kept sets are much easier for stronger outsiders, usually easier for those of similar strength (measured for middling filter models), and stay near the filter model's own level mainly for clearly weaker models; a Rasch
  forecast of held-out accuracy is tested, including in the configuration a frontier builder faces
  (Section~\ref{sec:results}).
  \item Design comparisons at a fixed number of attempts, generated tokens and kept-set size: at a fixed number of attempts or tokens, extra filter models keep fewer problems and lower held-out accuracy, while at a fixed kept-set size they help much less (the comparisons do not decompose the effect). In an exploratory comparison of selection procedures at matched kept share, adopted during revision, choosing a two-model filter, versus a runnable mix of chosen one-model filters keeping the same share, lowers held-out accuracy by about 1.5 points for small kept sets
  (15--20\% of the pool; intervals simultaneous over the targets within a setting exclude zero at 20\%) at 32,768 tokens and is within noise at 8,192;
  the family effect is unstable across models, with only three same-family pairs among 21, and three of the four
  families share a developer or base models (Sections~\ref{sec:h2}, \ref{sec:h3}, \ref{sec:robust} and~\ref{sec:design}).
  \item Sensitivity analyses at a 32,768-token context, with the models' recommended decoding settings and on fresh
  random streams, which support these findings and show that a kept set built at one token budget can be much easier at a larger one, for long-reasoning filter models (up to ten times) and less so for held-out models (1.3--1.7 times) (Sections~\ref{sec:budget}--\ref{sec:rep}).
\end{enumerate}

\begin{center}
\fbox{\begin{minipage}{0.95\linewidth}\small
\textbf{For benchmark builders.} In our setting (8,192 tokens unless stated; the groupings are exploratory, and apart
from H1--H4 so are the results, Section~\ref{sec:setup}):
\begin{itemize}\setlength{\itemsep}{1pt}
\item \emph{A kept set is hard mainly for clearly weaker models.} After four failed attempts it stays near the filter
model's own accuracy (4--7\%) for models more than about ten points weaker (and for some closer models), which score
2--9\% on our pool; this level depends on the pool (20\% on MATH-500 alone) and on the problems no model solves (9--39\%
of each kept set). Models up to ten points weaker score
1.2--3.2 times the filter model's accuracy (0.9--2.6 at 32,768 with the eighth model), models within five points of
its strength 3.1--10.5 points more (three middling filter models at 8,192 tokens; 8--14 at 32,768), and stronger models more again
(Sections~\ref{sec:h1} and~\ref{sec:transfer}).
\item \emph{The strongest filter model is the least measured case.} The average held-out model's advantage over it is inconclusive at 8,192 tokens with four failed attempts (1.6 points [$-0.6$, 4.1]), small when the eighth model, Olmo-3.1-32B-Instruct, is also held out (2.7 [0.3, 5.2]), and 5.0 [2.3, 8.0] at 32,768 with seven models. Models up to five points weaker
than one of the two strongest filter models of an analysis scored 4.6--9.5 points more than it in five of six pairs
(stronger neighbors more, up to 21.6), but the one model within five points of the strongest model we ran
(Olmo-3.1-32B-Instruct, at 32,768 tokens) scored only 2.4 [$-0.8$, 6.2] more; these pairs overlap, were grouped after seeing the data, and some depend on answer parsing (Section~\ref{sec:h1}; Appendix~\ref{app:robust}).
\item \emph{Require several failed attempts.} After one or two, the kept set is weak evidence of difficulty even for
the filter model; more attempts lower nearly every model's accuracy on it, but require more generation and leave a smaller set (Section~\ref{sec:robust}).
\item \emph{Validate filters at the evaluation token budget}, especially with filter models that reason at length: the model
that built a set at 8,192 tokens solved up to ten times as much of it at 32,768, and two of the three long-reasoning
filter models then scored higher on their own set than the average outsider did (as did the 32B model, by 16 points).
When extra failed attempts at 8,192 tokens shrank the kept set to the size a 32,768-token filter keeps, that set was about as hard at 32,768 (Section~\ref{sec:budget}).
\item \emph{Extra filter models keep fewer problems; at an equal kept share they help much less.} At an equal kept-set size the strongest filter model was not always the best (a clear difference in one of the two pairs compared, where the weaker model also had more attempts, so strength and attempts are confounded). In an exploratory comparison of filter-selection procedures (split-sample, minimum-yield selection, adopted during revision), the chosen two-model filter, versus a runnable randomized mix of the chosen
one-model filters keeping the same scoring-half share, lowered held-out accuracy by about 1.5 points for kept sets of
15--20\% of the pool at 32,768 tokens (simulation-calibrated simultaneous intervals over the six targets within each
token budget and allocation exclude zero at 20\%) and by 0.6--1.5 points at 25--35\% (simultaneous intervals including zero
in some of these cells); no difference was shown at 40\% or at 8,192 tokens in this comparison, and we could not show that the token budget matters (Sections~\ref{sec:h2}, \ref{sec:robust} and~\ref{sec:design}).
\item \emph{Forecasts.} A Rasch model fitted on other models' results predicted a model's accuracy on a kept set from
its overall accuracy with a mean absolute error of about three points (largest 9.7; leave-one-model-out validation on the same models, of a predictor added after the planned analysis; no better than a constant for weaker models at 8,192 tokens), without calibrated prediction intervals;
fitted only on models no stronger than the filter model, as for a frontier benchmark, it overstated stronger models'
accuracy by 4--8 points on average unless the filter model's filtering outcomes entered the fit, and with them
under-predicted the strongest held-out model by 1--9 points with eight models at 32,768 tokens; both results move
with the penalty (10--15 pairs; Section~\ref{sec:transfer}).
\end{itemize}
\end{minipage}}
\end{center}

\paragraph{Relation to prior work.} \citet{anand2026filter} studies a single filter model's own residual accuracy: it estimates it with unbiased pass@$k$
estimates, shows that one failed attempt leaves much of the kept set solvable by the filter model, recommends several
failed attempts, and shows that a set kept at one token budget is easier at a larger one for the filter model. It also
reports cross-model residual accuracies for a few pairs of filter and evaluated models and
one joint filter of two models. This paper adds the estimator for any multi-model filter and any evaluated model, a
leave-one-model-out study of transfer to models outside the filter across seven (and eight) models with hypotheses written down in advance in an unregistered plan, the transfer curve and its Rasch predictor, the design comparisons at equal attempts, equal
kept-set size and equal generated-token count, the role of family diversity, and the token budget, decoding and replication checks for
held-out models.

\section{Estimating held-out residual accuracy}
\label{sec:est}

Each candidate problem $i$ has a solve rate $p_{ij}$ for each model $j$: the probability that one sampled attempt
by model $j$, under fixed decoding settings, prompt and token budget, is scored correct: it finishes within the token budget and
its last boxed answer, as our integer parser reads it, matches the published key (so $p_{ij}$ measures agreement with the
key, including the few keys our audit classified as wrong or invalid, Section~\ref{sec:setup}). A filter
$F = \{(j, n_j)\}$ keeps a problem if all $n_j$ attempts of every filter model $j$ fail. The residual accuracy of a
model $h$ on the kept set is its expected accuracy there,
\begin{equation}
  \res_h(F) \;=\; \frac{\mathbb{E}\!\left[p_h \prod_{j \in F} (1-p_j)^{n_j}\right]}
  {\mathbb{E}\!\left[\prod_{j \in F} (1-p_j)^{n_j}\right]},
  \label{eq:res}
\end{equation}
where the expectation is over problems like those in the pool (the pool is treated as a sample of them). For a single filter model and $h$ equal to it, this is the
residual accuracy of \citet{anand2026filter}; for $h$ outside $F$ we call it the \emph{held-out residual accuracy}.

We assume that, given a problem, attempts are independent within and across models (Appendix~\ref{app:rep} checks
the shared random streams across models). For model $j$ with $K_j$ attempts and $s_{ij}$
successes on problem $i$, let $\hat u_{ij}(n) = \binom{K_j-s_{ij}}{n}/\binom{K_j}{n}$, the probability that $n$
attempts drawn without replacement from the stored $K_j$ are all wrong. Averaged over the draw of attempts, which
are independent and identically distributed given the problem, it equals the probability that $n$ fresh attempts all
fail, so $\mathbb{E}[\hat u_{ij}(n) \mid p_{ij}] = (1-p_{ij})^n$ for $n \le K_j$: the classical unbiased estimator of
$(1-p)^n$ \citep{lehmann1998tpe}, a U-statistic \citep{hoeffding1948class}. Because models' attempts are independent
given the problem, $\prod_{j \in F} \hat u_{ij}(n_j)$ is unbiased for the problem's keep probability
$\prod_{j \in F}(1-p_{ij})^{n_j}$, and multiplying by $s_{ih}/K_h$ for $h$ outside $F$ gives an unbiased estimate of
the numerator term. For $h$ inside $F$, the estimand is $h$'s accuracy on fresh attempts, and its factor is replaced by
$\hat u_{ih}(n_h)\, s_{ih}/(K_h - n_h)$: this averages, over every choice of $n_h$ filter attempts, the indicator that
they all fail times the accuracy of the remaining $K_h - n_h$ attempts, and so is unbiased for $p_{ih}(1-p_{ih})^{n_h}$
(this needs $n_h < K_h$). The estimate $\hat\res_h(F)$ is the ratio of the summed numerator terms to the summed keep
probabilities. Each sum is unbiased; the ratio is consistent as the number of problems grows (we treat the pool as a
sample of problems like it, which is what the bootstrap below assumes, and the attempts of different problems as
independent, an approximation, since every problem's request uses the same seeds; Appendix~\ref{app:impl}) but, like any ratio estimator, not exactly
unbiased \citep{cochran1977sampling}. It equals the total held-out accuracy over kept problems divided by the number kept, each averaged over every
choice of filter attempts on the stored data (all-splits replay; Appendix~\ref{app:sim} checks this against exhaustive
enumeration). The estimand is a ratio of expectations over problems and filter draws: the
expected total accuracy of $h$ over kept problems divided by the expected number kept, a size-weighted average that
can differ from the expected accuracy of a single kept set. It is also not the accuracy on the one kept set a single
draw of filter attempts produces, which varies around it (Appendix~\ref{app:robust} reports how much). In a simulation calibrated to our data
(Appendix~\ref{app:sim}), the bias is below 0.2 points and the coverage of nominal 95\% intervals 89.7--96\%, so intervals whose end lies
near zero are borderline. The paper reports more than 100 intervals, unadjusted for multiplicity except where stated, so
a few would exclude zero by chance alone at the nominal level; a single exclusion should be read in that light. Intervals are percentile bootstraps over problems from the pooled mixture of sources (resample counts and a
stratified check in Appendix~\ref{app:impl}). They describe uncertainty over problems for the models studied, not over the choice
of models; Appendix~\ref{app:robust} reports how the main results change when each model is dropped in turn.

\section{Setup}
\label{sec:setup}

\paragraph{Models.} Seven open-weight models from four families (Table~\ref{tab:models}):
Qwen2.5-1.5B-Instruct and Qwen2.5-7B-Instruct \citep{qwen25}; Qwen3-1.7B in thinking mode and
Qwen3-4B-Instruct-2507 \citep{yang2025qwen3}; DeepSeek-R1-Distill-Qwen-1.5B and -7B \citep{deepseek2025r1}; and
Olmo-3-7B-Instruct \citep{olmo2025olmo3}. Qwen2.5 and Qwen3 come from one developer, and the R1-Distill models are fine-tuned from Qwen2.5-Math base models, so
three of the four families share a developer or base models and Olmo~3 is the only fully separate family.

\paragraph{Problems.} All 313 MATH-500 problems \citep{hendrycks2021math,lightman2023verify} whose answer string parses as an integer under our rule (one of them, the pair ``$-2,1$'', is wrongly admitted as $-21$), the
30 problems each of AIME 2025 \citep{aime25} and AIME 2026 (the latter from MathArena \citep{balunovic2025matharena,dekoninck2026matharena}), and 700
problems of DAPO-Math-17k \citep{yu2025dapo}, deduplicated by exact text within itself and against the other sources
(five DAPO pairs that differ only in spacing or punctuation remain; dropping one of each changes H1 differences and the H2 and H3 estimates by less than 0.1 points, and residual accuracies of single-model filters with four failed attempts by at most 0.24 points)
and then shuffled (Appendix~\ref{app:impl}): 1,073 problems in all. All scoring keys are parsed as integers, so answers are compared exactly with the keys. We checked the 112 keys of
the 56 problems no model solves and the 56 solved by only 1--5 of the $7 \times 16 = 112$ attempts per problem at 8k (8,192 tokens; 32k denotes 32,768), which make up 17--68\% of the
single-model kept sets: by our checks, 21 are invalid or ambiguous (six wrong, twelve without a single integer answer as stated, three admitting more
than one), and one non-integer MATH-500 key, found separately, is parsed as an integer; dropping these 22, or
correcting the six wrong keys and dropping the other 16, leaves H1--H4 and the predictors' errors in place and raises the transfer bands by at most 2.7 points, since mostly
hard problems are removed (Appendix~\ref{app:robust}). We keep the pool as collected as the primary analysis, for two reasons: the hypotheses
were fixed on it, and the audit, targeted at the problems models fail, removes only hard problems, so the audited pool
is not a neutral replacement (960 keys remain unaudited); it is what a builder scoring against the published keys
would measure. Table~\ref{tab:audit} reports the main results on both pools side by side.

\paragraph{Protocol.} Every model receives the same single user message, ``Solve the following problem. Put the final
answer in \verb|\boxed{}|.'' followed by a blank line and the problem, in the model's chat template with no system prompt of our own (templates that insert a default one, as the
Qwen2.5 and Olmo templates do, keep it), temperature 0.6 with no nucleus or top-k truncation, an 8,192-token budget and 16 attempts per
problem (one protocol for all models, so that models share the instruction and sampling settings, each in its native chat
template and mode; the token budget counts generated
tokens, whereas the 32k token budget of Section~\ref{sec:budget} counts the whole context, prompt included), generated with vLLM 0.33.0 \citep{kwon2023vllm}. The answer is the content of the last \verb|\boxed{}| of a finished
attempt, which must parse as an integer (otherwise the attempt fails; Appendix~\ref{app:impl}); an attempt that reaches the token budget counts as a failure, as it does in a filter. A lenient re-parse of boxed
answers (stripping units, degree, percent and dollar signs, and ``$x=$'') turns 0--145 of each model's 17,168
attempts from wrong to correct (at most 0.84\%, for R1-Distill-Qwen-7B); results below use strict parsing, and
Appendix~\ref{app:robust} notes where lenient parsing matters. Hugging Face model revisions are pinned and recorded with every run (Appendix~\ref{app:revs}). All attempts were generated for this study; none are reused from \citet{anand2026filter}. For the token-budget
sensitivity analysis (Section~\ref{sec:budget}), every attempt that reached the 8,192-token budget was continued, with
the same temperature, until it finished or the context reached 32,768 tokens (Appendix~\ref{app:impl}).

\paragraph{Hypotheses written down in advance.} We wrote four hypotheses and their tests in a dated plan after
generation had started on the first model but before any output had been copied off the generation machine or
inspected (only a progress count had been seen), and before any analysis. The plan was not deposited in a public registry, so this timing rests on local
file timestamps, which alone cannot order the plan and the first output (Appendix~\ref{app:impl}, Plans, explains
why and gives the plan's erratum). The hypotheses were not formed blind:
\citet{anand2026filter} had studied five of the eight models in this paper (including the extension of Section~\ref{sec:olmo32}) with the same prompt and temperature on an overlapping
problem pool and reported cross-model results for three of them, which motivated H1, so its direction was anticipated
(478 of our 1,073 problems were in its
pools). Everything not listed here (the transfer curve, the
Rasch predictor, the equal-yield and token-count comparisons, the family regressions, the matching tolerance of H3, and
the 32k, decoding, replication and eighth-model analyses) was added afterwards and is exploratory with respect to
H1--H4; the decoding and replication checks had their own predictions, written before their runs
(Sections~\ref{sec:decoding} and~\ref{sec:rep}). Intervals are not adjusted for multiple comparisons, except the simultaneous intervals of Table~\ref{tab:matched}. The hypotheses:
\textbf{H1} for each single-model filter with four attempts, the mean held-out residual accuracy exceeds the filter
model's own, for all seven filter models;
\textbf{H2} at a total of eight attempts, two filter models with four attempts each give a lower mean held-out residual
accuracy than one model with eight (averaged over the two single-model filters of each pair and over all 21 pairs,
on the models outside the pair), with a bootstrap interval excluding zero;
\textbf{H3} for each of the three same-family pairs, the cross-family pair (disjoint from it) with the closest summed
accuracy gives a lower mean held-out residual accuracy on the models outside both pairs, averaged over the three
comparisons, with an interval excluding zero;
\textbf{H4} under the single-model filter with the lowest mean held-out residual accuracy, the held-out models'
residual accuracy rises with their overall accuracy, with Spearman $\rho \ge 0.7$. With six held-out models this
threshold is a weak test (a one-sided 5\% significance cutoff would be about 0.83). All four were fixed for the
8,192-token protocol; Section~\ref{sec:budget} applies the same tests at 32,768 tokens as a sensitivity analysis. The plan
also listed Olmo-3.1-32B-Instruct \citep{olmo2025olmo3} as optional; we added it afterwards as an extension (Section~\ref{sec:olmo32}).

\begin{table}[t]
\centering
\small
\begin{tabular}{lcccccc}
\toprule
Model & accuracy & MATH-500 & AIME & DAPO & truncated & never solved \\
\midrule
Qwen2.5-1.5B-Instruct & 0.244 & 0.58 & 0.01 & 0.11 & 4.3\% & 45\% \\
Qwen2.5-7B-Instruct & 0.440 & 0.79 & 0.07 & 0.32 & 0.5\% & 29\% \\
Qwen3-1.7B (thinking) & 0.472 & 0.82 & 0.14 & 0.35 & 50.0\% & 32\% \\
R1-Distill-Qwen-1.5B & 0.485 & 0.79 & 0.16 & 0.38 & 41.6\% & 23\% \\
R1-Distill-Qwen-7B & 0.652 & 0.88 & 0.32 & 0.58 & 27.5\% & 14\% \\
Olmo-3-7B-Instruct & 0.706 & 0.92 & 0.35 & 0.64 & 14.0\% & 12\% \\
Qwen3-4B-Instruct-2507 & 0.773 & 0.94 & 0.47 & 0.72 & 10.7\% & 9\% \\
\bottomrule
\end{tabular}
\caption{Models, ordered by overall accuracy on the 1,073 problems (16 attempts each, 8,192 tokens). AIME pools
2025 and 2026. ``Truncated'' is the share of attempts that hit the token budget; ``never solved'' is the share of problems
with no correct attempt in 16. Values are rounded half up (the DAPO accuracies of Qwen3-1.7B and Qwen2.5-7B-Instruct are exactly 0.345 and 0.315). All models use one common user prompt and sampler settings (Section~\ref{sec:setup}; each model's own chat template), not their developers'
recommended settings (Section~\ref{sec:decoding} checks those), so accuracies are not comparable to reported scores.}
\label{tab:models}
\end{table}

\section{Results}
\label{sec:results}

\subsection{Kept sets are much easier for most outsiders}
\label{sec:h1}

\begin{figure}[t]
\centering
\includegraphics[width=0.62\linewidth]{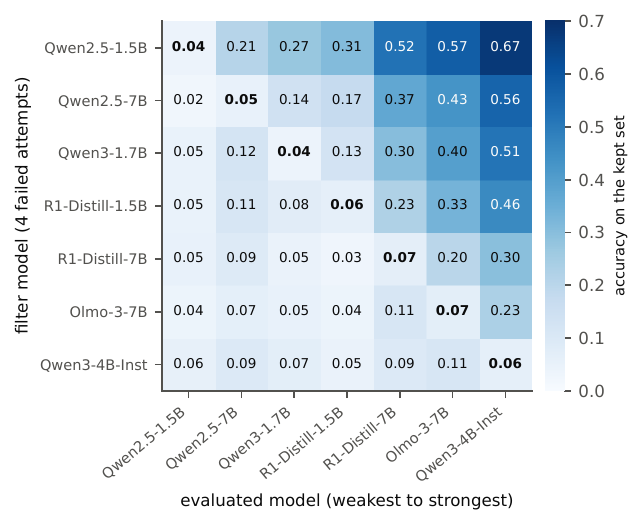}
\caption{Accuracy of each evaluated model (columns) on the set kept by each single-model filter (rows) after four
failed attempts (all-splits estimates). Diagonal, in bold: the filter model itself. Models are ordered from weakest
to strongest.}
\label{fig:matrix}
\end{figure}

Figure~\ref{fig:matrix} shows every single-model filter with four failed attempts. Each filter model scores
3.9--6.8\% on its own kept set, while the other six models score 7.8--42.7\% on average, so H1's point-sign criterion holds for all seven
filter models. The difference (mean held-out minus own) has a 95\% interval above zero for six of the seven; for
Qwen3-4B-Instruct-2507, the strongest model, it is 1.6 points [$-0.6$, 4.1]. The gap depends on who built the set: on
the set kept by Qwen2.5-1.5B-Instruct, the six other models average 42.7\%, and Qwen3-4B-Instruct-2507 scores 67.5\%;
on the set kept by Qwen3-4B-Instruct-2507, the others average 7.8\%, against 6.2\% for the filter model itself.

H1 as specified compares the filter model with the average held-out model, which is nearly automatic for weak filter
models, whose held-out models are mostly stronger; for the strongest filter model, the case that matters for frontier
benchmarks, the difference cannot be distinguished from zero at 8k (1.6 points [$-0.6$, 4.1]), though it can at 32k
(5.0 [2.3, 8.0]); with the eighth, larger model as the filter it cannot at either token budget (1.5 [$-0.2$, 3.3] and
$-0.3$ [$-3.3$, 2.9]; Section~\ref{sec:olmo32}), though that model is the strongest only at 32k: at 8k the strongest
is still Qwen3-4B-Instruct-2507, whose difference in the eight-model analysis is 2.7 points [0.3, 5.2]. The more informative contrast is with a held-out model
as strong as the filter model. Measured directly, the held-out models within five points of each filter model's
accuracy (an absolute difference in overall accuracy of at most five points, on unrounded accuracies; a grouping
chosen after seeing the data) score, on average, 3--14 points more than the filter model (3.1--10.5 at 8k, 7.6--14.1
at 32k; individual pairs 1.5--12.2 and 4.6--15.4, each pair's interval above zero except Qwen3-1.7B held out from
R1-Distill-Qwen-1.5B at 8k, 1.5 points [$-0.2$, 3.2]), every average's interval above zero with the models within five points held
fixed (smallest: R1-Distill-Qwen-1.5B as a filter at 8k, 3.1 points [1.7, 4.8]; re-selecting the models in each
resample, which makes the statistic discontinuous, gives [0.1, 4.8], borderline given the simulated coverage; 2,000
resamples). These measurements come from middling filter models: at 8k the three filter models with such a neighbor
have accuracies of 44--49\%, and two of them truncate 42--50\% of their attempts. For the strongest filter models,
take every pair within five points whose filter model is one of the two strongest models of an analysis (seven or
eight models, 8k or 32k): there are nine contrasts (one per pair and token budget) across seven directed model pairs. These nine come from four analyses that share data (two pairs appear at both token budgets), so
they are not independent; all nine are listed in Appendix~\ref{app:robust} (Strongest-filter neighbors). Eight of
the nine intervals lie above zero (4.6--21.6 points), though the largest values come from neighbors stronger than the
filter model; for the other five neighbors, up to five points weaker, the values are 4.6--9.5 points (two of them sensitive to answer parsing and a third leaving the five-point window under lenient parsing; Appendix~\ref{app:robust}). The exception,
also a weaker-neighbor pair, has the strongest model of all as its filter model: at 32k the one model within five points of Olmo-3.1-32B-Instruct scores only 2.4 points [$-0.8$, 6.2]
more on its kept set (4.0 [$-0.5$, 8.8] when every model's attempts are fresh; Appendix~\ref{app:olmo32}). The
five-point cut is also knife-edge at both ends (Appendix~\ref{app:robust}). Model-based references fill in the missing pairs but do not
replace them: the transfer curve of Section~\ref{sec:transfer} at a gap of zero (fitted without the filter model's
pairs) puts a model as strong as the filter model 5--10 points above the filter model's own residual accuracy at 8k
and 8--14 at 32k (Olmo-3.1-32B-Instruct, in the eight-model analysis: 6.0 and 8.0), and the Rasch model, with ability
set to the filter model's accuracy, 3--19 points. Their intervals lie above zero but are conditional on the fitted
model and leave out extrapolation error, which is largest for the strongest filter models: for Olmo-3.1-32B-Instruct at
32k the two references, 8.0 and 10.9 points, exceed the measured 2.4, and the Rasch model overstates accuracy for models
within 15 points of the filter model's accuracy (see below). A kept set is therefore hardest for its own filter model
mainly relative to models of similar strength, by an amount we measure for middling filter models and find to be
4.6--9.5 points in five of six weaker-neighbor pairs whose filter model is one of the two strongest (all three
stronger-neighbor pairs positive, up to 21.6), but small and uncertain for the strongest model we ran, an interval that overlaps the bottom of
that range; relative to the average held-out model, this depends on the mix of models.

\subsection{A kept set stays hard for models clearly weaker than the filter model}
\label{sec:transfer}

\begin{figure}[t]
\centering
\includegraphics[width=0.55\linewidth]{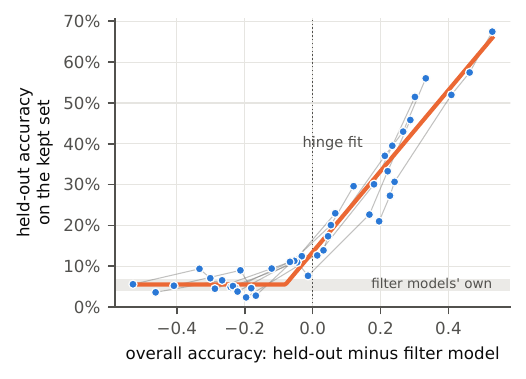}
\caption{Held-out accuracy on the kept set against the difference in overall accuracy between the held-out model and
the filter model, for all 42 pairs of a single-model filter (four failed attempts) and a held-out model. Thick line: hinge
fit (exploratory). Thin lines join the six held-out models of each filter model, whose pairs are not independent; the
shaded band spans the filter models' own residual accuracies.}
\label{fig:transfer}
\end{figure}

Figure~\ref{fig:transfer} plots the held-out residual accuracy for all 42 pairs of filter and held-out model against
the difference in their overall accuracies. When the held-out model is weaker than the filter model, its accuracy on the
kept set stays low: the 21 such pairs score 2.4--12.5\% (mean 6.8\%), not far above the filter models' own 3.9--6.8\%. This
level is held mainly by the 16 pairs more than ten points weaker (2.4--9.4\%, mean 5.6\%; a grouping chosen after seeing the data); the five pairs up to ten
points weaker score 7.7--12.5\% (mean 10.7\%; six pairs, 13.1--17.6\%, at 32k), 1.2--3.2 times the filter model's own accuracy
(1.5--2.6 at 32k). These ratios divide by own accuracies of only 3.9--6.8\% (6.7--8.8\% at 32k), so they are
imprecise; the largest, 3.2, divides by Qwen3-1.7B's 3.9\%, which truncation holds down (Section~\ref{sec:budget}).
This band overlaps the within-five band of Section~\ref{sec:h1}: three of its five pairs (Qwen3-1.7B on the set kept
by R1-Distill-Qwen-1.5B, and Qwen2.5-7B-Instruct on the sets kept by Qwen3-1.7B and R1-Distill-Qwen-1.5B) are in
both, as are four of the six at 32k, so the two bands are not separate evidence. Strength is measured at the
filtering token budget, where truncation holds three models down (Qwen3-1.7B is 1.4 points below R1-Distill-Qwen-1.5B at 8k
and 13.5 points above it at 32k), so at 8k ``weaker'' partly means limited by the token budget. The level of the 16 pairs depends on the pool: on
MATH-500 alone they score 19.9\% on average (6.1--40.8\%; the single-model kept sets there have only 9--77
problems), on DAPO 5.3\%. Problems that no model solved in 16 attempts, on which every model's estimated accuracy is
therefore zero, make up 8.6--38.5\% of the single-model kept sets (most for the strongest filter models) but only 0.6\% of
MATH-500, so they are one source of the low level, not the only one; without them the 16 pairs score 2.7--15.3\% (mean
8.0\%) and the filter models 4.4--10.1\% (Appendix~\ref{app:robust}).
Relative to their own overall accuracy, weaker models keep 6--28\% of it on the kept set (mean 16\%), against 8--17\%
(mean 11\%) for the filter model and 26--87\% (mean 53\%) for stronger models, so the set is hard for weaker models
chiefly in absolute terms. When the
held-out model is stronger, its accuracy on the kept set rises steeply with the gap. As a description, a hinge fit,
flat at 5.5\% and rising with slope 0.99 beyond a gap of $-0.08$, predicts the held-out residual accuracy of each model when all pairs
involving that model are left out of the fit with a mean absolute error of 4.1 points (maximum 12.5), against 7.3
(maximum 23.1) for a straight line; the error is largest for the strongest model, Qwen3-4B-Instruct-2507 (7.7), the
case in which the fit extrapolates. The hinge shape was chosen after seeing interim results from five of the seven
models (so this is exploratory validation and its leave-one-model-out errors are optimistic), smooth convex curves describe the
data as well (3.6--3.8 points), and the knot is weakly identified, so we use the hinge as a description, not as a
model (Appendix~\ref{app:impl}, Curve alternatives). A one-dimensional item-response model is consistent with the curve and
predicts better, though it uses more information than the curves: item-level results of the five other models,
and the filter model's per-problem attempts, which weight the kept set.
For each pair of filter model $j$ and held-out model $h$, we fit a Rasch model \citep{rasch1960probabilistic}, $p_{im} = \sigma(\theta_m - b_i)$, by
penalized maximum likelihood (ridge penalty 0.05 on all parameters, fixed when the predictor was written) on the
five other models only, so the filter's own failures do not enter the item
difficulties $b_i$ (with so few models the difficulties are incidental parameters, not consistently estimated
\citep{neyman1948consistent}; the penalty regularizes them; for problems that none of the five solves, the likelihood indicates high difficulty and the penalty keeps the estimate finite and largely sets it); set $\theta_h$ so that $h$'s mean predicted accuracy equals its overall accuracy (the only
information about $h$, as for the hinge); and average $\sigma(\theta_h - b_i)$ over $j$'s kept set. This predicts the
held-out residual accuracy with a mean absolute error of 2.8 points (maximum 9.7), 3.3 for held-out models weaker than
the filter model (where a constant, the mean of the other weaker pairs with the held-out model's pairs left out, does
about as well at 8k, 3.1, though not at 32k, 5.1 against 3.2) and 2.2 for stronger ones; its advantage over the hinge, 1.4 points, is 1.5 jackknife standard errors
over models (0.6 at 32k; Table~\ref{tab:summary}), and every drop-one value favors the Rasch model or ties
it ($-1.7$ to $-0.7$ at 8k, $-1.4$ to $0.0$ at 32k), but the advantage is small against model-level uncertainty. The prediction is robust to the penalty, the prior on the difficulties and the number of iterations, and to setting
$\theta_h$ from problems disjoint from the ones it predicts (3.0 points), and two simpler item-level baselines do worse
(3.8 and 7.5 points; Appendix~\ref{app:robust}). The Rasch model also predicts
held-out accuracy on the sets kept by two-model filters with four attempts each (105 cases) with an error of 2.8
points (2.5 at 32k; largest 14.6 at 8k). For single-model sets, its advantage comes from held-out models much stronger than the filter model (bands of 15 points, chosen after the
first analysis): for gaps above 15
points its error is 1.9 points against the transfer curve's 5.9 (1.6 against 5.0 at 32k), but within 15 points of
the filter model's accuracy it over-predicts by 3.0 points on average (2.8 at 32k) and is no more accurate than the
curve (3.7 against 3.7; 3.1 against 2.7 at 32k), with its largest errors among the strongest models (up to 9.7
points, for Olmo-3-7B-Instruct on the set kept by Qwen3-4B-Instruct-2507). This is consistent with a failure filter keeping problems that are
difficult on a scale shared across models; the largest error, Olmo-3-7B-Instruct on the set kept by
Qwen3-4B-Instruct-2507 (11.1\% observed, 20.7\% predicted), points to errors shared beyond that scale.

A builder of a frontier benchmark has no models stronger than the filter model to put in the difficulty fit, whereas
the pairs with gaps above 15 points all have one of the four weakest filter models at 8k or of the three weakest at
32k, so the roughly two-point forecast error there is shown only on large, moderately hard sets. To emulate that case we refit the
difficulties only on the other models no stronger than the filter model and predict every held-out model stronger
than it (details in Appendix~\ref{app:robust}, Frontier forecast). With the penalty fixed when the predictor was
written, the forecast then overstates their accuracy by 4.8 points on average at 8k and by 8.0 at 32k (10 pairs each,
all over-predicted). Adding the filter model's four filtering outcomes, which a builder has, to the fit removes most of
the over-prediction on average (mean errors $+0.9$ and $+0.5$ points), but with eight models at 32k all five forecasts
for the strongest held-out model, Olmo-3.1-32B-Instruct, fall short of the observed accuracy, by 1.2--8.8 points, and
both results move with the penalty. This is an exploratory check on 10--15 pairs from four or five filter models, its
error depends on these choices, the fits use only two to six models, and it predicts accuracy given a model's
overall accuracy, not when such models will appear.

Post hoc, the hinge is consistent with H4's failure: the best single-model filter is the strongest model,
Qwen3-4B-Instruct-2507, so the held-out models lie on or near the flat part, where residual accuracy depends little on
overall accuracy (Spearman $\rho = 0.60$, below the threshold of 0.7 fixed in advance; Olmo-3-7B-Instruct, the closest
in strength, lies just past the hinge at 11.1\%). With six held-out models, single rank swaps move the correlation a
lot (swapping the two lowest kept-set values, R1-Distill-Qwen-1.5B's 4.5\% and Qwen2.5-1.5B-Instruct's 5.6\%, would give 0.77), and the verdict depends on the
choice of best filter: with the second-best, Olmo-3-7B-Instruct (mean held-out residual 8.9\% against 7.8\%), $\rho$
is 0.77, above the threshold.

\subsection{Several filter models or more attempts?}
\label{sec:h2}

At a total of eight failed attempts, splitting them as four each over two filter models lowers the mean held-out
residual accuracy by 6.2 points [5.7, 6.7] relative to eight attempts by one of the two models, averaged over all 21
pairs, so H2 holds. This reduction comes mainly from keeping fewer problems: two models with four attempts each keep 20\% of the
pool on average, one model with eight keeps 28\% (Table~\ref{tab:split}; its averages are over every model outside
each filter, and its difference at $T = 8$, 6.2 points before rounding, equals H2's estimate, because averaging over pairs weights every
outside model equally). To compare filters at the same yield without selecting on the evaluated model, we take each model in turn as the
held-out model $h$ and, for each target share of the pool, choose the filter (from the other six models, with 1--15
attempts per filter model, either the same number for both models of a two-model filter, ``equal attempts'', or any
combination, ``any split'') whose kept set is hardest for the remaining held-out models (those outside both the filter
and $h$) while keeping at least that share, then score it on $h$. What this evaluates is a selection procedure (a
leave-one-model-out evaluation of the procedure, not of one filter a builder would deploy), not the effect of adding
a model to a fixed filter. Chosen and scored on the same problems, the selected filters borrow noise from the problems
they are scored on, and percentile intervals for a selected filter are unreliable (the full-sample comparison of Appendices~\ref{app:design} and~\ref{app:robust} finds no reliable difference at 8k, $-0.7$ to $+1.7$ points, and one of twelve intervals excluding zero at 32k). We rest the conclusion on a split-sample procedure: choose each filter on a random half of the problems, score it on the
other half, and average over 1,000 halvings; the interval bootstraps the whole procedure (1,000 resamples of problems,
each averaging 200 halvings, every copy of a resampled problem kept on one side; Appendix~\ref{app:robust}). The size
constraint applies to the half on which filters are chosen, so the selected filters can keep different shares of the
half on which they are scored, and because smaller kept sets tend to be harder, yield differences can confound the
comparison. We therefore compare at matched scoring-half share. For each held-out model and halving, single-model filters are also
chosen on the selection half at every target from 10\% to 50\% in steps of one point, and the reference is the
randomized mixture of the two of them whose scoring-half shares bracket the two-model filter's share, mixed so as to
keep that share (Appendix~\ref{app:impl}). The mixture is a filter a builder could run (keep each problem by one of the
two filters, chosen at random, with probabilities in $[0, 1]$), and its residual accuracy is the pooled ratio of
Section~\ref{sec:est}. A held-out model whose two-model share lies outside the fine-grid range is left out of that
halving's average; this happens mostly at 35--40\% at 32k (6.4 and 5.1 of seven models contribute on average, and
Qwen2.5-1.5B-Instruct never at 40\%), and at 8k in at most 4\% of halvings for one model. An earlier reference that mixed only the six chosen filters sometimes extrapolated
(Appendix~\ref{app:design}). Table~\ref{tab:matched} gives the results, with percentile intervals and with simultaneous intervals over
the six targets whose critical value is calibrated in simulation (Appendix~\ref{app:sim}). At 8k the matched
differences are $-0.8$ to $+0.3$ points with any split and $-0.4$ to $+0.4$ with equal attempts, and no interval,
percentile or simultaneous, excludes zero; the simulation calibrated to the 8k data has expected differences of $-1.2$ to $-0.8$ points at 15--35\% with any split and of $-1.0$ to $-0.7$ at 15--30\% ($-0.2$ at 35\%) with equal attempts. The simultaneous intervals include these values except at 30\% with equal attempts (only just), and the percentile intervals exclude them at 30\% with any split and at 25--35\% with equal attempts (at 35\% only just): at 15--20\% these intervals have limited power against effects of that size, while at 25--35\%, mainly with equal attempts, the data point to a smaller effect than the simulation's, so the calibrating truth does not reproduce the observed 8k contrast and the calibrated critical values are approximate at 8k. At 32k the chosen two-model filter leaves held-out accuracy 1.4--1.5 points
lower at 15\% and 20\% with either allocation, lower for every held-out model at both targets ($-0.5$ to $-2.4$
points); 0.6--1.5 points lower at 25--35\%, where at 25\% the three strongest held-out models favor the single-model
mixture; and 1.0--1.4 points higher at 40\% on about five held-out models, with intervals including zero.
Simultaneous intervals (over the six targets within each token budget and allocation) exclude zero at 20\% and 35\% with any split, and at 15\% (only just), 20\%, 30\% and 35\% with
equal attempts; the 30\% cell with equal attempts is the one where the simulation found low coverage (74\%), and across the
reference variants (fine-grid, six-target, and six-target restricted to the cases in which two of the six chosen filters bracket the
two-model share, so that nothing is extrapolated) only the 20\% exclusions hold for
every variant and allocation (and 15\% and 30\% with equal attempts). A paired bootstrap of the difference between token budgets (the same problems and halvings at both) includes
zero at five of six targets with any split and at three of six with equal attempts (pointwise, unadjusted), so we do
not claim that the second model's effect depends on the token budget. At 32k for 15--20\% the chosen two-model filters
generate 0.53--0.73 times the tokens of the matched mixtures (at each model's mean tokens per attempt, every attempt generated; marginal computational cost of filtering, not counting the attempts needed to choose the filters), so the lower held-out accuracy there does not require more generated tokens; at 25--35\% they generate 1.1--1.6 times as many.

\begin{table}[t]
\centering
\small
\resizebox{\linewidth}{!}{%
\begin{tabular}{llcccccc}
\toprule
 & & \multicolumn{6}{c}{target kept share} \\
Token budget, allocation & & 15\% & 20\% & 25\% & 30\% & 35\% & 40\% \\
\midrule
8k, any & mixture & $-0.2$ & $-0.8$ & $-0.2$ & $-0.3$ & $-0.5$ & $+0.3$ \\
 & percentile & [$-$1.8, 0.9] & [$-$1.8, 0.1] & [$-$1.5, 0.5] & [$-$0.9, 0.4] & [$-$0.8, 0.2] & [$-$0.09, 0.8] \\
 & simultaneous & {[$-$2.3, 1.9]} & {[$-$2.3, 0.6]} & {[$-$1.8, 1.3]} & {[$-$1.3, 0.7]} & {[$-$1.2, 0.3]} & {[$-$0.3, 1.0]} \\
 & six-target & $-0.3$ & $-1.1$ & $-0.6$ & $-0.3$ & $-0.8$ & $+0.3$ \\
 & models & 7.0 & 7.0 & 7.0 & 7.0 & 7.0 & 7.0 \\[2pt]
8k, equal & mixture & $-0.1$ & $-0.4$ & $+0.4$ & $+0.1$ & $+0.2$ & $+0.3$ \\
 & percentile & [$-$1.5, 0.8] & [$-$1.0, 0.4] & [$-$0.6, 1.1] & [$-$0.3, 0.9] & [$-$0.2, 0.8] & [$-$0.02, 0.9] \\
 & simultaneous & {[$-$1.8, 1.6]} & {[$-$1.4, 0.7]} & {[$-$0.9, 1.7]} & {[$-$0.7, 1.0]} & {[$-$0.5, 1.0]} & {[$-$0.3, 1.0]} \\
 & six-target & $-0.3$ & $-0.4$ & $0.0$ & $0.0$ & $-0.1$ & $+0.2$ \\
 & models & 7.0 & 7.0 & 7.0 & 7.0 & 7.0 & 7.0 \\[2pt]
32k, any & mixture & $-1.5$ & $-1.4$ & $-0.8$ & $-0.9$ & $-1.5$ & $+1.4$ \\
 & percentile & [$-$2.3, $-$0.4] & [$-$1.9, $-$0.7] & [$-$1.4, $-$0.1] & [$-$1.5, $-$0.5] & [$-$1.7, $-$0.6] & [$-$0.4, 1.8] \\
 & simultaneous & {[$-$3.2, 0.3]} & \textbf{[$-$2.6, $-$0.3]} & {[$-$1.9, 0.3]} & {[$-$1.9, 0.1]} & \textbf{[$-$2.5, $-$0.4]} & {[$-$0.8, 3.6]} \\
 & six-target & $-1.6$ & $-1.6$ & $-0.8$ & $-0.5$ & $-0.9$ & $+1.5$ \\
 & models & 7.0 & 7.0 & 7.0 & 7.0 & 6.4 & 5.1 \\[2pt]
32k, equal & mixture & $-1.5$ & $-1.5$ & $-0.6$ & $-1.4$ & $-1.2$ & $+1.0$ \\
 & percentile & [$-$2.2, $-$0.5] & [$-$1.8, $-$0.4] & [$-$1.2, $-$0.1] & [$-$1.8, $-$0.5] & [$-$1.7, $-$0.6] & [$-$0.4, 1.3] \\
 & simultaneous & \textbf{[$-$2.9, $-$0.06]} & \textbf{[$-$2.6, $-$0.3]} & {[$-$1.5, 0.2]} & \textbf{[$-$2.4, $-$0.4]} & \textbf{[$-$2.1, $-$0.3]} & {[$-$0.4, 2.5]} \\
 & six-target & $-1.6$ & $-1.6$ & $-0.8$ & $-0.9$ & $-0.9$ & $+1.7$ \\
 & models & 7.0 & 7.0 & 7.0 & 7.0 & 6.4 & 5.1 \\[2pt]
32k $-$ 8k, any & mixture & $-1.3$ & $-0.6$ & $-0.6$ & $-0.6$ & $-1.0$ & $+1.1$ \\
 & percentile & [$-$2.2, 0.2] & [$-$1.5, 0.8] & [$-$1.4, 0.7] & [$-$1.5, 0.09] & [$-$1.6, $-$0.3] & [$-$0.6, 1.4] \\
32k $-$ 8k, equal & mixture & $-1.4$ & $-1.1$ & $-1.1$ & $-1.5$ & $-1.4$ & $+0.7$ \\
 & percentile & [$-$2.0, $-$0.06] & [$-$1.8, 0.1] & [$-$1.8, 0.01] & [$-$2.3, $-$0.6] & [$-$2.2, $-$0.8] & [$-$0.9, 1.0] \\
\bottomrule
\end{tabular}%
}
\caption{Split-sample comparison at matched scoring-half share: held-out accuracy (points) of the two-model filter chosen
on half the problems minus that of a randomized mixture of two single-model filters, chosen the same way on a grid of
kept shares one point apart, that keeps the same share,
averaged over held-out models and 1,000 halvings (negative values favor the two-model filter). Percentile intervals
from 1,000 problem resamples of 200 halvings each; simultaneous intervals over the six targets use a critical value
calibrated on 200--400 simulated benchmarks (2.99, 2.81, 3.76 and 3.20 for the four settings in order;
Appendix~\ref{app:sim}; bold where they exclude zero). ``Six-target'': the earlier reference, which mixes only the six
chosen single-model filters and sometimes extrapolates. ``Models'': mean number of held-out models contributing per halving. The last two rows are paired differences between token budgets. These are exploratory
comparisons of selection procedures, adopted during revision.}
\label{tab:matched}
\end{table}

In simulations calibrated to our data (Appendix~\ref{app:sim}), the procedure's estimate (fine-grid
reference) lies within 0.3 points of the expected true difference between the filters it selects; percentile intervals
cover that value 87--99\% of the time pointwise, except in one cell (74\%, 30\% with equal attempts at 32k), and the
calibrated simultaneous intervals cover it jointly in 90--97\% of simulated benchmarks not used to calibrate them
(100--200 per setting), and in 93.5--98\% at 32k under a rougher specification that takes the observed solve rates as
the truth; for the true difference of each benchmark's own selected filters, rather than its expectation, pointwise
coverage is 57--99\%. They do not target the difference between the best
filters that the true solve rates would pick, so what is compared is two selection procedures under a minimum yield,
not the best possible filters. The two kinds of filter are also chosen from different numbers of candidates (90
single-model filters, against 225 two-model filters with equal attempts and 3,375 with any split), on different numbers
of remaining held-out models (five and four). The matched contrast, the mixture reference and the simulation-calibrated
intervals were adopted during revision, after earlier versions of this comparison had been seen, and the fine-grid
reference last, after we found that the six-target reference extrapolated.

These comparisons choose the best filter of each kind, at kept shares of 15\% and more. Two further checks
(Appendix~\ref{app:design}) look at smaller sets and at computational cost. Near the smallest set one model's 16 attempts can
produce (about 10\% of the pool), adding the second strongest model to the strongest other model, both filters keeping about
10\% of the pool, lowered held-out accuracy by 3.0 points [1.5, 4.5] at 8k (3.1 [$-0.2$, 4.3] at 32k); this target was added after the equal-size
comparisons, so the result is exploratory, and problems no model solves make up 43--52\% of these sets' kept weight at 8k
(27--32\% at 32k), although the reduction persists without them. Measured in generated tokens (a proxy for computational cost, not equal compute) rather than attempts,
splitting still lowers held-out accuracy, by 3.2 points [2.8, 3.7] among the comparisons that can be matched in
tokens (5.0 [4.4, 5.7] at 32k), again mainly by keeping fewer problems.

\begin{table}[t]
\centering
\small
\begin{tabular}{lcccccc}
\toprule
Total failed attempts $T$ & 2 & 4 & 6 & 8 & 12 & 16 \\
\midrule
1 filter model & 24.3 (39) & 20.8 (33) & 19.1 (30) & 18.0 (28) & 16.6 (25) & -- \\
2 filter models & 19.7 (31) & 15.2 (24) & 13.1 (21) & 11.9 (20) & 10.3 (17) & 9.4 (16) \\
3 filter models & -- & -- & 10.7 (18) & -- & 7.8 (14) & -- \\
4 filter models & -- & 11.7 (20) & -- & 8.0 (15) & 6.5 (13) & 5.6 (12) \\
6 filter models & -- & -- & 8.0 (15) & -- & 5.0 (11) & -- \\
\bottomrule
\end{tabular}
\caption{Mean held-out residual accuracy (\%) when $T$ failed attempts are split equally over $r$ filter models,
averaged over every choice of filter models and over the models outside the filter; in parentheses, the expected
share of the pool kept (\%). Splits that do not divide evenly or need more than 15 attempts per model are omitted.
For a given filter the held-out models differ between rows (six outside a one-model filter, one outside a six-model
filter), although averaged over every choice of filter models each model carries the same weight, 1/7, in every row;
H2 compares filters on the same held-out models.}
\label{tab:split}
\end{table}

\subsection{Does family diversity help?}
\label{sec:h3}

The comparison of same-family and cross-family pairs fixed in advance favors cross-family pairs by 6.2 points
[5.3, 7.1], so H3 holds as specified. One of the three
comparisons, which supplies most of that average (15.8 points, against $-0.3$ and 3.1 for the other two), is poorly
matched in strength, however: the cross-family pair chosen for the Qwen2.5 pair is much stronger
(summed accuracy 0.96 against 0.68), and stronger filters keep harder sets regardless of family. Restricted to the two
strength-matched comparisons (summed accuracies within 0.06; the exclusion threshold of 0.15 was chosen after seeing
these gaps), the advantage is 1.4 points [0.6, 2.3] on average: $-0.3$ [$-1.5$, 0.8] against the
Qwen3 pair, whose held-out models include the two weakest, on the flat part of Figure~\ref{fig:transfer}, and 3.1
[1.7, 4.6] against the R1-Distill pair. This depends on the threshold: at 0.05 only the R1-Distill comparison remains,
and at 32k the sign of the matched result changes between thresholds of 0.10 and 0.15. Over all 21 two-model filters,
a regression of the held-out residual accuracy on the pair's mean and maximum accuracy and a same-family indicator
gives a same-family penalty of 3.1 points [2.5, 3.6] (one observation per pair, whose outcome is the mean
held-out accuracy of the five models outside the pair, so the held-out set changes with the pair; 2,000 bootstrap
resamples over problems, with accuracies re-estimated in each). That interval treats the models as fixed; dropping each model in turn gives 0.5 to 5.2 points,
and the jackknife standard error over models, 3.9 points, exceeds the estimate (2.2--3.5 against 1.6--2.4 in the other
analyses of Table~\ref{tab:summary}), so with three same-family pairs among 21 (and 12 of the 18 cross-family pairs made up of two Qwen-lineage models, so
that the indicator mostly separates release lines within one lineage) the family coefficient is unstable under
model omissions, and we have no calibrated inference at the level of models (the jackknife is an influence diagnostic,
not a test). A continuous measure of how similarly two models fail (the correlation
of their per-problem residuals $s_{im}/K_m - \sigma(\theta_m - b_i)$ after a Rasch fit on all the models, ridge penalty
0.05) absorbs the family indicator: with both in the
regression, the family coefficient is 0.1 points [$-0.8$, 1.2], while each standard deviation of failure similarity
leaves held-out models 1.6 points [0.9, 2.2] more (1.6 at 32k). Measured on one half of the problems and scored on the other, the similarity effect is 1.4 points [0.6, 2.1] at 8k
(1.4 [0.6, 2.2] at 32k), but by the model-level standard applied to family the evidence is only suggestive, at 0.9--1.7 jackknife standard
errors over models (Appendix~\ref{app:robust}, Failure similarity). Family diversity therefore shows no effect of its
own that is stable across models here, although with three same-family pairs among 21 the comparison has little power; to the extent
anything beyond strength matters, the evidence, suggestive rather than conclusive, points to how differently the filter
models fail, which family only partly tracks. Appendix~\ref{app:olmo32} adds a same-family pair outside the
Qwen-related families that keeps a harder set than its cross-family match.

\subsection{Robustness}
\label{sec:robust}

Table~\ref{tab:audit} sets the main results on the pool as collected beside the audited pool, without the 22 invalid
or ambiguous problems (Section~\ref{sec:setup}): every hypothesis verdict is the same, the strongest filter model's
8k difference still includes zero, and the transfer bands rise by up to 2.7 points because mostly hard problems are
removed.

\begin{table}[t]
\centering
\small
\resizebox{\linewidth}{!}{%
\begin{tabular}{lcccc}
\toprule
 & 8k, as collected & 8k, audited & 32k, as collected & 32k, audited \\
\midrule
Problems & 1,073 & 1,051 & 1,073 & 1,051 \\
H1: own residual below mean held-out & 7 of 7 & 7 of 7 & 7 of 7 & 7 of 7 \\
\quad strongest filter model (points) & 1.6 [$-0.6$, 4.1] & 2.0 [$-0.6$, 4.8] & 5.0 [2.3, 8.0] & 6.0 [2.8, 9.5] \\
\quad smallest of the other six (points) & 2.1 [0.6, 3.6] & 2.5 [0.9, 4.2] & 2.4 [0.2, 4.7] & 2.8 [0.3, 5.5] \\
H2: reduction from splitting (points) & 6.2 [5.7, 6.7] & 6.3 [5.8, 6.9] & 8.4 [7.8, 9.1] & 8.6 [7.9, 9.4] \\
H3 as specified (points) & 6.2 [5.3, 7.1] & 6.4 [5.5, 7.4] & 12.0 [10.9, 13.2] & 12.2 [10.8, 13.4] \\
H4: Spearman $\rho$ (threshold 0.7) & 0.60 & 0.60 & 0.77 & 0.77 \\
More than ten points weaker (\%) & 2.4--9.4 & 2.5--10.9 & 2.4--9.3 & 2.5--10.9 \\
Within five points (points more) & 3.1--10.5 & 3.3--11.1 & 7.6--14.1 & 8.8--15.8 \\
Hinge, leave-one-model-out error & 4.1 & 4.6 & 3.4 & 3.7 \\
Rasch, leave-one-model-out error & 2.8 & 3.0 & 2.7 & 3.0 \\
\bottomrule
\end{tabular}%
}
\caption{Main results on the pool as collected (planned, unregistered) and on the audited pool, which drops the 21 problems
whose keys our audit of the 112 rarely or never solved problems classified, by its checks, as wrong, ill-posed or ambiguous, and the ``$-2,1$''
key found separately (correcting the six
wrong keys instead of dropping them changes any residual accuracy by at most 0.5 points relative to dropping them;
relative to the pool as collected, single residual accuracies move by up to 2.8 points at 8k and 3.5 at 32k). The H1 rows give mean held-out minus own
residual accuracy (10,000 resamples); the transfer rows give the range over pairs (more than ten points weaker) or over
filter models (within five points). Intervals: 95\% bootstrap over problems.}
\label{tab:audit}
\end{table}

Appendix~\ref{app:robust} checks the main results against truncation, the problems no model solves and their answer
keys, answer parsing, the choice of models, the variability of a single draw of filter attempts, the filter rule,
rankings and problem sources. H1, H2 and the shape of the transfer curve survive each check, with three
qualifications: H1 for the strongest filter model, H4 and some strongest-filter neighbor contrasts are sensitive to how leniently answers are parsed; H1 fails
for two filter models on the 60 AIME problems, and, under a filter that allows one success in four attempts, for two
filter models at 8k (one with an interval excluding zero) and one at 32k; and the level of held-out accuracy for weaker models depends on the pool (6.7\% for all 21 weaker held-out pairs on DAPO, 20.8\% on MATH-500, and 9.5\% on the full pool
without the problems no model solves). A builder's single draw of filter attempts moves the held-out accuracy by about
one point around the estimate. The number of failed attempts matters more, as follows.

\paragraph{Number of failed attempts.} The single-model analyses use four failed attempts, as fixed in advance. With
fewer, a filter is weaker evidence of difficulty for its own model, and the strongest filter models score more on
their own kept set than the other models do on average: H1 holds for four of the seven filter models after one failed
attempt (Qwen3-4B-Instruct-2507 by $-12.1$ points) and five after two, against seven after four or eight, with every
interval above zero after eight (at 32k: four, six, seven and seven). The knot moves with the number of attempts: from
20 points below the filter model's accuracy after one attempt to 13, 8 and 1 point below after two, four and eight (at
32k: 34, 20, 14 and 7, the first on the wider grid of Appendix~\ref{app:impl}; after eight, profile ranges $-2$ to 5
and 2 to 12 points), so the knot of 8--15 points in Table~\ref{tab:summary} holds for four failed attempts only. The knot's movement is
not protection against models of the filter model's strength, however. Directly measured, more attempts bring models up
to ten points weaker than the filter model toward the level of much weaker models (8k: 21.0\% against 9.5\% after one
failed attempt, 8.1\% against 4.9\% after eight; 32k: 29.9\% against 10.6\%, and 12.4\% against 5.0\%), but the
filter model's own accuracy falls faster (from 18.3\% to 2.9\% at 8k on average), so models within five points of it
keep an advantage of about 7--10 points from four attempts on (pooled over pairs, unlike the per-filter averages of
Section~\ref{sec:h1}): 5.6, 6.9, 7.4 and 7.3 points after one, two, four and eight failed attempts at
8k (7.8, 9.7, 10.1 and 9.2 at 32k; 2,000 bootstrap resamples, every interval above zero). More attempts lower nearly every
model's accuracy on the set, and the filter model's own accuracy by the largest factor (about six-fold on average from one to eight). This is consistent with the effect working partly through the size of the kept set: from one to eight
failed attempts, a fixed filter model's held-out accuracy falls by 5.8--15.9 points (8k; 8.8--18.7 at 32k) as its kept
set shrinks, while at an equal kept share (15--35\% of the pool; 15--30\% at 32k) single-model filters that reach it (within three points) with different
models and numbers of attempts, scored on the held-out models outside all of them, differ by 2.8--5.5 points (8k;
2.6--4.1 at 32k). Nor is the strongest filter model
reliably the best at an equal share. We compared the three strongest models in pairs, scored on the five models
outside each pair, at every pair of attempt counts whose kept shares match within half a point, with shares of at
least 10\% (attempt counts held fixed; 2,000 resamples). Olmo-3-7B-Instruct with more attempts leaves held-out models
2.2--3.3 points less than Qwen3-4B-Instruct-2507 at every such share (15 comparisons from 11.6\% to 22.7\% at 8k and
six from 10.1\% to 13.0\% at 32k), every interval excluding zero and every held-out model in the same direction;
without the 10\% floor, 17 more comparisons at 32k reach down to 8.5\% and give 2.2--3.8 points.
R1-Distill-Qwen-7B leaves 1.7--2.4 points less than Qwen3-4B-Instruct-2507 (one of ten intervals excluding zero) and
does not differ from Olmo-3-7B-Instruct. An earlier, discontinuous version of this comparison is in Appendix~\ref{app:design}. For one of the
two pairs, then, a somewhat weaker filter model given more attempts kept a reliably harder set than the strongest
model given fewer; because the weaker model is also the one given more attempts, strength and the number of attempts
are not separated (these comparisons overlap, and were added during revision). The
Rasch model's error stays between 1.8 and 3.1 points for every number of attempts, below the hinge's 3.4--5.7.

\subsection{Sensitivity to the token budget}
\label{sec:budget}

Truncation is the largest threat to the results above: at 8,192 tokens, half of Qwen3-1.7B's attempts and over a
quarter of the R1-Distill models' attempts run out of tokens. After the 8k analysis we therefore continued every
truncated attempt to a 32,768-token context, prompt included, about four times the generation token budget
(Section~\ref{sec:setup}). The model is not told its token budget, so, up to numerical nondeterminism, an attempt that finished within 8,192
tokens would finish the same way with a larger one, and the finished and continued attempts together are attempts at
the larger token budget (an assumption the fresh 32k attempts of Section~\ref{sec:rep} check in aggregate). Because finished attempts are reused, the two analyses share much of their data (50--99.5\% of each
model's attempts), so their agreement is partly built in; this section is a sensitivity analysis, and the hypotheses keep their 8k results;
Section~\ref{sec:rep} repeats it on fresh attempts. Truncation falls to at most 5.4\% of attempts
(Table~\ref{tab:budget}). Accuracy rises by 10--25 points for the three long-reasoning models (Qwen3-1.7B and both
R1-Distill models), by 4.0 and 2.6 points for Olmo-3-7B-Instruct and Qwen3-4B-Instruct-2507, and not at all for the
Qwen2.5 models: under our decoding settings, which omit the repetition penalty their generation configurations set,
60\% and 76\% of their truncated attempts end in an exact repetition loop (at most 1\% for the other models; a loop means the last
2,000 characters are one unit of at most 400 characters repeated), and
continuing all 832 of their truncated attempts yields one correct answer.

\begin{table}[t]
\centering
\small
\begin{tabular}{lcccccc}
\toprule
& \multicolumn{2}{c}{accuracy} & \multicolumn{2}{c}{truncated} & \multicolumn{2}{c}{own residual, 8k-kept set} \\
Model & 8k & 32k & 8k & 32k & scored at 8k & scored at 32k \\
\midrule
Qwen2.5-1.5B-Instruct & 0.244 & 0.244 & 4.3\% & 2.5\% & 4.0 & 4.0 \\
Qwen2.5-7B-Instruct & 0.440 & 0.440 & 0.5\% & 0.4\% & 5.1 & 5.1 \\
Qwen3-1.7B (thinking) & 0.472 & 0.721 & 50.0\% & 2.2\% & 3.9 & 39.5 \\
R1-Distill-Qwen-1.5B & 0.485 & 0.586 & 41.6\% & 5.4\% & 6.2 & 16.0 \\
R1-Distill-Qwen-7B & 0.652 & 0.761 & 27.5\% & 2.5\% & 6.7 & 24.4 \\
Olmo-3-7B-Instruct & 0.706 & 0.746 & 14.0\% & 0.0\% & 6.8 & 13.7 \\
Qwen3-4B-Instruct-2507 & 0.773 & 0.799 & 10.7\% & 3.0\% & 6.2 & 10.7 \\
\bottomrule
\end{tabular}
\caption{The 8,192-token (8k) and 32,768-token (32k) budgets. Accuracy and truncated share are over all 17,168
attempts. The last two columns (\%) give each model's accuracy on the set it keeps after four failed attempts at 8k
(Equation~\ref{eq:cross}), scored at 8k and at 32k with its attempts not used by the filter.}
\label{tab:budget}
\end{table}

\paragraph{The hypotheses at 32k.} With the tests fixed in advance applied to the 32k attempts, H1 holds for all seven
filter models, with every interval above zero: each filter model scores 4.0--8.8\% on its own kept set, the others
11.2--53.9\% on average, and the smallest difference is 2.4 points [0.2, 4.7], for R1-Distill-Qwen-7B. H2 and H3 hold (Table~\ref{tab:summary}), but H3's Qwen2.5 comparison is now even less matched in strength
(summed accuracies 0.68 against 1.31); the two comparisons within 0.11 of summed accuracy (with cross-family partners
rematched on 32k accuracy, and a tolerance set after seeing the 8k gaps) favor cross-family pairs by 0.5 points
[$-0.5$, 1.4]. The family regression of Section~\ref{sec:h3} gives 2.4 points (0.3 to 4.6 when any one model is
dropped), and a simpler regression on the pair's mean accuracy alone gives 7.5 points
[6.6, 8.3] (3.2 at 8k), so the size of the family effect at 32k depends on how strength is controlled. For H4, the best single-model filter changes from
Qwen3-4B-Instruct-2507 to R1-Distill-Qwen-7B (mean held-out residual 11.2\% against 11.8\%), which places both Qwen3
models among its stronger held-out models, and the Spearman correlation is 0.77: above the threshold fixed in advance,
below the one-sided 5\% cutoff of about 0.83 for six models. The two filters are nearly tied, and the result does not
depend on which is taken: with Qwen3-4B-Instruct-2507 as the best filter, $\rho$ is also 0.77.

\begin{figure}[t]
\centering
\includegraphics[width=0.55\linewidth]{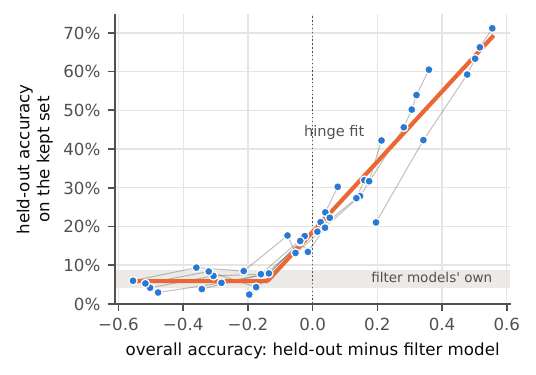}
\caption{As Figure~\ref{fig:transfer}, at the 32,768-token budget: filter and held-out models both use 32k attempts.}
\label{fig:transfer32}
\end{figure}

\paragraph{Transfer and design at 32k.} The hinge is sharper (Figure~\ref{fig:transfer32}): flat at 5.8\% and rising
with slope 0.91 beyond a gap of $-0.14$, it predicts left-out models with a mean absolute error of 3.4 points
(maximum 15.0), against 7.7 (maximum 23.9) for a straight line, and the Rasch model of Section~\ref{sec:transfer}
does better again, at 2.7 points (maximum 8.5). Held-out models weaker than the filter model score 2.4--17.6\% (mean
8.8\%, 21 pairs); the maximum comes from a model 7.8 points below the filter model, past the knot. In the split-sample procedure at matched scoring-half share (Table~\ref{tab:matched}; Section~\ref{sec:h2}), this
exploratory comparison of selection procedures under a minimum yield finds that the chosen two-model filter lowered
held-out accuracy at 32k by about 1.5 points for small kept sets (15--20\% of the pool; simultaneous intervals exclude
zero at 20\%) and by 0.6--1.5 points on average at 25--35\%, and raised it at 40\% on part of the held-out models
(intervals including zero there); at 8k the
differences were within noise, and the paired 32k$-$8k differences include zero at five of six targets with any
split. The pattern repeats on the replication's new attempts and on the audited pool; per-model values, equal
weighting of the contributing models and the unmatched differences are in Appendix~\ref{app:robust} (Matched
comparison at 32k). The checks of
Appendix~\ref{app:robust} (finished-only failures, problems no model solves, dropping each model, problem sources) leave
the 32k results as they are at 8k.

\paragraph{Kept sets can grow much easier at a larger token budget.} \citet{anand2026filter} found that its two thinking filter models' own residual accuracy rises several-fold when they filter at 4,096 tokens instead of 8,192 and are evaluated at 8,192 (31--32\% after four
failed attempts, against 4.4--5.2\% with both token budgets at 8,192). As \citet{anand2026filter} did for one model at 16,384 tokens, we hold the filtering token budget fixed and raise the evaluation token budget, here to a 32,768-token context for seven models, and extend the comparison to held-out models. With $p_j^{8k}$ and $p_j^{32k}$ the solve rates of filter model $j$ at the two token budgets, the filter model's accuracy at 32k on the set it kept at 8k is
\begin{equation}
  \frac{\mathbb{E}\!\left[p_j^{32k}\,(1-p_j^{8k})^{4}\right]}{\mathbb{E}\!\left[(1-p_j^{8k})^{4}\right]},
  \label{eq:cross}
\end{equation}
estimated exactly over every choice of four filter attempts, with each of the other attempts scored at its 32k outcome.
Qwen3-1.7B solves 39.5\% of the set it kept at 8k, ten times its 8k residual accuracy of 3.9\%; R1-Distill-Qwen-7B and
-1.5B rise to 24.4\% and 16.0\%, Olmo-3-7B-Instruct and Qwen3-4B-Instruct-2507 to 13.7\% and 10.7\%, and the Qwen2.5
models do not change (Table~\ref{tab:budget}). The rise is large for the three models truncated most and zero for the
Qwen2.5 models, whose truncations are mostly loops. Held-out models also score higher: their mean accuracy on the 8k kept
sets rises from 7.8--42.7\% to 13.0--53.9\%. With the eighth model, Olmo-3.1-32B-Instruct solves 32.3\% of the set it kept at
8k when scored at 32k, against 16.3\% for the other seven (difference 16.0 points [12.5, 19.5], 2,000 resamples). For these models, a filter at a small token budget partly selects problems
that need long reasoning rather than problems the model cannot solve, so the token budget belongs in the answer to ``hard
for whom''.

For filter models that are often truncated, a set built at 8k is also easier at 32k than one built at 32k, partly
because it is larger. To separate the two, we
built each model's 8k filter with as many failed attempts as needed to keep the same share of the pool as its 32k
filter with four (up to 15, leaving one attempt per problem for scoring) and scored both sets at 32k. For the five
models that reach the share, the 8k filter leaves held-out models $-2.0$ to $0$ points of accuracy relative to the 32k
filter (zero for the Qwen2.5 models, which are rarely truncated; Olmo-3-7B-Instruct $-2.0$ [$-2.6$, $-0.9$]). Two of the
long-reasoning models do not reach it: with 15 failed attempts at 8k, Qwen3-1.7B, nearly all of whose 8k failures are
truncations, still keeps 32.4\% of the pool against 15.7\% at 32k, and its 8k set leaves held-out models 12.5
[10.6, 14.5] points more and itself 23.5 [20.4, 26.4] points more; R1-Distill-Qwen-7B keeps 14.6\% against 12.3\%,
with 1.9 [0.3, 3.6] and 4.1 [1.5, 6.3] points more (500 bootstrap resamples of problems). On the replication's new attempts (Section~\ref{sec:rep}) the same comparisons give $-1.0$ to $0$ points for the five models that reach the share, 11.7 for Qwen3-1.7B and 1.8 for R1-Distill-Qwen-7B (held-out models). More failed attempts at a small token budget therefore
substitute for a larger token budget when they can bring the kept set down to the size the larger token budget gives, as for
R1-Distill-Qwen-1.5B despite its many truncations, and not when they cannot.

\subsection{An eighth, larger model}
\label{sec:olmo32}

The plan listed Olmo-3.1-32B-Instruct as optional; we ran it after the seven-model analysis, with 16 attempts per
problem at each token budget (8 with the main seed, continued to 32k, and 8 sampled with seed 100 alongside the replication of
Section~\ref{sec:rep}; Appendix~\ref{app:olmo32}). It scores 72.3\% at 8k, between Olmo-3-7B-Instruct and Qwen3-4B-Instruct-2507, and 81.8\%
at 32k, the strongest of the eight. Table~\ref{tab:summary} sets the eight-model results beside the seven-model ones.
At 8k, H1 holds for all eight filter models, for Olmo-3.1-32B-Instruct only by 1.5 points [$-0.2$, 3.3]. At 32k, where
it is the strongest model and all its held-out models are weaker, H1 fails for it ($-0.3$ points [$-3.3$, 2.9]), a
difference we cannot distinguish from zero; with the other seven models on fresh attempts it is $+0.1$ [$-2.8$, 3.4],
and $+1.2$ [$-2.4$, 5.0] when its own attempts are the fresh half too, so this failure is evidence in neither direction (Appendix~\ref{app:olmo32}). The one model
within five points of its strength, Qwen3-4B-Instruct-2507, scores 2.4 points [$-0.8$, 6.2] more on its kept set (4.0
[$-0.5$, 8.8] on fresh attempts); the
hinge and Rasch references put a model of its strength 8.0 and 10.9 points higher, but both extrapolate beyond the
models they were fitted on (Appendix~\ref{app:olmo32}). For this filter model, then, the measured advantage of
a model of similar strength is small and uncertain, though its interval overlaps the 4.6--9.5 points seen for weaker
neighbors of the other strongest filter models (Section~\ref{sec:h1}). H2 and H4 hold
at both token budgets, the Rasch model has smaller errors than the hinge (2.4 against 3.5 points at 8k, 3.2 against 4.1 at 32k, about one jackknife standard error or less),
and the strength-matched family comparisons again disagree in sign. The seven-model results remain the primary
analysis.

\begin{table}[t]
\centering
\small
\resizebox{\linewidth}{!}{%
\begin{tabular}{lcccc}
\toprule
 & 7 models, 8k & 7 models, 32k & 8 models, 8k & 8 models, 32k \\
 & (H1--H4 planned) & & & \\
\midrule
H1: own residual below mean held-out & 7 of 7 & 7 of 7 & 8 of 8 & 7 of 8 \\
H2: reduction from splitting (points) & 6.2 [5.7, 6.7] & 8.4 [7.8, 9.1] & 6.7 [6.2, 7.3] & 8.7 [8.1, 9.5] \\
H3 as specified (points) & 6.2 [5.3, 7.1] & 12.0 [10.9, 13.2] & 4.4 [3.6, 5.1] & 8.8 [7.6, 10.0] \\
Strength-matched family comparisons & 1.4 [0.6, 2.3] & 0.5 [$-0.5$, 1.4] & 0.7 [$-0.1$, 1.4] & 0.5 [$-0.8$, 1.8] \\
Family regression (points) & 3.1 [2.5, 3.6] & 2.4 [1.7, 3.1] & 2.0 [1.6, 2.5] & 1.6 [1.0, 2.3] \\
\quad jackknife SE over models & 3.9 & 3.5 & 3.3 & 2.2 \\
H4: Spearman $\rho$ (threshold 0.7) & 0.60 & 0.77 & 0.75 & 0.79 \\
Hinge, leave-one-model-out error & 4.1 & 3.4 & 3.5 & 4.1 \\
Rasch, leave-one-model-out error & 2.8 & 2.7 & 2.4 & 3.2 \\
\quad Rasch minus hinge (jackknife SE) & $-1.4$ (0.9) & $-0.7$ (1.2) & $-1.0$ (0.9) & $-1.0$ (0.9) \\
Knot (points below the filter model) & 8 (2--9) & 14 (10--15) & 10 (8--11) & 15 (12--17) \\
\bottomrule
\end{tabular}%
}
\caption{Main results in the four analyses. Intervals are 95\% bootstrap intervals over problems, which treat the
models as fixed; family results are cross-family advantages (points of held-out accuracy); errors are in points.
The knot is the gap at which the hinge starts to rise, with its range when any one model is dropped in parentheses.
Only the H1--H4 rows of the first column follow the (unregistered) plan; the eight-model columns use 16 attempts per problem for
Olmo-3.1-32B-Instruct, from 16 distinct random streams (Section~\ref{sec:olmo32}). The H1 row counts point
estimates; the one exception, Olmo-3.1-32B-Instruct at 32k ($-0.3$ points [$-3.3$, 2.9]), is inconclusive in either
direction. H2 and H3 both round to 6.2 at 7 models, 8k (6.18 and 6.21); they are different quantities.}
\label{tab:summary}
\end{table}

\subsection{Model-card decoding settings}
\label{sec:decoding}

All results above use one common sampler setting: temperature 0.6, with no nucleus or top-k truncation and no repetition
penalty. Math-reasoning scores are sensitive to such settings and to seeds \citep{hochlehnert2025sober}. We reran the seven models at 8,192 tokens with each model's recommended sampling settings, read from the
generation configuration at its pinned revision, under a plan with five predictions written before the runs and hashed
locally (Appendices~\ref{app:decoding} and~\ref{app:impl}). The settings change little: accuracy moves by at most 0.8 points for six models
and falls by 2.5 points for Qwen2.5-1.5B-Instruct, and per-problem solve rates correlate at 0.93--0.98 between the two
protocols. Three of the four predictions with a direction held: H1 holds for all seven filter models, splitting eight
attempts over two filter models lowers held-out accuracy by 6.6 points [6.1, 7.2] (H2), and the hinge beats a straight
line, with the Rasch model better again (4.3, 7.7 and 3.0 points). Held-out models weaker than the filter model score
2.3--12.6\%, and at an equal kept-set size the best two-model filter is again not reliably better than the best
single-model filter. The prediction that failed was that the repetition penalty would lower the share of the Qwen2.5
models' truncated attempts that end in a repetition loop. H4 fails again ($\rho = 0.43$). Because the seed was reused,
some attempts reproduce the main run's text, so this check is not independent of the main run.

\subsection{A replication on new random streams}
\label{sec:rep}

The 32k analysis reuses the 8k attempts, and all main runs share one seed. To test whether the results depend on
either, we sampled 16 new attempts per problem for all seven models from scratch, with a new seed (100, whose random streams are disjoint from those of the seed-0 and seed-1 runs), the common protocol and a context of 32,768 tokens; cutting each
attempt at 8,192 generated tokens gives its 8k outcome (Appendix~\ref{app:rep}). This repeats the main analyses at
both token budgets on new attempts for the same problems; it tests dependence on the sampled attempts and on the
continuation method, not generality to other problems or models. It was run under four predictions (P7 and P9--P11)
written before the runs and hashed locally, whose outcome on an earlier rerun that turned out not to be independent
was known when they were restated (Appendix~\ref{app:rep} gives the plan's history and the full results).

Read as a sampling-robustness rerun rather than a prospective test, all four predictions held, though they test sampling noise only and their thresholds were loose relative to the
differences observed. Fresh and continued 32k accuracies differ by at most 0.5 points per model, with per-problem
solve rates correlating at 0.956--0.972 (P10), and each model's 32k accuracy on the set it keeps at 8k changes by at
most 1.5 points (P11; P7 for the two R1-Distill models with the main filter). P9 held (Table~\ref{tab:rep}): H1 holds
for all seven filter models at both token budgets, H2 holds, the hinge beats a straight line, and the Rasch model does better
again. P9's H1 clause holds for every filter model whose seed-0 interval excluded zero (Appendix~\ref{app:rep}). Beyond the predictions, the strength-matched contrast, the family coefficient and the ratios across token budgets
replicate, H4 again fails at 8k ($\rho = 0.43$) and holds at 32k (0.77), and at an equal kept-set size the best
two-model filter is again not reliably better than the best single-model filter in the full-sample comparison (computed as in Appendix~\ref{app:design}; 11 of 12 intervals include zero; the
twelfth, at 32k and a kept share of at least 35\%, favors the two-model filter by 1.7 points [0.1, 3.8]).

\begin{table}[t]
\centering
\small
\resizebox{\linewidth}{!}{%
\begin{tabular}{lcccc}
\toprule
 & 8k, seed 0 & 8k, new (seed 100) & 32k, seed 0 (continued) & 32k, new (seed 100) \\
\midrule
H1: own residual below mean held-out & 7 of 7 & 7 of 7 & 7 of 7 & 7 of 7 \\
H2: reduction from splitting (points) & 6.18 [5.67, 6.73] & 6.16 [5.68, 6.69] & 8.40 [7.78, 9.11] & 8.40 [7.81, 9.08] \\
H3 as specified (points) & 6.2 [5.3, 7.1] & 5.9 [4.8, 6.8] & 12.0 [10.9, 13.2] & 12.1 [10.8, 13.4] \\
H4: Spearman $\rho$ (threshold 0.7) & 0.60 & 0.43 & 0.77 & 0.77 \\
Hinge / line, leave-one-model-out error & 4.1 / 7.3 & 4.6 / 7.6 & 3.4 / 7.7 & 3.8 / 7.8 \\
Rasch, leave-one-model-out error & 2.8 & 2.9 & 2.7 & 2.7 \\
Weaker held-out models (\%) & 2.4--12.5 & 2.1--12.3 & 2.4--17.6 & 2.1--17.8 \\
\bottomrule
\end{tabular}%
}
\caption{The main analyses on the seed-0 attempts and on the replication with new random streams (16 new attempts per problem,
seed 100, sampled with a 32,768-token context; 8k outcomes by cutting at 8,192 generated tokens). Intervals: 95\%
bootstrap over problems; errors in points. The H2 values agree by coincidence (at 32k, 8.399 and 8.402 points); the
underlying kept sets and accuracies differ.}
\label{tab:rep}
\end{table}

\section{Designing the filter}
\label{sec:design}

Five recommendations follow, for the models and settings we study; Table~\ref{tab:summary} collects the main numbers
of the four analyses. The eighth model (Section~\ref{sec:olmo32}) is consistent with each, except that at 32k the one
model of similar strength to the strongest filter model scores only 2.4 points [$-0.8$, 6.2] more on its kept set
(against 9.5 for the strongest of the seven at 32k), and that Olmo-3-7B-Instruct, 7.2 points weaker than
Olmo-3.1-32B-Instruct at 32k, scores slightly below it on its kept set (9.1\% against 10.5\%, a ratio of 0.86, so the
ratio band there is 0.9--2.6).

\emph{First, expect a kept set to stay hard mainly for clearly weaker models.} At four failed attempts, models more
than about ten points weaker than the filter model (an exploratory grouping) score close to its own accuracy on our
pool, as do some closer ones (Qwen3-1.7B on the set kept by R1-Distill-Qwen-1.5B, 1.5 points above the filter model's
own); the level depends on the pool: the pairs more than ten points weaker average 20\% on MATH-500 alone and 5\% on
DAPO. Models up to ten points weaker score 1.2--3.2 times as
much at 8k (1.5--2.6 at 32k; ratios over own accuracies of 3.9--8.8\%, so imprecise), models within five points
3.1--10.5 points more at 8k (three middling filter models; 8--14 at 32k, 2--16 with the eighth model; the up-to-ten and within-five bands share three
of their pairs at 8k, and for the strongest filter models the post hoc, overlapping pairs of Section~\ref{sec:h1} give 4.6--9.5 points for
five of six weaker neighbors and 2.4 [$-0.8$, 6.2] for the sixth), and
stronger models more again, roughly in proportion to how much stronger they are (Sections~\ref{sec:h1}
and~\ref{sec:transfer}). The Rasch forecast of Section~\ref{sec:transfer} is a rough, uncalibrated guide: about three points of error
overall, about two (maximum about six) for models more than 15 points stronger when the fit includes models stronger
than the filter model, an over-prediction of about three points within 15 points of the filter model, and, fitted
only on models no stronger than the filter model as for a frontier benchmark, an over-prediction of 4--8 points on
average unless the filter model's filtering outcomes enter the fit and, with them, an under-prediction of 1--9 points
for the strongest held-out model with eight models at 32k, both moving with the penalty (10--15 pairs); it predicts accuracy given a model's
overall accuracy, not when such models will appear.

\emph{Second, require several failed attempts, and compare filters at an equal kept-set size.} After one or two failed
attempts the strongest filter models are not the models that find their own kept sets hardest; more attempts lower nearly every model's accuracy on the set (the filter model's own most in proportion) but require
more generation and leave a smaller set, while models close to it in strength keep an advantage of about 7--10 points
(Section~\ref{sec:robust}). Filter strength and the number of attempts both act partly through selectivity: stronger
filter models usually reach a given kept-set size with fewer attempts (not always: at 32k R1-Distill-Qwen-7B keeps less
than Qwen3-4B-Instruct-2507 after nine or more failures, and at 8k Qwen3-1.7B keeps more than the weaker
Qwen2.5-7B-Instruct after four or more), but at an equal size Olmo-3-7B-Instruct given more attempts left held-out
models 2.2--3.3 points less than Qwen3-4B-Instruct-2507 at every share of at least 10\% both could match (one clear pair of two, in which strength and the number of
attempts are not separated). Which models filter still matters: filters from different models with different numbers
of attempts differ by 2.6--5.5 points at shares matched within three percentage points, against drops of 6--19 points
from one to eight attempts with a fixed filter model, a spread (a maximum minus minimum over noisy estimates, so biased upward) that is sizeable against held-out accuracies of
10--20\% on these sets.

\emph{Third, expect extra filter models to help much less at an equal kept-set size.} At a fixed number of attempts, or of
generated tokens (also when generation stops at a problem's first success, in the 26 and 25 of 42 comparisons whose token counts match within 5\%), spreading them over more filter models lowers held-out accuracy mostly because fewer problems
survive; at a fixed size the separately optimized procedures differ much less (a comparison that changes the
candidates and the models used to choose, so not a decomposition). In the exploratory matched comparison, for builders
limited by candidate problems rather than by generation who choose filters by other models' results on the
candidates, choosing among two-model filters lowered held-out accuracy by about 1.5 points for kept sets of 15--20\% at 32k (simultaneous
intervals exclude zero at 20\%) while generating 0.53--0.73 times the tokens (marginal computational cost of filtering, not counting the attempts used to choose the filters), and by 0.6--1.5 points on average at
25--35\% (at 25\% carried by the weaker held-out models) while generating 1.1--1.6 times as many; at 40\% the
two-model filter left held-out accuracy 1.0--1.4 points higher (intervals including zero), and at 8k nothing was distinguishable from noise (on the audited pool, Appendix~\ref{app:robust}, two pointwise 8k intervals exclude zero, $-1.5$ [$-2.1$, $-0.3$] at 20\% and $+0.4$
[0.03, 1.0] at 40\%), and a dependence on the token budget was not shown (Section~\ref{sec:h2}). Near the
smallest set one model can produce with up to 15 failed attempts (about 10\% of the pool at 8k), adding the next
strongest model lowered held-out accuracy by 3.0 points in an exploratory comparison (2.7 where the filters match in
size); problems no model solves make up 43--52\% of these sets' kept weight at 8k (27--32\% at 32k), and without them the reduction is 2.0 points at a 10\% share and 5.7 at 5\%. The equal-size comparisons cover kept shares of 15--40\%; frontier benchmarks often keep less, and that regime,
where the second model mattered here, is the least explored.

\emph{Fourth, do not count on family diversity.} The family coefficient is unstable when any one model is dropped,
with little power to detect an effect, and the evidence that how differently the filter models fail matters is
suggestive, at 0.9--1.7 jackknife standard errors over models (Section~\ref{sec:h3}).

\emph{Fifth, filter at the evaluation token budget}, especially with filter models that reason at length (as \citet{anand2026filter} recommends, from results for filter models themselves). A set kept at a small token budget is solved
several times as often at a larger one by such a filter model, and 1.3--1.7 times as often by the held-out models
(ratio of their mean accuracies on the kept set; 1.3--1.8 with the eighth model), against 1.08--1.17 for the same
models on the whole pool. Scored at 32k on the sets they kept at 8k, Qwen3-1.7B and R1-Distill-Qwen-7B solve 39.5\% and 24.4\%, against
32.9\% and 19.4\% for the average held-out model (differences 6.6 points [4.6, 8.7] and 5.0 [2.8, 7.3], 2,000
resamples; Olmo-3.1-32B-Instruct 32.3\% against 16.3\%), so across token budgets the filter model is no longer
the one that finds its set hardest. More failed attempts at the smaller token budget substitute for the larger token budget only
where they can bring the set down to the size the larger token budget gives: for the five filter models that can, filtering
at 8k with a matched yield left held-out accuracy at 32k 0--2 points lower than filtering at 32k, and two
long-reasoning models cannot, even with 15 failed attempts. Evaluation below the filtering token budget was not studied
(Section~\ref{sec:budget}).

\section{Related work}

\paragraph{Benchmarks built by model failure.} Adversarial filtering selects distractors that fool models or keeps items that models get wrong
\citep{zellers2018swag,zellers2019hellaswag,lebras2020aflite,sakaguchi2019winogrande}, and model-in-the-loop
collection keeps items that fool a model \citep{nie2020anli,bartolo2020beat,kiela2021dynabench}. ARC's Challenge Set
keeps questions that both a retrieval and a word co-occurrence solver answer wrongly, a two-model failure filter
\citep{clark2018arc}; ImageNet-A keeps images that fool a ResNet-50, and other architectures score higher on it
\citep{hendrycks2021nae}; MMLU-Pro removes questions that more than four of eight small models answer correctly
\citep{wang2024mmlupro}. Re-creating a test set by closely following the original process can itself shift accuracy
\citep{recht2019imagenet}.
\citet{phang2021adversarial} filter evaluation data against 18 adversary models, one at a time, and find that the
resulting sets are harder and that model rankings depend on the adversary, and that on adversarially collected datasets there are signs that the adversary model is affected disproportionately; they
suggest, without testing it, ensembling a diverse set of adversaries; \citet{bowman2021fix} discuss how adversarial filtering biases a
benchmark against the filtering model. BIG-Bench Hard \citep{suzgun2023bbh} keeps the tasks on which earlier
language-model evaluations did not beat the average human rater; with chain-of-thought prompting, models then beat
that rater on many of them. SimpleQA \citep{wei2024simpleqa} keeps a question only if
at least one of four completions from OpenAI models, mostly GPT-4, is wrong. Recent benchmarks filter against several frontier models
\citep{phan2025hle,matharena2025apex}: BrowseComp asks its question writers to check that GPT-4o, with and without
browsing, OpenAI o1 and an early version of OpenAI's deep-research model cannot answer each question \citep{wei2025browsecomp}, and BIG-Bench Extra Hard revised each
task until two reference models scored below 70\% on it \citep{kazemi2025bbeh}. Other benchmarks are hard by expert construction or refresh their items to stay hard
and limit contamination \citep{rein2023gpqa,glazer2024frontiermath,white2025livebench,jain2024livecodebench}.
Training sets for mathematical reasoning use the same filters: s1 removes problems that either of two models solves,
explicitly to guard against one model's rare mistake on an easy problem \citep{muennighoff2025s1}, LIMO removes problems
a model solves within four attempts before a second, stronger screen \citep{ye2025limo}, and Big-Math keeps problems either of two models solves at least once in sampled rollouts and, for its reformulated subset, drops those one model always
solves \citep{albalak2025bigmath}. Benchmarks often saturate quickly \citep{ott2022mapping},
and how much adversarially collected data help depends on how they are collected and evaluated
\citep{kaushik2021efficacy,wallace2022analyzing}.
We quantify how hard failure-filtered sets remain for models outside the filter and how the number, strength and
diversity of filter models matter, with estimators that account for sampled attempts.

\paragraph{Correlated errors.} \citet{kim2025correlated} find that errors of language models are correlated, more so
within the same developer and architecture and among stronger models, and \citet{goel2025great} find that models'
mistakes grow more similar with capability. A shared difficulty scale, which our Rasch results suggest, would by itself keep
kept sets hard for models weaker than the filter model; errors correlated beyond that scale would keep a set harder for
models that fail like the filter model, and correlation within developers could make a family effect depend
on which pairs are compared, as we find.

\paragraph{Item response theory and predicting performance.} Model-relative dataset difficulty has been measured with
usable information \citep{ethayarajh2022understanding} and with training dynamics \citep{swayamdipta2020cartography};
we measure it through sampled failures of reference models and ask how it carries over to other models. Item response theory has been used to build and analyze
test sets from human or model responses \citep{lalor2016building,lalor2019learning,martinezplumed2019irt}, to compare
test sets and examples \citep{rodriguez2021evaluation,vania2021comparing}, to label problem difficulty from model or
human results \citep{ding2024easy2hard}, to compress benchmarks \citep{polo2024tinybenchmarks,kipnis2025metabench}, and
to argue for adaptive testing \citep{zhuang2025position}; difficulty can also be estimated from item text
\citep{benedetto2023survey}. AdvScore \citep{sung2024advscore} uses item response theory over human and model responses
to measure whether a dataset remains adversarial as models improve; we instead measure how a construction-time failure
filter transfers to models outside it, and use a Rasch model as a predictor of that transfer. Predicting a model's
performance from other models' results is also the subject of observational scaling laws \citep{ruan2024observational}
and of collaborative performance prediction, which uses the results of other models on the same tasks
\citep{zhang2024collaborative}, and accuracy under distribution shift often lies on a line in probit or logit
scale across models \citep{miller2021accuracy,baek2022agreement}, as the logit-line alternative for our transfer curve (Appendix~\ref{app:impl}) does; our
transfer curve and Rasch predictor are filter-specific versions of this idea. In psychometric terms, difficulty specific to the filter
model is differential item functioning \citep{holland1993dif} or a departure from a single ability dimension
\citep{reckase2009mirt}; our Rasch predictor has one dimension and carries the filter model's specific failures only
through the weights of the kept set.

\paragraph{Estimation.} We build on unbiased estimates of $p^a(1-p)^n$ (from $a$ successes and $n$ failures in a subset of attempts) \citep{lehmann1998tpe}, which are U-statistics
\citep{hoeffding1948class} and underlie the pass@$k$ estimator \citep{chen2021codex} and the residual accuracy of a
single-model filter \citep{anand2026filter}. The filter model's own residual accuracy is a form of regression to the mean
\citep{barnett2005regression}: problems kept because their sampled attempts failed have true solve rates above what
those attempts show. Beta-family models of solve rates
\citep{kazdan2025passk,tironi2026fewtrials}, or recovering the distribution of solve rates from few attempts
\citep{tian2017populations,vinayak2019mle}, are alternatives that our estimator avoids, and statistics of evaluation
noise \citep{miller2024errorbars,madaan2024variance} are complementary.

\section{Limitations}

Our models are seven open-weight models of 1.5B--7B parameters, with a 32B model as an extension, our problems are integer-answer math, and all models
use one decoding protocol at two token budgets (with a check of the models' recommended settings at the first); the conclusions are for these models and settings. Intervals cover uncertainty over
problems, not over the choice of models (we report drop-one-model ranges and jackknife standard errors where they
matter), so the design rules rest on seven models (eight in the extension) and four families, three of which
share a developer or base models. The transfer curve is descriptive and its knot weakly identified, and the Rasch predictor was added after the planned analysis. No
held-out model is much stronger than the strongest filter models, so the frontier configuration is emulated with weaker
filter models and difficulty fits on two to six models.
The main analyses use temperature 0.6 without the nucleus or top-k truncation that the model cards recommend (or
the Qwen2.5 models' repetition penalty); rerunning the 8k analysis with the recommended settings changes accuracies by
at most 2.5 points and leaves H1--H3 and the transfer results unchanged (H4 fails at 8k under both settings;
Section~\ref{sec:decoding}), but we did not repeat the 32k
analysis or the eighth model with them. Many filter failures at the 8,192-token budget are
truncations; the main findings persist at a 32,768-token budget (Section~\ref{sec:budget}) and, more weakly, when
only finished wrong answers count as failures (Appendix~\ref{app:robust}); at 32k, up to 5.4\% of attempts are still truncated. The
32k attempts continue the 8k ones from re-tokenized text; a rerun of every model with new random streams
reproduces the results at both token budgets (Section~\ref{sec:rep}), though on Olmo-3-7B-Instruct's own kept set fresh
attempts score 1.5 points below continued ones (Appendix~\ref{app:rep}), and it repeats the same problems and models.
We checked 112 answer keys, those of the problems no model solves at 8k and of those solved by only 1--5 of 112
attempts, and found, by our checks, 21 invalid or ambiguous (six of them wrong), a lower bound for these problems; with the ``$-2,1$'' problem found separately (a correct pair of solutions that our integer parser misreads) that makes 22, and the other 960 keys were not audited, so their invalid-key rate is
unknown (a match with some model's answer is no proof of validity, as the misparsed ``$-2,1$'' problem shows). Dropping these 22, or correcting
the six wrong keys and dropping the other 16, leaves H1--H4 and the predictors' errors in place and raises the
transfer bands by at most 2.7 points; dropping all 56 never-solved problems keeps H1 and the shape of the transfer
curve but raises the level for weaker models (2.7--15.3\% for those more than ten points weaker). The 56 never-solved
problems are 8.6--38.5\% of the single-model kept sets, most for the strongest filter model, so the level of its kept-set accuracies depends most on them
(Section~\ref{sec:setup}; Appendix~\ref{app:robust}). Label errors are common in benchmarks \citep{northcutt2021pervasive} and a large share of model failures on saturated benchmarks come from mislabeled or ill-posed questions \citep{vendrow2025reliability}, and adversarial filtering oversamples
examples with low annotator agreement \citep{phang2021adversarial}, which is why we audited those; and with
more attempts, coverage keeps growing \citep{brown2024monkeys}, so ``never solved in 16 attempts'' is not
``unsolvable''.
We did not test for contamination: we cannot rule out that any of the models saw MATH or DAPO problems in training,
which could affect both accuracy and the family effect. The AIME 2026 problems were published in February 2026,
after the weights of all eight models were last changed (Olmo-3-7B-Instruct's pinned revision is dated June 2026, but that commit changes only a metadata field of the weight index file; the weight files date from November 2025), and the transfer curve keeps its shape on them alone (Appendix~\ref{app:robust}). Filters in practice often use stronger
proprietary models with other token budgets and decoding settings; the kept-set accuracy of a model depends strongly on the token budget \citep{anand2026filter} and, in our checks, less on the decoding settings (Section~\ref{sec:decoding}). We use the same pool for filtering and evaluation, as a builder would. We do not evaluate
Humanity's Last Exam or MathArena Apex, and our results do not bear on their reported scores.

\section{Conclusion}

With several failed attempts, a failure filter holds down accuracy for the models that build it and for clearly weaker models, much less for models of similar or greater strength (measured for middling filter models; for the strongest model we ran, the advantage of models of similar strength was small and uncertain), at the token budget it was built at. In our setting, at 8,192 tokens and after four
failed attempts, a single-model kept set stays near the filter model's own accuracy mainly for models more than about
ten points weaker (2--9\% on this pool; an exploratory grouping); models within five points of its strength score 3.1--10.5 points more on average (for each of three middling filter
models), stronger models more again, and for the strongest filter model the average
outsider's advantage is inconclusive at 8,192 tokens. A set kept at a small token budget by long-reasoning filter
models can be much easier at a larger one, so filters should be validated at the evaluation token budget. At a fixed number of attempts, extra filter models keep fewer problems and lower held-out accuracy, but at a fixed kept share they help much less; in an exploratory split-sample comparison of selection procedures at matched kept share, adopted during revision, choosing a two-model filter lowered held-out accuracy,
relative to a randomized mix of chosen single-model filters keeping the same share, by about 1.5 points for kept sets of
15--20\% of the pool at 32,768 tokens (robust across allocations and reference variants only at 20\%); no difference was
shown at 8,192 tokens, nor between the two token budgets. These results are for the models, problems and token budgets
we studied; builders should check accuracy on the kept set for models outside the filter, at the evaluation token
budget (Section~\ref{sec:design}).

\section*{Reproducibility}
All models and datasets are publicly accessible; exact revisions are listed in Appendix~\ref{app:revs}. Apart from a few answer keys and short
excerpts in the answer-key audit, we report only aggregate statistics; this paper reproduces no complete problem statements or
model outputs. No personal or user data were used. Appendix~\ref{app:ai} describes the use of AI tools.

\bibliographystyle{plainnat}
\bibliography{refs}

\begin{thebibliography}{85}
\providecommand{\natexlab}[1]{#1}
\providecommand{\url}[1]{\texttt{#1}}
\expandafter\ifx\csname urlstyle\endcsname\relax
  \providecommand{\doi}[1]{doi: #1}\else
  \providecommand{\doi}{doi: \begingroup \urlstyle{rm}\Url}\fi

\bibitem[Albalak et~al.(2025)Albalak, Phung, Lile, Rafailov, Gandhi,
  Castricato, Singh, Blagden, Xiang, Mahan, and Haber]{albalak2025bigmath}
Alon Albalak, Duy Phung, Nathan Lile, Rafael Rafailov, Kanishk Gandhi, Louis
  Castricato, Anikait Singh, Chase Blagden, Violet Xiang, Dakota Mahan, and
  Nick Haber.
\newblock {Big-Math: A Large-Scale, High-Quality Math Dataset for Reinforcement
  Learning in Language Models}.
\newblock \emph{arXiv preprint arXiv:2502.17387}, 2025.

\bibitem[Anand(2026)]{anand2026filter}
Abhishek Anand.
\newblock How many failures make a problem hard? {S}ampling-aware
  filter-by-failure benchmark construction.
\newblock \emph{arXiv preprint arXiv:2612.14233}, 2026.

\bibitem[Andrews(2000)]{andrews2000inconsistency}
Donald W.~K. Andrews.
\newblock Inconsistency of the bootstrap when a parameter is on the boundary of
  the parameter space.
\newblock \emph{Econometrica}, 68\penalty0 (2):\penalty0 399--405, 2000.
\newblock \doi{10.1111/1468-0262.00114}.

\bibitem[Andrews et~al.(2024)Andrews, Kitagawa, and
  McCloskey]{andrews2024winners}
Isaiah Andrews, Toru Kitagawa, and Adam McCloskey.
\newblock Inference on winners.
\newblock \emph{The Quarterly Journal of Economics}, 139\penalty0 (1):\penalty0
  305--358, 2024.
\newblock \doi{10.1093/qje/qjad043}.

\bibitem[Baek et~al.(2022)Baek, Jiang, Raghunathan, and
  Kolter]{baek2022agreement}
Christina Baek, Yiding Jiang, Aditi Raghunathan, and J.~Zico Kolter.
\newblock Agreement-on-the-line: Predicting the performance of neural networks
  under distribution shift.
\newblock In \emph{Advances in Neural Information Processing Systems
  (NeurIPS)}, 2022.

\bibitem[Balunovi{\'c} et~al.(2025)Balunovi{\'c}, Dekoninck, Petrov,
  Jovanovi{\'c}, et~al.]{balunovic2025matharena}
Mislav Balunovi{\'c}, Jasper Dekoninck, Ivo Petrov, Nikola Jovanovi{\'c},
  et~al.
\newblock {MathArena}: Evaluating {LLMs} on uncontaminated math competitions.
\newblock \emph{arXiv preprint arXiv:2505.23281}, 2025.

\bibitem[Barnett et~al.(2005)Barnett, {van der Pols}, and
  Dobson]{barnett2005regression}
Adrian~G. Barnett, Jolieke~C. {van der Pols}, and Annette~J. Dobson.
\newblock Regression to the mean: What it is and how to deal with it.
\newblock \emph{International Journal of Epidemiology}, 34\penalty0
  (1):\penalty0 215--220, 2005.
\newblock \doi{10.1093/ije/dyh299}.

\bibitem[Bartolo et~al.(2020)Bartolo, Roberts, Welbl, Riedel, and
  Stenetorp]{bartolo2020beat}
Max Bartolo, Alastair Roberts, Johannes Welbl, Sebastian Riedel, and Pontus
  Stenetorp.
\newblock Beat the {AI}: Investigating adversarial human annotation for reading
  comprehension.
\newblock \emph{Transactions of the Association for Computational Linguistics},
  8:\penalty0 662--678, 2020.
\newblock \doi{10.1162/tacl_a_00338}.

\bibitem[Benedetto et~al.(2023)Benedetto, Cremonesi, Caines, Buttery, Cappelli,
  Giussani, and Turrin]{benedetto2023survey}
Luca Benedetto, Paolo Cremonesi, Andrew Caines, Paula Buttery, Andrea Cappelli,
  Andrea Giussani, and Roberto Turrin.
\newblock A survey on recent approaches to question difficulty estimation from
  text.
\newblock \emph{ACM Computing Surveys}, 55\penalty0 (9):\penalty0 1--37, 2023.
\newblock \doi{10.1145/3556538}.

\bibitem[Bowman and Dahl(2021)]{bowman2021fix}
Samuel~R. Bowman and George~E. Dahl.
\newblock What will it take to fix benchmarking in natural language
  understanding?
\newblock In \emph{Proceedings of the 2021 Conference of the North American
  Chapter of the Association for Computational Linguistics: Human Language
  Technologies}, pages 4843--4855, 2021.

\bibitem[Brown et~al.(2024)Brown, Juravsky, Ehrlich, Clark, Le, R{\'e}, and
  Mirhoseini]{brown2024monkeys}
Bradley Brown, Jordan Juravsky, Ryan Ehrlich, Ronald Clark, Quoc~V. Le,
  Christopher R{\'e}, and Azalia Mirhoseini.
\newblock Large language monkeys: Scaling inference compute with repeated
  sampling.
\newblock \emph{arXiv preprint arXiv:2407.21787}, 2024.

\bibitem[Cawley and Talbot(2010)]{cawley2010overfitting}
Gavin~C. Cawley and Nicola L.~C. Talbot.
\newblock On over-fitting in model selection and subsequent selection bias in
  performance evaluation.
\newblock \emph{Journal of Machine Learning Research}, 11:\penalty0 2079--2107,
  2010.

\bibitem[{Center for AI Safety} et~al.(2026){Center for AI Safety}, Phan,
  Gatti, Li, Khoja, Kim, Ren, Hausenloy, et~al.]{phan2025hle}
{Center for AI Safety}, Long Phan, Alice Gatti, Nathaniel Li, Adam Khoja, Ryan
  Kim, Richard Ren, Jason Hausenloy, et~al.
\newblock A benchmark of expert-level academic questions to assess {AI}
  capabilities.
\newblock \emph{Nature}, 649\penalty0 (8099):\penalty0 1139--1146, 2026.
\newblock \doi{10.1038/s41586-025-09962-4}.
\newblock Humanity's Last Exam.

\bibitem[Chen et~al.(2021)Chen, Tworek, Jun, Yuan, et~al.]{chen2021codex}
Mark Chen, Jerry Tworek, Heewoo Jun, Qiming Yuan, et~al.
\newblock Evaluating large language models trained on code.
\newblock \emph{arXiv preprint arXiv:2107.03374}, 2021.

\bibitem[Clark et~al.(2018)Clark, Cowhey, Etzioni, Khot, Sabharwal, Schoenick,
  and Tafjord]{clark2018arc}
Peter Clark, Isaac Cowhey, Oren Etzioni, Tushar Khot, Ashish Sabharwal, Carissa
  Schoenick, and Oyvind Tafjord.
\newblock Think you have solved question answering? try {ARC}, the {AI2}
  reasoning challenge.
\newblock \emph{arXiv preprint arXiv:1803.05457}, 2018.

\bibitem[Cochran(1977)]{cochran1977sampling}
William~G. Cochran.
\newblock \emph{Sampling Techniques}.
\newblock Wiley, third edition, 1977.

\bibitem[Dekoninck et~al.(2026)Dekoninck, Jovanovi{\'c}, Gehrunger,
  R{\"o}gnvaldsson, Petrov, Sun, and Vechev]{dekoninck2026matharena}
Jasper Dekoninck, Nikola Jovanovi{\'c}, Tim Gehrunger, K{\'a}ri
  R{\"o}gnvaldsson, Ivo Petrov, Chenhao Sun, and Martin Vechev.
\newblock Beyond benchmarks: {MathArena} as an evaluation platform for
  mathematics with {LLMs}.
\newblock \emph{arXiv preprint arXiv:2605.00674}, 2026.

\bibitem[Ding et~al.(2024)Ding, Deng, Choo, Wu, Agrawal, Schwarzschild, Zhou,
  Goldstein, Langford, Anandkumar, and Huang]{ding2024easy2hard}
Mucong Ding, Chenghao Deng, Jocelyn Choo, Zichu Wu, Aakriti Agrawal, Avi
  Schwarzschild, Tianyi Zhou, Tom Goldstein, John Langford, Anima Anandkumar,
  and Furong Huang.
\newblock {Easy2Hard-Bench: Standardized Difficulty Labels for Profiling LLM
  Performance and Generalization}.
\newblock In \emph{Advances in Neural Information Processing Systems (Datasets
  and Benchmarks Track)}, 2024.

\bibitem[Dwork et~al.(2015)Dwork, Feldman, Hardt, Pitassi, Reingold, and
  Roth]{dwork2015reusable}
Cynthia Dwork, Vitaly Feldman, Moritz Hardt, Toniann Pitassi, Omer Reingold,
  and Aaron Roth.
\newblock The reusable holdout: Preserving validity in adaptive data analysis.
\newblock \emph{Science}, 349\penalty0 (6248):\penalty0 636--638, 2015.

\bibitem[Ethayarajh et~al.(2022)Ethayarajh, Choi, and
  Swayamdipta]{ethayarajh2022understanding}
Kawin Ethayarajh, Yejin Choi, and Swabha Swayamdipta.
\newblock Understanding dataset difficulty with $\mathcal{V}$-usable
  information.
\newblock In \emph{Proceedings of the 39th International Conference on Machine
  Learning}, volume 162 of \emph{Proceedings of Machine Learning Research},
  pages 5988--6008, 2022.

\bibitem[Fang and Santos(2019)]{fang2019inference}
Zheng Fang and Andres Santos.
\newblock Inference on directionally differentiable functions.
\newblock \emph{The Review of Economic Studies}, 86\penalty0 (1):\penalty0
  377--412, 2019.
\newblock \doi{10.1093/restud/rdy049}.

\bibitem[Glazer et~al.(2024)Glazer, Erdil, Besiroglu, Chicharro, Chen, Gunning,
  Olsson, Denain, Ho, Santos, J{\"a}rviniemi, Barnett, Sandler, Vrzala,
  Sevilla, Ren, Pratt, Levine, Barkley, Stewart, Grechuk, Grechuk, Enugandla,
  and Wildon]{glazer2024frontiermath}
Elliot Glazer, Ege Erdil, Tamay Besiroglu, Diego Chicharro, Evan Chen, Alex
  Gunning, Caroline~Falkman Olsson, Jean-Stanislas Denain, Anson Ho, Emily
  de~Oliveira Santos, Olli J{\"a}rviniemi, Matthew Barnett, Robert Sandler,
  Matej Vrzala, Jaime Sevilla, Qiuyu Ren, Elizabeth Pratt, Lionel Levine, Grant
  Barkley, Natalie Stewart, Bogdan Grechuk, Tetiana Grechuk, Shreepranav~Varma
  Enugandla, and Mark Wildon.
\newblock {FrontierMath: A Benchmark for Evaluating Advanced Mathematical
  Reasoning in AI}.
\newblock \emph{arXiv preprint arXiv:2411.04872}, 2024.

\bibitem[Goel et~al.(2025)Goel, Str{\"u}ber, Auzina, Chandra, Kumaraguru,
  Kiela, Prabhu, Bethge, and Geiping]{goel2025great}
Shashwat Goel, Joschka Str{\"u}ber, Ilze~Amanda Auzina, Karuna~K Chandra,
  Ponnurangam Kumaraguru, Douwe Kiela, Ameya Prabhu, Matthias Bethge, and Jonas
  Geiping.
\newblock {Great Models Think Alike and this Undermines AI Oversight}.
\newblock In \emph{Proceedings of the 42nd International Conference on Machine
  Learning (ICML)}, volume 267 of \emph{PMLR}, pages 19621--19678, 2025.

\bibitem[Guo et~al.(2025)Guo, Yang, Zhang, Song, et~al.]{deepseek2025r1}
Daya Guo, Dejian Yang, Haowei Zhang, Junxiao Song, et~al.
\newblock {DeepSeek-R1} incentivizes reasoning in {LLMs} through reinforcement
  learning.
\newblock \emph{Nature}, 645\penalty0 (8081):\penalty0 633--638, 2025.
\newblock \doi{10.1038/s41586-025-09422-z}.

\bibitem[Hendrycks et~al.(2021{\natexlab{a}})Hendrycks, Burns, Kadavath, Arora,
  Basart, Tang, Song, and Steinhardt]{hendrycks2021math}
Dan Hendrycks, Collin Burns, Saurav Kadavath, Akul Arora, Steven Basart, Eric
  Tang, Dawn Song, and Jacob Steinhardt.
\newblock Measuring mathematical problem solving with the {MATH} dataset.
\newblock In \emph{Proceedings of the Neural Information Processing Systems
  Track on Datasets and Benchmarks}, volume~1, 2021{\natexlab{a}}.

\bibitem[Hendrycks et~al.(2021{\natexlab{b}})Hendrycks, Zhao, Basart,
  Steinhardt, and Song]{hendrycks2021nae}
Dan Hendrycks, Kevin Zhao, Steven Basart, Jacob Steinhardt, and Dawn Song.
\newblock Natural adversarial examples.
\newblock In \emph{Proceedings of the IEEE/CVF Conference on Computer Vision
  and Pattern Recognition (CVPR)}, 2021{\natexlab{b}}.

\bibitem[Hochlehnert et~al.(2025)Hochlehnert, Bhatnagar, Udandarao, Albanie,
  Prabhu, and Bethge]{hochlehnert2025sober}
Andreas Hochlehnert, Hardik Bhatnagar, Vishaal Udandarao, Samuel Albanie, Ameya
  Prabhu, and Matthias Bethge.
\newblock A sober look at progress in language model reasoning: Pitfalls and
  paths to reproducibility.
\newblock In \emph{Conference on Language Modeling (COLM)}, 2025.

\bibitem[Hoeffding(1948)]{hoeffding1948class}
Wassily Hoeffding.
\newblock A class of statistics with asymptotically normal distribution.
\newblock \emph{The Annals of Mathematical Statistics}, 19\penalty0
  (3):\penalty0 293--325, 1948.
\newblock \doi{10.1214/aoms/1177730196}.

\bibitem[Holland and Wainer(1993)]{holland1993dif}
Paul~W. Holland and Howard Wainer, editors.
\newblock \emph{Differential Item Functioning}.
\newblock Lawrence Erlbaum Associates, Hillsdale, NJ, 1993.

\bibitem[Jain et~al.(2025)Jain, Han, Gu, Li, Yan, Zhang, Wang, Solar-Lezama,
  Sen, and Stoica]{jain2024livecodebench}
Naman Jain, King Han, Alex Gu, Wen-Ding Li, Fanjia Yan, Tianjun Zhang, Sida
  Wang, Armando Solar-Lezama, Koushik Sen, and Ion Stoica.
\newblock {LiveCodeBench: Holistic and Contamination Free Evaluation of Large
  Language Models for Code}.
\newblock In \emph{International Conference on Learning Representations
  (ICLR)}, 2025.

\bibitem[Kaushik et~al.(2021)Kaushik, Kiela, Lipton, and
  Yih]{kaushik2021efficacy}
Divyansh Kaushik, Douwe Kiela, Zachary~C. Lipton, and Wen-tau Yih.
\newblock {On the Efficacy of Adversarial Data Collection for Question
  Answering: Results from a Large-Scale Randomized Study}.
\newblock In \emph{Proceedings of the 59th Annual Meeting of the Association
  for Computational Linguistics and the 11th International Joint Conference on
  Natural Language Processing (Volume 1: Long Papers)}, pages 6618--6633, 2021.
\newblock \doi{10.18653/v1/2021.acl-long.517}.

\bibitem[Kazdan et~al.(2025)Kazdan, Sullivan, Schaeffer, Allouah, Yu, Levi, and
  Koyejo]{kazdan2025passk}
Joshua Kazdan, Colin Sullivan, Rylan Schaeffer, Youssef Allouah, Kyssen Yu,
  Noam Levi, and Sanmi Koyejo.
\newblock Efficient prediction of pass@k scaling in large language models.
\newblock \emph{arXiv preprint arXiv:2510.05197}, 2025.

\bibitem[Kazemi et~al.(2025)Kazemi, Fatemi, Bansal, Palowitch,
  et~al.]{kazemi2025bbeh}
Mehran Kazemi, Bahare Fatemi, Hritik Bansal, John Palowitch, et~al.
\newblock {BIG-Bench} extra hard.
\newblock In \emph{Proceedings of the 63rd Annual Meeting of the Association
  for Computational Linguistics (Volume 1: Long Papers)}, pages 26473--26501,
  2025.
\newblock \doi{10.18653/v1/2025.acl-long.1285}.

\bibitem[Kiela et~al.(2021)Kiela, Bartolo, Nie, Kaushik, Geiger,
  et~al.]{kiela2021dynabench}
Douwe Kiela, Max Bartolo, Yixin Nie, Divyansh Kaushik, Atticus Geiger, et~al.
\newblock Dynabench: Rethinking benchmarking in {NLP}.
\newblock In \emph{Proceedings of the 2021 Conference of the North American
  Chapter of the Association for Computational Linguistics: Human Language
  Technologies}, pages 4110--4124, 2021.
\newblock \doi{10.18653/v1/2021.naacl-main.324}.

\bibitem[Kim et~al.(2025)Kim, Garg, Peng, and Garg]{kim2025correlated}
Elliot~Myunghoon Kim, Avi Garg, Kenny Peng, and Nikhil Garg.
\newblock Correlated errors in large language models.
\newblock In \emph{Proceedings of the 42nd International Conference on Machine
  Learning (ICML)}, volume 267 of \emph{PMLR}, pages 30038--30066, 2025.

\bibitem[Kipnis et~al.(2025)Kipnis, Voudouris, Schulze~Buschoff, and
  Schulz]{kipnis2025metabench}
Alex Kipnis, Konstantinos Voudouris, Luca~M. Schulze~Buschoff, and Eric Schulz.
\newblock {metabench -- A Sparse Benchmark of Reasoning and Knowledge in Large
  Language Models}.
\newblock In \emph{International Conference on Learning Representations
  (ICLR)}, 2025.

\bibitem[Kwon et~al.(2023)Kwon, Li, Zhuang, Sheng, et~al.]{kwon2023vllm}
Woosuk Kwon, Zhuohan Li, Siyuan Zhuang, Ying Sheng, et~al.
\newblock Efficient memory management for large language model serving with
  {PagedAttention}.
\newblock \emph{arXiv preprint arXiv:2309.06180}, 2023.

\bibitem[Lalor et~al.(2016)Lalor, Wu, and Yu]{lalor2016building}
John~P. Lalor, Hao Wu, and Hong Yu.
\newblock {Building an Evaluation Scale using Item Response Theory}.
\newblock In \emph{Proceedings of the 2016 Conference on Empirical Methods in
  Natural Language Processing}, pages 648--657, 2016.
\newblock \doi{10.18653/v1/D16-1062}.

\bibitem[Lalor et~al.(2019)Lalor, Wu, and Yu]{lalor2019learning}
John~P. Lalor, Hao Wu, and Hong Yu.
\newblock {Learning Latent Parameters without Human Response Patterns: Item
  Response Theory with Artificial Crowds}.
\newblock In \emph{Proceedings of the 2019 Conference on Empirical Methods in
  Natural Language Processing and the 9th International Joint Conference on
  Natural Language Processing (EMNLP-IJCNLP)}, pages 4249--4259, 2019.
\newblock \doi{10.18653/v1/D19-1434}.

\bibitem[Le~Bras et~al.(2020)Le~Bras, Swayamdipta, Bhagavatula, Zellers,
  Peters, Sabharwal, and Choi]{lebras2020aflite}
Ronan Le~Bras, Swabha Swayamdipta, Chandra Bhagavatula, Rowan Zellers, Matthew
  Peters, Ashish Sabharwal, and Yejin Choi.
\newblock Adversarial filters of dataset biases.
\newblock In \emph{Proceedings of the 37th International Conference on Machine
  Learning}, volume 119 of \emph{PMLR}, pages 1078--1088, 2020.

\bibitem[Lehmann and Casella(1998)]{lehmann1998tpe}
E.~L. Lehmann and George Casella.
\newblock \emph{Theory of Point Estimation}.
\newblock Springer, 2 edition, 1998.

\bibitem[Lightman et~al.(2024)Lightman, Kosaraju, Burda, Edwards, Baker, Lee,
  Leike, Schulman, Sutskever, and Cobbe]{lightman2023verify}
Hunter Lightman, Vineet Kosaraju, Yuri Burda, Harrison Edwards, Bowen Baker,
  Teddy Lee, Jan Leike, John Schulman, Ilya Sutskever, and Karl Cobbe.
\newblock Let's verify step by step.
\newblock In \emph{International Conference on Learning Representations
  (ICLR)}, 2024.

\bibitem[Madaan et~al.(2024)Madaan, Singh, Schaeffer, Poulton,
  et~al.]{madaan2024variance}
Lovish Madaan, Aaditya~K. Singh, Rylan Schaeffer, Andrew Poulton, et~al.
\newblock Quantifying variance in evaluation benchmarks.
\newblock \emph{arXiv preprint arXiv:2406.10229}, 2024.

\bibitem[Maia~Polo et~al.(2024)Maia~Polo, Weber, Choshen, Sun, Xu, and
  Yurochkin]{polo2024tinybenchmarks}
Felipe Maia~Polo, Lucas Weber, Leshem Choshen, Yuekai Sun, Gongjun Xu, and
  Mikhail Yurochkin.
\newblock {tinyBenchmarks}: Evaluating {LLMs} with fewer examples.
\newblock In \emph{Proceedings of the 41st International Conference on Machine
  Learning}, volume 235 of \emph{PMLR}, pages 34303--34326, 2024.

\bibitem[Mart{\'\i}nez-Plumed et~al.(2019)Mart{\'\i}nez-Plumed, Prud{\^e}ncio,
  Mart{\'\i}nez-Us{\'o}, and Hern{\'a}ndez-Orallo]{martinezplumed2019irt}
Fernando Mart{\'\i}nez-Plumed, Ricardo B.~C. Prud{\^e}ncio, Adolfo
  Mart{\'\i}nez-Us{\'o}, and Jos{\'e} Hern{\'a}ndez-Orallo.
\newblock Item response theory in {AI}: Analysing machine learning classifiers
  at the instance level.
\newblock \emph{Artificial Intelligence}, 271:\penalty0 18--42, 2019.
\newblock \doi{10.1016/j.artint.2018.09.004}.

\bibitem[{MathArena}(2025)]{matharena2025apex}
{MathArena}.
\newblock {MathArena Apex}: Unconquered final-answer problems.
\newblock \url{https://matharena.ai/apex}, 2025.
\newblock Accessed 2026-11-12.

\bibitem[Miller(2024)]{miller2024errorbars}
Evan Miller.
\newblock Adding error bars to evals: A statistical approach to language model
  evaluations.
\newblock \emph{arXiv preprint arXiv:2411.00640}, 2024.

\bibitem[Miller et~al.(2021)Miller, Taori, Raghunathan, Sagawa, Koh, Shankar,
  Liang, Carmon, and Schmidt]{miller2021accuracy}
John Miller, Rohan Taori, Aditi Raghunathan, Shiori Sagawa, Pang~Wei Koh,
  Vaishaal Shankar, Percy Liang, Yair Carmon, and Ludwig Schmidt.
\newblock Accuracy on the line: On the strong correlation between
  out-of-distribution and in-distribution generalization.
\newblock In \emph{Proceedings of the 38th International Conference on Machine
  Learning (ICML)}, 2021.

\bibitem[Muennighoff et~al.(2025)Muennighoff, Yang, Shi, Li, Fei-Fei,
  Hajishirzi, Zettlemoyer, Liang, Cand{\`e}s, and Hashimoto]{muennighoff2025s1}
Niklas Muennighoff, Zitong Yang, Weijia Shi, Xiang~Lisa Li, Li~Fei-Fei,
  Hannaneh Hajishirzi, Luke Zettlemoyer, Percy Liang, Emmanuel Cand{\`e}s, and
  Tatsunori Hashimoto.
\newblock {s1: Simple test-time scaling}.
\newblock In \emph{Proceedings of the 2025 Conference on Empirical Methods in
  Natural Language Processing}, pages 20275--20321, 2025.
\newblock \doi{10.18653/v1/2025.emnlp-main.1025}.

\bibitem[Neyman and Scott(1948)]{neyman1948consistent}
J.~Neyman and Elizabeth~L. Scott.
\newblock Consistent estimates based on partially consistent observations.
\newblock \emph{Econometrica}, 16\penalty0 (1), 1948.
\newblock \doi{10.2307/1914288}.

\bibitem[Nie et~al.(2020)Nie, Williams, Dinan, Bansal, Weston, and
  Kiela]{nie2020anli}
Yixin Nie, Adina Williams, Emily Dinan, Mohit Bansal, Jason Weston, and Douwe
  Kiela.
\newblock Adversarial {NLI}: A new benchmark for natural language
  understanding.
\newblock In \emph{Proceedings of the 58th Annual Meeting of the Association
  for Computational Linguistics}, pages 4885--4901, 2020.

\bibitem[Northcutt et~al.(2021)Northcutt, Athalye, and
  Mueller]{northcutt2021pervasive}
Curtis~G. Northcutt, Anish Athalye, and Jonas Mueller.
\newblock Pervasive label errors in test sets destabilize machine learning
  benchmarks.
\newblock In \emph{Proceedings of the Neural Information Processing Systems
  Track on Datasets and Benchmarks}, 2021.

\bibitem[Ott et~al.(2022)Ott, Barbosa-Silva, Blagec, Brauner, and
  Samwald]{ott2022mapping}
Simon Ott, Adriano Barbosa-Silva, Kathrin Blagec, Jan Brauner, and Matthias
  Samwald.
\newblock {Mapping global dynamics of benchmark creation and saturation in
  artificial intelligence}.
\newblock \emph{Nature Communications}, 13:\penalty0 6793, 2022.

\bibitem[Phang et~al.(2022)Phang, Chen, Huang, and
  Bowman]{phang2021adversarial}
Jason Phang, Angelica Chen, William Huang, and Samuel~R. Bowman.
\newblock Adversarially constructed evaluation sets are more challenging, but
  may not be fair.
\newblock In \emph{Proceedings of the First Workshop on Dynamic Adversarial
  Data Collection}, page~62. Association for Computational Linguistics, 2022.
\newblock \doi{10.18653/v1/2022.dadc-1.8}.
\newblock Full version: arXiv:2111.08181.

\bibitem[{Qwen Team}(2024)]{qwen25}
{Qwen Team}.
\newblock Qwen2.5 technical report.
\newblock \emph{arXiv preprint arXiv:2412.15115}, 2024.

\bibitem[Rasch(1960)]{rasch1960probabilistic}
Georg Rasch.
\newblock \emph{Probabilistic Models for Some Intelligence and Attainment
  Tests}.
\newblock Danish Institute for Educational Research, Copenhagen, 1960.

\bibitem[Recht et~al.(2019)Recht, Roelofs, Schmidt, and
  Shankar]{recht2019imagenet}
Benjamin Recht, Rebecca Roelofs, Ludwig Schmidt, and Vaishaal Shankar.
\newblock Do {ImageNet} classifiers generalize to {ImageNet}?
\newblock In \emph{Proceedings of the 36th International Conference on Machine
  Learning (ICML)}, 2019.

\bibitem[Reckase(2009)]{reckase2009mirt}
Mark~D. Reckase.
\newblock \emph{Multidimensional Item Response Theory}.
\newblock Springer, New York, 2009.
\newblock \doi{10.1007/978-0-387-89976-3}.

\bibitem[Rein et~al.(2024)Rein, Hou, Stickland, Petty, Pang, Dirani, Michael,
  and Bowman]{rein2023gpqa}
David Rein, Betty~Li Hou, Asa~Cooper Stickland, Jackson Petty, Richard~Yuanzhe
  Pang, Julien Dirani, Julian Michael, and Samuel~R. Bowman.
\newblock {GPQA: A Graduate-Level Google-Proof Q\&A Benchmark}.
\newblock In \emph{First Conference on Language Modeling (COLM)}, 2024.

\bibitem[Rodriguez et~al.(2021)Rodriguez, Barrow, Hoyle, Lalor, Jia, and
  Boyd-Graber]{rodriguez2021evaluation}
Pedro Rodriguez, Joe Barrow, Alexander~Miserlis Hoyle, John~P. Lalor, Robin
  Jia, and Jordan Boyd-Graber.
\newblock Evaluation examples are not equally informative: How should that
  change {NLP} leaderboards?
\newblock In \emph{Proceedings of the 59th Annual Meeting of the Association
  for Computational Linguistics and the 11th International Joint Conference on
  Natural Language Processing (Volume 1: Long Papers)}, pages 4486--4503, 2021.

\bibitem[Ruan et~al.(2024)Ruan, Maddison, and Hashimoto]{ruan2024observational}
Yangjun Ruan, Chris~J. Maddison, and Tatsunori Hashimoto.
\newblock Observational scaling laws and the predictability of language model
  performance.
\newblock In \emph{Advances in Neural Information Processing Systems},
  volume~37, 2024.
\newblock \doi{10.52202/079017-0506}.

\bibitem[Sakaguchi et~al.(2019)Sakaguchi, Le~Bras, Bhagavatula, and
  Choi]{sakaguchi2019winogrande}
Keisuke Sakaguchi, Ronan Le~Bras, Chandra Bhagavatula, and Yejin Choi.
\newblock {WinoGrande}: An adversarial {W}inograd schema challenge at scale.
\newblock \emph{arXiv preprint arXiv:1907.10641}, 2019.

\bibitem[Shao and Tu(1995)]{shao1995jackknife}
Jun Shao and Dongsheng Tu.
\newblock \emph{The Jackknife and Bootstrap}.
\newblock Springer Series in Statistics. Springer, 1995.
\newblock \doi{10.1007/978-1-4612-0795-5}.

\bibitem[Sung et~al.(2025)Sung, Gor, Fleisig, Mondal, and
  Boyd-Graber]{sung2024advscore}
Yoo~Yeon Sung, Maharshi Gor, Eve Fleisig, Ishani Mondal, and Jordan
  Boyd-Graber.
\newblock Is your benchmark truly adversarial? {AdvScore}: Evaluating
  human-grounded adversarialness.
\newblock In \emph{Proceedings of the 2025 Conference of the Nations of the
  Americas Chapter of the Association for Computational Linguistics: Human
  Language Technologies (Volume 1: Long Papers)}, pages 623--642, 2025.
\newblock \doi{10.18653/v1/2025.naacl-long.27}.

\bibitem[Suzgun et~al.(2023)Suzgun, Scales, Sch{\"a}rli, Gehrmann, Tay, Chung,
  Chowdhery, Le, Chi, Zhou, and Wei]{suzgun2023bbh}
Mirac Suzgun, Nathan Scales, Nathanael Sch{\"a}rli, Sebastian Gehrmann, Yi~Tay,
  Hyung~Won Chung, Aakanksha Chowdhery, Quoc~V. Le, Ed~H. Chi, Denny Zhou, and
  Jason Wei.
\newblock {Challenging BIG-Bench Tasks and Whether Chain-of-Thought Can Solve
  Them}.
\newblock In \emph{Findings of the Association for Computational Linguistics:
  ACL 2023}, pages 13003--13051, 2023.
\newblock \doi{10.18653/v1/2023.findings-acl.824}.

\bibitem[Swayamdipta et~al.(2020)Swayamdipta, Schwartz, Lourie, Wang,
  Hajishirzi, Smith, and Choi]{swayamdipta2020cartography}
Swabha Swayamdipta, Roy Schwartz, Nicholas Lourie, Yizhong Wang, Hannaneh
  Hajishirzi, Noah~A. Smith, and Yejin Choi.
\newblock Dataset cartography: Mapping and diagnosing datasets with training
  dynamics.
\newblock In \emph{Proceedings of the 2020 Conference on Empirical Methods in
  Natural Language Processing (EMNLP)}, pages 9275--9293. Association for
  Computational Linguistics, 2020.
\newblock \doi{10.18653/v1/2020.emnlp-main.746}.

\bibitem[{Team Olmo}(2025)]{olmo2025olmo3}
{Team Olmo}.
\newblock Olmo 3.
\newblock \emph{arXiv preprint arXiv:2512.13961}, 2025.

\bibitem[Tian et~al.(2017)Tian, Kong, and Valiant]{tian2017populations}
Kevin Tian, Weihao Kong, and Gregory Valiant.
\newblock Learning populations of parameters.
\newblock In \emph{Advances in Neural Information Processing Systems},
  volume~30, 2017.

\bibitem[Tironi et~al.(2026)Tironi, Maia~Polo, and
  Mesquita]{tironi2026fewtrials}
Gustavo Tironi, Felipe Maia~Polo, and Diego Mesquita.
\newblock Few trials, many metrics: Beta mixtures for low-budget ai evaluation.
\newblock \emph{arXiv preprint arXiv:2611.00474}, 2026.

\bibitem[Vania et~al.(2021)Vania, Htut, Huang, Mungra, Pang, Phang, Liu, Cho,
  and Bowman]{vania2021comparing}
Clara Vania, Phu~Mon Htut, William Huang, Dhara Mungra, Richard~Yuanzhe Pang,
  Jason Phang, Haokun Liu, Kyunghyun Cho, and Samuel~R. Bowman.
\newblock Comparing test sets with item response theory.
\newblock In \emph{Proceedings of the 59th Annual Meeting of the Association
  for Computational Linguistics and the 11th International Joint Conference on
  Natural Language Processing (Volume 1: Long Papers)}, pages 1141--1158, 2021.

\bibitem[Vendrow et~al.(2025)Vendrow, Vendrow, Beery, and
  Madry]{vendrow2025reliability}
Joshua Vendrow, Edward Vendrow, Sara Beery, and Aleksander Madry.
\newblock Do large language model benchmarks test reliability?
\newblock \emph{arXiv preprint arXiv:2502.03461}, 2025.

\bibitem[Vinayak et~al.(2019)Vinayak, Kong, Valiant, and
  Kakade]{vinayak2019mle}
Ramya~Korlakai Vinayak, Weihao Kong, Gregory Valiant, and Sham Kakade.
\newblock Maximum likelihood estimation for learning populations of parameters.
\newblock In \emph{Proceedings of the 36th International Conference on Machine
  Learning}, volume~97 of \emph{PMLR}, pages 6448--6457, 2019.

\bibitem[Wallace et~al.(2022)Wallace, Williams, Jia, and
  Kiela]{wallace2022analyzing}
Eric Wallace, Adina Williams, Robin Jia, and Douwe Kiela.
\newblock {Analyzing Dynamic Adversarial Training Data in the Limit}.
\newblock In \emph{Findings of the Association for Computational Linguistics:
  ACL 2022}, pages 202--217, 2022.
\newblock \doi{10.18653/v1/2022.findings-acl.18}.

\bibitem[Wang et~al.(2024)Wang, Ma, Zhang, Ni, Chandra,
  et~al.]{wang2024mmlupro}
Yubo Wang, Xueguang Ma, Ge~Zhang, Yuansheng Ni, Abhranil Chandra, et~al.
\newblock {MMLU-Pro}: A more robust and challenging multi-task language
  understanding benchmark.
\newblock In \emph{Advances in Neural Information Processing Systems, Datasets
  and Benchmarks Track}, 2024.

\bibitem[Wei et~al.(2024)Wei, Nguyen, Chung, Jiao, Papay, Glaese, Schulman, and
  Fedus]{wei2024simpleqa}
Jason Wei, Karina Nguyen, Hyung~Won Chung, Yunxin~Joy Jiao, Spencer Papay,
  Amelia Glaese, John Schulman, and William Fedus.
\newblock {Measuring short-form factuality in large language models}.
\newblock \emph{arXiv preprint arXiv:2411.04368}, 2024.

\bibitem[Wei et~al.(2025)]{wei2025browsecomp}
Jason Wei et~al.
\newblock {BrowseComp}: A simple yet challenging benchmark for browsing agents.
\newblock \emph{arXiv preprint arXiv:2504.12516}, 2025.

\bibitem[White et~al.(2025)White, Dooley, Roberts, Pal, Feuer, Jain,
  Shwartz-Ziv, Jain, Saifullah, Dey, Shubh-Agrawal, Sandha, Naidu, Hegde,
  LeCun, Goldstein, Neiswanger, and Goldblum]{white2025livebench}
Colin White, Samuel Dooley, Manley Roberts, Arka Pal, Ben Feuer, Siddhartha
  Jain, Ravid Shwartz-Ziv, Neel Jain, Khalid Saifullah, Sreemanti Dey,
  Shubh-Agrawal, Sandeep~Singh Sandha, Siddartha Naidu, Chinmay Hegde, Yann
  LeCun, Tom Goldstein, Willie Neiswanger, and Micah Goldblum.
\newblock {LiveBench: A Challenging, Contamination-Limited LLM Benchmark}.
\newblock In \emph{International Conference on Learning Representations
  (ICLR)}, 2025.

\bibitem[Yang et~al.(2025)Yang, Li, Yang, Zhang, et~al.]{yang2025qwen3}
An~Yang, Anfeng Li, Baosong Yang, Beichen Zhang, et~al.
\newblock Qwen3 technical report.
\newblock \emph{arXiv preprint arXiv:2505.09388}, 2025.

\bibitem[Ye et~al.(2025)Ye, Huang, Xiao, Chern, Xia, and Liu]{ye2025limo}
Yixin Ye, Zhen Huang, Yang Xiao, Ethan Chern, Shijie Xia, and Pengfei Liu.
\newblock {LIMO: Less is More for Reasoning}.
\newblock In \emph{Conference on Language Modeling (COLM)}, 2025.

\bibitem[Yu et~al.(2025)Yu, Zhang, Zhu, Yuan, et~al.]{yu2025dapo}
Qiying Yu, Zheng Zhang, Ruofei Zhu, Yufeng Yuan, et~al.
\newblock {DAPO}: An open-source {LLM} reinforcement learning system at scale.
\newblock In \emph{Advances in Neural Information Processing Systems},
  volume~38, 2025.

\bibitem[Zellers et~al.(2018)Zellers, Bisk, Schwartz, and
  Choi]{zellers2018swag}
Rowan Zellers, Yonatan Bisk, Roy Schwartz, and Yejin Choi.
\newblock {SWAG}: A large-scale adversarial dataset for grounded commonsense
  inference.
\newblock In \emph{Proceedings of the 2018 Conference on Empirical Methods in
  Natural Language Processing}, pages 93--104, 2018.
\newblock \doi{10.18653/v1/D18-1009}.

\bibitem[Zellers et~al.(2019)Zellers, Holtzman, Bisk, Farhadi, and
  Choi]{zellers2019hellaswag}
Rowan Zellers, Ari Holtzman, Yonatan Bisk, Ali Farhadi, and Yejin Choi.
\newblock {HellaSwag: Can a Machine Really Finish Your Sentence?}
\newblock In \emph{Proceedings of the 57th Annual Meeting of the Association
  for Computational Linguistics}, pages 4791--4800, 2019.
\newblock \doi{10.18653/v1/P19-1472}.

\bibitem[Zhang et~al.(2024)Zhang, Lyu, Liu, and Ma]{zhang2024collaborative}
Qiyuan Zhang, Fuyuan Lyu, Xue Liu, and Chen Ma.
\newblock Collaborative performance prediction for large language models.
\newblock In \emph{Proceedings of the 2024 Conference on Empirical Methods in
  Natural Language Processing}, pages 2576--2596, 2024.
\newblock \doi{10.18653/v1/2024.emnlp-main.150}.

\bibitem[Zhang and {Math-AI Team}(2025)]{aime25}
Yifan Zhang and {Math-AI Team}.
\newblock {AIME} 2025 problems, a curated dataset copy (math-ai/aime25).
\newblock \url{https://huggingface.co/datasets/math-ai/aime25}, 2025.

\bibitem[Zhuang et~al.(2025)Zhuang, Liu, Pardos, Kyllonen, Zu, Huang, Wang, and
  Chen]{zhuang2025position}
Yan Zhuang, Qi~Liu, Zachary~A. Pardos, Patrick~C. Kyllonen, Jiyun Zu, Zhenya
  Huang, Shijin Wang, and Enhong Chen.
\newblock {Position: AI Evaluation Should Learn from How We Test Humans}.
\newblock In \emph{International Conference on Machine Learning (ICML),
  Position Paper Track}, 2025.

\end{thebibliography}

\appendix
\section{Estimator check in simulation}
\label{app:sim}

\paragraph{Exactness.} On the real data, the estimator equals exhaustive enumeration of every choice of filter
attempts to within $10^{-15}$ in five cases: Qwen3-4B-Instruct-2507's own residual accuracy after four failed attempts,
a two-model filter (three and two attempts) scored on one of its own models, two held-out cases, and
Equation~\ref{eq:cross} for R1-Distill-Qwen-7B.

\paragraph{Simulation calibrated to the data.} We take as true per-problem solve rates the posterior means under a beta prior
fitted to each model's 8k results by maximum marginal (beta-binomial) likelihood, for the eight models with 16
attempts each (the quantities below use the seven-model analysis, plus Olmo-3.1-32B-Instruct's own residual), and simulate 400 benchmarks,
each resampling the 1,073 problems and then drawing every attempt; each benchmark gets 400 bootstrap resamples. The
target is the ratio of expectations under the true solve rates. Posterior means are never exactly zero, so the
problems that no model solves, about a third of the strongest filter model's kept set in these eight-model data
(38.5\% with seven models), are simulated as rarely solvable;
coverage could differ if some of them are unsolvable. Attempts are drawn independently given the problem, so the
simulation checks the estimator and the bootstrap under that assumption, not shared random streams, invalid keys or
other dependence; with 400 benchmarks, a coverage estimate has a Monte Carlo standard error of about 1.2 points.

\begin{center}
\small
\resizebox{\linewidth}{!}{%
\begin{tabular}{lcc}
\toprule
Quantity & $|$bias$|$, mean / max (points) & 95\% interval coverage, mean / min \\
\midrule
Single-model filters, four attempts (all 49 cells) & 0.05 / 0.18 & 0.935 / 0.907 \\
H1 differences (mean held-out minus own) & 0.04 / 0.11 & 0.935 / 0.920 \\
Two-model filters, four attempts each & 0.04 / 0.10 & 0.934 / 0.897 \\
Qwen3-4B-Instruct-2507 with 15 failed attempts (7 cells) & 0.05 / 0.11 & 0.919 / 0.907 \\
Olmo-3.1-32B-Instruct's own, four failed attempts & 0.03 & 0.935 \\
\bottomrule
\end{tabular}%
}
\end{center}

The estimator's bias is below 0.2 points in every cell, including the smallest kept sets, and the percentile intervals
cover 89.7--96\% of the time (mean 93.5\%; the table gives the mean and minimum over its cells), slightly below
nominal. The equal-yield difference of selected filters is
different (100 benchmarks with 100 resamples each): selection pulls the estimate toward zero (true $-1.1$, mean
estimate $-0.8$ at a kept share of 25\%; true $+2.2$, mean $+1.0$ at 35\%), and its intervals cover 100\% and 89\% of
the time, which is why we treat those intervals as approximate.

\paragraph{The split-sample procedure.} We simulate the split-sample procedure of Section~\ref{sec:h2} with both
allocations of attempts (equal, and any split): 200 benchmarks for each token budget and allocation, with true solve rates
fitted to the seven models' 8k or 32k data as above; each estimate averages 50 halvings and each interval 200
resamples of 100 halvings (no correction for halving noise), and the selection is computed with a vectorized
implementation that reproduces the original exactly on test halvings. For its own target, the expected true difference
between the filters it selects (their residual accuracies and kept shares under the true solve rates, with the same interpolation for the matched contrast, so the reference mixture is re-matched at the true shares; coverage concerns this oracle-matched contrast, not the true difference of the mixture built from scoring-half estimates), the procedure is close to unbiased: within 0.15 points at every target, token budget
and allocation for both the unmatched and the matched contrast, except the interpolated matched contrast at 40\% with equal attempts
at 32k, which is 0.6 points too high (with any split the bias there is $-0.06$; for the fine-grid reference of
Table~\ref{tab:matched} it is $+0.18$, below). Its percentile intervals cover that target 88--99\% of the time pointwise (Monte
Carlo standard error about 1.5--2 points); basic intervals, which re-center the bootstrap distribution on the point
estimate, cover it only 41--88\% of the time, so we use percentile intervals. Over all six targets jointly, percentile
intervals cover 74--92\% of the time and simultaneous max-$|t|$ intervals 77--89\%, below the nominal 95\%; we
therefore also calibrate the simultaneous critical value in the simulation itself (the 95th percentile, over simulated
benchmarks, of the largest absolute standardized error over the six targets: 3.0--3.7 across token budgets, allocations and
contrasts) and apply it to the data (Section~\ref{sec:h2}, Table~\ref{tab:matched}). To check this calibration independently we simulated
fresh benchmarks with disjoint seeds (400 at 32k and 200 at 8k per allocation), with the mixture references of
Section~\ref{sec:h2}. The critical values calibrated on the first 200 cover jointly in 94--97.5\% of the fresh benchmarks
for the unmatched and interpolated contrasts; for the fine-grid mixture reference, calibrated on half of the fresh
benchmarks and checked on the other half (100--200 each), 90--97\% (89--96.5\% for the six-target reference).
Table~\ref{tab:matched} uses the critical values over all fresh benchmarks of a setting (2.8--3.8 for the fine-grid
reference); a bootstrap over benchmarks gives them a Monte Carlo uncertainty of about $\pm 0.3$, and with the upper end
of that range the 15\% interval with equal attempts at 32k reaches zero while the 20\%, 30\% and 35\% intervals still
exclude it. Under a rougher latent-rate specification, the observed solve rates taken as the truth (many exactly zero),
these critical values cover jointly in 93.5--98\% at 32k. For the fine-grid reference the estimate is within 0.3 points
of its target in every cell (largest $-0.28$, at 30\% with any split at 32k), and its percentile intervals cover the
target 87--99\% of the time pointwise except at 30\% with equal attempts at 32k (74\%). The target here is the expected
true difference over repeated benchmarks; each benchmark's own selected filters have a true difference that its
percentile intervals cover 57--99\% of the time (fine-grid reference), least at that cell. The simulated estimates average 50 halvings and the
simulated intervals 100, against 1,000 and 200 for the data; the extra halving noise widens the simulated errors more
than their standard deviations, so the calibrated critical values are, if anything, slightly conservative for the data. The procedure does not estimate the difference between the best filters the true solve rates would pick,
which its intervals cover as rarely as 0--20\% at some targets (0--99\% across targets), because choosing on half the problems often picks other
filters. In the simulation calibrated to the 32k data, the expected matched difference itself (fine-grid reference, any split) is
$-1.5$ and $-1.8$ points at 15\% and 20\% and $+1.8$ at 40\%, close to the data's $-1.5$, $-1.4$ and $+1.4$ (Table~\ref{tab:matched}), as expected for a truth fitted to these data (so not independent evidence); at 40\% it averages over the held-out models that can be matched there.

\section{The eighth model in detail}
\label{app:olmo32}

Olmo-3.1-32B-Instruct was run with the same decoding protocol: 8 attempts per problem at 8k with the main seed,
continued to 32k, and 8 more sampled with a 32k context and seed 100 alongside the replication of
Section~\ref{sec:rep} (whose streams, 100--107, are disjoint from the main seed's 0--7), which also give 8k outcomes
when cut at 8,192 tokens; Appendix~\ref{app:rep} gives the history of this run's plan. With 16 attempts per problem at
each token budget, it scores 72.3\% at 8k (17.3\% of attempts truncated), between Olmo-3-7B-Instruct and
Qwen3-4B-Instruct-2507, and 81.8\% at 32k (0.5\% truncated), the strongest of the eight. The two halves of its
attempts agree: the seed-0 and seed-100 attempts score 72.5\% and 72.2\% at 8k (difference 0.3 points [$-0.6$, 1.1],
2,000 resamples; per-problem solve rates correlate at 0.93) and 81.8\% and 81.8\% at 32k (0.1 [$-0.8$, 0.9]; 0.90).

With eight models at 8k, H1 holds for all eight filter models; for Olmo-3.1-32B-Instruct, whose H1 difference P8
asked us to report without a predicted direction, the difference is small (7.5\% own, 9.0\% for the others on average;
1.5 points [$-0.2$, 3.3]), as it is for the other strongest filter model (Qwen3-4B-Instruct-2507: 2.7 points
[0.3, 5.2] with eight models). Splitting attempts lowers held-out accuracy by 6.7 points [6.2, 7.3] (H2); H3, with its
matching rule applied to four same-family pairs, holds as specified (4.4 points [3.6, 5.1]). The three strength-matched
comparisons disagree in sign: cross-family pairs do better than the R1-Distill pair by 3.7 points [2.1, 5.4] and than
the Qwen3 pair by 0.5 [$-0.8$, 1.8], but the Olmo pair, the only same-family pair outside the Qwen-related families, does better
than its cross-family match by 2.3 points [0.2, 4.3] (average 0.7 [$-0.1$, 1.4] for cross-family pairs; regression
2.0 [1.6, 2.5]; jackknife standard error over models 3.3). H4 holds ($\rho = 0.75$, with Qwen3-4B-Instruct-2507 as the
best single filter; the one-sided 5\% cutoff for seven held-out models is about 0.71). The hinge predicts left-out
models with an error of 3.5 points and the Rasch model with 2.4. As a held-out model, Olmo-3.1-32B-Instruct scores
15--18\% on the sets kept by the two models closest to it in strength and 23.3--60.3\% on those kept by the five
weakest models.

At 32k, H1 fails for one filter model: Olmo-3.1-32B-Instruct, now the strongest, scores 10.5\% on its own kept set and
the other seven 10.2\% on average (difference $-0.3$ points [$-3.3$, 2.9]). Its 16 attempts are 8 continued seed-0 and
8 fresh seed-100 attempts, and the difference depends on the half used: $-2.3$ points on the seed-0 half and $+0.8$ on
the seed-100 half (at 8k, $+1.3$ and $+1.0$), so even its sign is not settled. Its own residual accuracy is 12.1\% on the
continued half and 10.2\% on the fresh half, consistent in sign with the 1.5-point gap between fresh and continued
attempts on Olmo-3-7B-Instruct's own 8k-kept set (a different estimand; Appendix~\ref{app:rep}). With the seven other models on their fresh seed-100
attempts as well, the difference is $+0.1$ points [$-2.8$, 3.4] with all 16 attempts and $+1.2$ [$-2.4$, 5.0] with the
fresh half alone (2,000 resamples), so the failure may partly reflect continuation, and we use it as evidence in
neither direction. All of Olmo-3.1-32B-Instruct's held-out
models are weaker, and the eight-model hinge, fitted on all 56 pairs including these seven, puts their mean at 10.7\% (9.9\% with the seven-model fit that excludes Olmo-3.1-32B-Instruct), close to the 10.2\% observed, and its own residual accuracy rests on a kept set of 7.5\% of the pool; the interval, not these
references, is the evidence: it includes zero and excludes a reversal of more than 3.3 points. Against a model of its
own strength (Section~\ref{sec:h1}), the only measurement is the closest actual model, Qwen3-4B-Instruct-2507, which
scores 2.4 points [$-0.8$, 6.2] more (models within five points held fixed, 2,000 resamples; 4.0 [$-0.5$, 8.8] with
every model on fresh attempts). The hinge and Rasch
predictions put such a model 8.0 [5.6, 10.3] and 10.9 points [7.1, 15.3] above Olmo-3.1-32B-Instruct's own residual
accuracy, but both are extrapolations: the hinge must extrapolate to predict Olmo-3.1-32B-Instruct as a held-out model (error 9.3 points;
4.1 over all models), and the Rasch model must extrapolate too, in ability rather than in the gap (its ability for
Olmo-3.1-32B-Instruct lies above every fitted ability), with a smaller error (3.5; 3.2 over all models). H2 (a
reduction of 8.7 points [8.1, 9.5]) and H4 ($\rho = 0.79$) hold, and the family effect is again inconsistent:
same-family pairs do better than their matches for the Olmo and Qwen3 pairs (1.6 [$-1.3$, 4.3] and 1.9 points
[0.3, 3.7]) and worse for the R1-Distill pair (4.9 [2.6, 7.0]), an average of 0.5 points [$-0.8$, 1.8] for
cross-family pairs (regression 1.6 [1.0, 2.3], jackknife standard error 2.2). Across token budgets, Olmo-3.1-32B-Instruct
solves 32.3\% of the set it kept at 8k when scored at 32k, against 7.5\% at 8k.

\section{Model-card decoding settings in detail}
\label{app:decoding}

The recommended settings, read from each model's generation configuration at its pinned revision, are: temperature 0.6, top-p
0.95 and top-k 20 for Qwen3-1.7B; temperature 0.7, top-p 0.8 and top-k 20 for Qwen3-4B-Instruct-2507 and both Qwen2.5
models, which add a repetition penalty of 1.1 (1.5B) and 1.05 (7B); temperature 0.6 and top-p 0.95 for the R1-Distill
models and Olmo-3-7B-Instruct. Everything else (problems, prompt, 16 attempts, seed, software, revisions) was unchanged. Because the seed was
reused, some attempts reproduce the main run's text (up to 6.9\% of attempts for Olmo-3-7B-Instruct and 3.5\% for
Qwen3-4B-Instruct-2507, at most 2\% for the others, against at most 0.5\% at shifted attempt indices), so the two runs
are not independent; Appendix~\ref{app:rep} compares the change with the seed-to-seed agreement.

The settings change little. Accuracy moves by at most 0.8 points for six models and falls by 2.5 points for
Qwen2.5-1.5B-Instruct, whose truncated share falls from 4.3\% to 1.1\%; the other truncated shares move by at most 0.9
points, and per-problem solve rates correlate at 0.93--0.98 between the two protocols. Of the four predictions with a
direction, three held (P1--P3):
H1 holds for all seven filter models (smallest difference 1.5 points [$-0.8$, 4.0], again for
Qwen3-4B-Instruct-2507); splitting eight attempts over two filter models lowers held-out accuracy by 6.6 points
[6.1, 7.2] (H2); and the hinge (knot 9 points below the filter model, slope 0.97) beats a straight line in
leave-one-model-out error (4.3 against 7.7 points), with the Rasch model better again (3.0 points). Held-out models
weaker than the filter model score 2.3--12.6\%, and at an equal kept-set size the best two-model filter is again not
reliably better than the best single-model filter (differences of $-1.0$ to $+2.1$ points, every interval including
zero). The prediction that failed was that the repetition penalty would lower the share of the Qwen2.5 models'
truncated attempts that end in a repetition loop: it rose, from 60\% to 71\% and from 76\% to 79\%, although for
Qwen2.5-1.5B-Instruct the penalty cuts truncation enough that looping attempts fall from 2.6\% to 0.8\% of all its
attempts. Beyond the predictions, H3 holds as specified (5.9 points [4.9, 6.8]), the strength-matched comparisons
favor cross-family pairs by 1.1 points [0.3, 2.0] on average and the regression gives 3.1 points [2.6, 3.7], close to
the common protocol; H4 fails again, by more ($\rho = 0.43$ against 0.60).

\section{The replication in detail}
\label{app:rep}

\paragraph{Construction.} The 32k analysis reuses the 8k attempts, and all main runs share one seed. To test whether the results depend on
either, we sampled 16 new attempts per problem for all seven models with a new seed, the common
protocol and a context of 32,768 tokens, sampled from scratch (each request's generation limit is the context minus
the prompt; the run files' \texttt{max\_tokens} field, 8,192, is the script's unused default). An attempt sampled this way and cut at 8,192 generated
tokens would, in ideal ancestral sampling, be distributed exactly as one sampled with the 8,192-token budget (in
practice up to numerical differences between runs), so each new attempt gives an 8k outcome
(correct only if it finished correctly within 8,192 tokens) and a 32k outcome; the same technique simulated a smaller token budget in \citet{anand2026filter}. vLLM gives sample $i$ of a request with seed $s$ the random stream of seed $s+i$, so we
used seed 100, whose streams (100--115) are disjoint from those of the seed-0 and seed-1 runs (the seven models share them, as the main runs share those of seed 0); no new attempt shares a stream with a seed-0 attempt, and texts
coincide only as often as two attempts of one run do, through short identical answers (at most 0.47\% of attempts, at
about the same rate at every attempt-index shift). This repeats the main analyses at both token budgets on
new attempts for the same problems; it tests dependence on the sampled attempts and on the continuation method, not
generality to other problems or models. It was run under four predictions (P7 and P9--P11) written before the runs and
hashed locally; the same predictions had been written for an earlier rerun that turned out not to be independent, and
their outcome there was known when they were restated (P7, P10 and P11 held; P9 held except that one filter model's
H1 interval, at 32k, included zero). The plan's history follows.

\paragraph{History of the plan.} The replication went through three written addenda to the plan, each written and
hashed locally before its runs. The first (for the two R1-Distill models, with seed 1) stated P6 (fresh and continued
32k accuracies agree) and P7 (each model's 32k accuracy on the set it keeps at 8k with the seed-0 filter, scored with
fresh attempts, is within 3 points of the continued-attempt value), and P8 (Olmo-3.1-32B-Instruct's H1 difference,
reported without a predicted direction; Appendix~\ref{app:olmo32}). The second extended the seed-1 run to all seven
models under P9--P11 (P10 and P11 extend P6 and P7 to every model and to fresh filters). After those runs, an external review found that the seed-1 attempts were not independent of the main ones: vLLM gives sample $i$ of a request with
seed $s$ the stream of seed $s+i$, so seed-1 attempt $i$ shares its random stream with seed-0 attempt $i+1$. The third
addendum therefore reran all seven models with seed 100 (streams 100--115, disjoint from the seed-0 and seed-1 streams) and eight
attempts of Olmo-3.1-32B-Instruct with seed 100 (streams 100--107), applying P7 and P9--P11 word for word to the new
attempts; the seed-1 runs were reclassified as a check of nondeterminism only. The third addendum
(\texttt{decoding\_plan\_addendum3.md}) was hashed at 21:05 UTC on 22 November 2026, and the seed-100 runs started at
about 21:09 UTC. When it was written, the predictions' outcome on the dependent seed-1 attempts was known: P7, P10 and
P11 held (32k accuracies within 0.5 points, $r \ge 0.970$; own kept-set differences $-1.5$ to $+1.6$ points), and P9
held except for its strict reading at 32k, where R1-Distill-Qwen-7B's H1 interval included zero (2.2 points
[$-0.1$, 4.6], against [0.2, 4.7] on the seed-0 attempts). The seed-100 test was therefore not blind to how close
these thresholds had come on related data. All replication results in this paper use the seed-100 attempts.

\paragraph{Results.} Fresh and continued 32k accuracies differ by at most 0.5 points per model, with per-problem
solve rates correlating at 0.956--0.972 (P10 predicted at most 1.5 points and $r \ge 0.9$); fresh 8k accuracies differ
from the seed-0 ones by at most 0.6 points, with correlations of 0.959--0.978. Each model's 32k accuracy on the set it
keeps at 8k, with filter and scoring both on fresh attempts, is within 1.5 points of the continued-attempt value for
every model (P11 predicted within 3 points for the five models with at least 10\% of attempts truncated at 8k); the
largest difference, for Olmo-3-7B-Instruct, is $-1.5$ points [$-2.7$, $-0.2$], a detectable difference within the
predicted margin, and the others are within 0.4 points (R1-Distill-Qwen-7B: 0.0 [$-1.7$, 1.7], 10,000 resamples). P7
held: $+0.1$ points [$-0.8$, 1.0] for R1-Distill-Qwen-1.5B and $-0.5$ [$-1.7$, 0.8] for R1-Distill-Qwen-7B (paired
bootstrap, 10,000 resamples). The H1 intervals that decide the strict reading of P9 use 10,000 resamples. P9's H1 clause covers the filter models whose seed-0 interval excluded zero (six at 8k, seven at 32k), and their
new intervals exclude zero too (smallest differences 2.7 points [1.2, 4.3] at 8k and 3.9 [1.7, 6.3] at 32k, 10,000
resamples); for Qwen3-4B-Instruct-2507 at 8k, whose seed-0 interval included zero, the difference is 1.4 points
[$-0.9$, 3.9]. Beyond the
predictions, the strength-matched contrast of Section~\ref{sec:h1} puts an equally strong held-out model 3.5--20.1
points above the filter model's own residual accuracy (hinge or Rasch reference), every interval above zero; the
family coefficient is 3.0 points at 8k and 2.5 at 32k, with jackknife standard errors over models of 4.1 and 3.4; and
held-out models solve 1.26--1.63 times as much of a set kept at 8k when scored at 32k (seed 0: 1.26--1.67).

\paragraph{Seed-to-seed baseline.} The replication gives the seed-to-seed baseline for the decoding check of
Section~\ref{sec:decoding}: at 8k, per-problem solve rates correlate at 0.959--0.978 between seeds and at 0.932--0.978
between decoding settings, so the recommended settings change which problems a model solves about as much as a new
seed does, slightly more only for Qwen2.5-1.5B-Instruct (0.93 against 0.96).

\paragraph{The seed-1 rerun as a nondeterminism check.} Among pairs of a seed-1 and a seed-0 attempt that share a
random stream, where the seed-0 attempt finished within 8,192 tokens (so that a deterministic engine would reproduce
it), 4.8--90.7\% have identical text depending on the model (at least 78\% for the Qwen2.5 models and
R1-Distill-Qwen-1.5B, 4.8\% for R1-Distill-Qwen-7B), against at most 0.4\% for pairs that do not share a stream. Batched
GPU inference therefore reproduces a sampled attempt only partly even with the same random stream, which is why we treat
a shared seed as dependence, not as identity.

\paragraph{Shared streams across models.} Every model's attempt $i$ uses the random stream of seed $i$, so attempts of
different models at the same index could be coupled, which would bias the products of per-model estimates that
multi-model filters use. Two models' attempts at the same index fail together no more often than at different indices
of the same problem: the excess is $+0.014$ points [$-0.014$, 0.040] at 8k and $+0.013$ [$-0.016$, 0.041] at 32k, pooled
over the 21 pairs of models (per pair at most 0.15 points in either direction). Recomputing the mean held-out residual
accuracy of two-model and single-model filters on index-disjoint attempt blocks (filter models and held-out model on
different attempts) instead of aligned ones changes it by at most 0.5 points, within what using different attempts
alone produces. We therefore treat attempts as independent across models given the problem, an assumption these
checks support but cannot prove.

\section{Additional design comparisons}
\label{app:design}

\paragraph{Full-sample equal-yield comparison.} To compare filters at the same yield
without selecting on the evaluated model, we take each model in turn as the held-out model $h$; for each target share
of the pool, we choose the filter (from the other six models, with 1--15 attempts per filter model, the same number for
each model of a multi-model filter) whose kept set
is hardest for the remaining held-out models (those outside both the filter and $h$) and keeps at least that share
(a minimum-yield comparison),
and then score it on $h$
(Table~\ref{tab:yield}). At an equal kept-set size, the best two-model filter is not reliably better than the best
single-model filter at any target: differences (two-model minus single-model held-out accuracy, so positive values
favor the single model) range from $-0.7$ to $+1.7$ points, with every 95\% interval including
zero and lying within $-2.8$ and $+3.3$ points, so these intervals allow a second filter model to lower held-out accuracy by up to 2.8 points or to raise it by up to
3.3. Because filters must keep at least the target share, the selected filters can keep somewhat more
than it, which matters only at the smallest target (two-model filters keep 17.3\% against 15.6\% at the 15\%
target). Allowing any split of 1--15 attempts between the two filter models matches the kept shares (15.5\% and
15.6\%) and gives differences from $-0.7$ to $+1.2$ points, every interval including zero. These percentile intervals are not reliable for a filter selected as a minimum over many candidates
(a nondifferentiable functional \citep{fang2019inference}; related to inference on winners \citep{andrews2024winners}; the
bootstrap can fail at a boundary \citep{andrews2000inconsistency}), and in simulation selection pulls the estimate toward zero and the intervals
miscover (Appendix~\ref{app:sim}); choosing among filters on the outcomes of the other held-out models is a form of
adaptive data analysis \citep{dwork2015reusable}, and evaluating a procedure tuned on the same data is biased unless the tuning is nested inside the evaluation \citep{cawley2010overfitting}, as the split-sample procedure of Section~\ref{sec:h2} does. What these comparisons evaluate is this selection procedure (the
best filter of each kind, chosen on the other held-out models, so each held-out model gets its own filter: a
leave-one-model-out evaluation of the procedure, not of one filter a builder would deploy), not the effect of adding a
model to a fixed filter,
which the fixed-rule comparisons of Table~\ref{tab:split} and Section~\ref{sec:robust} address. Section~\ref{sec:h2} therefore rests the conclusion on a split-sample procedure.

\begin{table}[t]
\centering
\small
\begin{tabular}{lcccccc}
\toprule
Kept share at least & 15\% & 20\% & 25\% & 30\% & 35\% & 40\% \\
\midrule
1-model filter & 8.0 & 13.4 & 14.5 & 16.9 & 19.8 & 23.3 \\
2-model filter & 9.7 & 12.7 & 14.9 & 18.2 & 21.2 & 24.5 \\
3-model filter & 8.6 & 11.4 & 15.0 & 18.2 & 22.3 & 37.1$^*$ \\
\midrule
2 minus 1 & $+1.7$ & $-0.7$ & $+0.4$ & $+1.3$ & $+1.4$ & $+1.2$ \\
\quad 95\% interval & [$-1.0$, 2.3] & [$-2.8$, 1.9] & [$-2.3$, 2.9] & [$-1.9$, 2.4] & [$-1.9$, 3.3] & [$-0.4$, 2.6] \\
\bottomrule
\end{tabular}
\caption{Equal-yield comparison: held-out residual accuracy (\%) of the filter chosen, among filters with 1, 2 or 3
models and 1--15 attempts per filter model (the same for each model of a filter), as the hardest for the other
held-out models while keeping at least the
given share of the pool; averaged over the seven choices of held-out model. ``2 minus 1'' is the two-model minus the
single-model value, so positive values mean the two-model filter leaves higher held-out accuracy. Intervals: paired bootstrap over problems
(1,000 resamples, filter choice repeated in each); because the filters are chosen and scored on the same problems,
these intervals can sit off-center (at 15\%, $+1.7$ lies near the top of [$-1.0$, 2.3], and the two filters keep 17.3\%
and 15.6\%), so the split-sample comparison of Section~\ref{sec:h2} is the primary one. $^*$Only 4 of the 7 held-out models have a
three-model filter that keeps 40\%; the single-model value on those four is 33.4.}
\label{tab:yield}
\end{table}

\paragraph{The earlier mixture reference.} An earlier version mixed only the six chosen single-model filters, about five
share points apart; that reference extrapolated, with a negative mixture probability, in up to 38\% of cases at 15\%
and up to 47\% at 40\%, and its values (Table~\ref{tab:matched}, ``six-target'') differ from the fine-grid ones by up to
0.7 points.

\paragraph{Three-model filters.} Where every held-out model has a three-model filter of the target size (kept shares up to 35\%), the best three-model
filter is not reliably better than the best single-model filter either (differences of $-2.0$ to $+2.4$ points, every
interval including zero; at 40\%, where only four held-out models have one, it leaves held-out accuracy 3.7 points higher [0.3, 4.1], a
point estimate at the top of its interval, a sign that this percentile interval for a selected filter is unreliable; at
32k, up to 20\%, it leaves it 2.7 and 2.8 points lower, intervals including zero).

\paragraph{Equal-share comparison of the strongest models, earlier version.} An earlier version chose each model's number of attempts to bring its share
closest to targets of 15, 20 and 25\% (re-chosen in each of 1,000 resamples, which makes the statistic
discontinuous). It gave the same 2.8 points [1.0, 4.5] for Olmo-3-7B-Instruct with seven attempts against
Qwen3-4B-Instruct-2507 with three (8k, 15\% target), intervals including zero in the other six comparisons whose
shares fell within about one point of each other, and, where the shares differed by 1.4--5.3 points, three intervals
excluding zero, each favoring the filter that keeps fewer problems, which again points to selectivity.

\paragraph{Smaller sets and computational cost.} Two further checks look at smaller sets and at computational cost. With our 16 stored attempts, a single-model filter cannot keep fewer problems than those its model never solved
(Qwen3-4B-Instruct-2507 never solved 9.3\% of the pool at 8k, and keeps 9.5\% with 15 failed attempts; more attempts
could lower this), and near that limit a second model helps: with the strongest of the other
models as the filter, adding the second strongest and matching the kept share at about 10\% lowers held-out accuracy
by 3.0 points [1.5, 4.5] (3.1 [$-0.2$, 4.3] at 32k), and using all six other models by 3.4 points [1.6, 5.5]; when Qwen3-4B-Instruct-2507 is held out, the strongest remaining model as the single filter cannot get below a 12.1\% share, and over the six
held-out models whose filters match in size (within 0.25 points) the second model lowers held-out accuracy by 2.7 points; at 15\% it lowers it by only 1.2 points
[$-0.1$, 2.9]. These small-set targets were added after the
equal-size comparisons above, so this result is exploratory, and near the limit the single-model kept set consists of
problems its model solves at most once in 16 attempts: problems no model solves make up 43--52\% of the kept weight of
these 10\% sets at 8k (27--32\% at 32k), and 43--70\% of the 5\% sets (up to 98\% with all six other models). Without them (1,017 problems at 8k), a single model can keep as little as 4.5\%
of the pool, and adding the second strongest model lowers held-out accuracy by 2.0 points [0.4, 4.1] at a 10\% share
and 5.7 [3.0, 8.8] at 5\% (at 32k, without 34 problems: 2.8 [0.05, 4.6] and 5.1 [2.0, 8.5]), so the reduction near the smallest set one model can produce does not come from those problems. Measured in generated tokens (a proxy for computational cost, not equal compute) rather than attempts, which matters because a long-reasoning attempt uses up to eight times as many tokens as a Qwen2.5-7B-Instruct attempt
(mean 783 to 6,304 tokens per attempt at 8k), splitting still lowers held-out accuracy: by 3.2 points [2.8, 3.7] among
the comparisons that can be matched in tokens (5.0 [4.4, 5.7] at 32k), and by 6.0 [5.4, 6.5] (8.3 [7.6, 9.0]) when the
single-model filters that would need more than 15 attempts are capped at 15 instead of dropped (the capped filters then use fewer tokens, which favors splitting), again mainly
by keeping fewer problems. These counts include every planned attempt. A filter that stops generating for a problem at its first success generates 26--87\% of these tokens (two-model filters, run in the order that generates fewer tokens, 26--61\%; hard problems have longer attempts, so each attempt is counted at its own length). Matched to the two-model filter's early-stopped tokens
by the nearest number of attempts, a single-model filter uses 0.45--1.12 times as many (0.33--1.07 at 32k), so we keep
only the comparisons matched within 5\% (26 of 42 at 8k, 25 at 32k): among them splitting lowers held-out accuracy by
5.0 points [4.4, 5.6] (7.2 [6.4, 7.9] at 32k; 500 resamples, comparisons fixed).

\section{Robustness checks}
\label{app:robust}

\paragraph{Truncation.} With an 8,192-token budget, many failures are attempts that ran out of tokens: on its own
kept set (weighting each problem by its keep weight and counting all 16 attempts), 77--93\% of the attempts of
R1-Distill-Qwen-1.5B and -7B and Qwen3-1.7B hit the token budget, 44--49\% for
Qwen3-4B-Instruct-2507 and Olmo-3-7B-Instruct, and 1--6\% for the Qwen2.5 models. In a check that counts only finished
wrong attempts as failures, truncated attempts are dropped from the filter models' attempts (and from the filter
model's own scoring), held-out models are scored as before, and a problem on which the filter model has fewer than four
finished attempts cannot be judged and leaves that filter's pool. This removes many problems for the long-reasoning
models (40\% of the pool for Qwen3-1.7B, 26\% and 17\% for the R1-Distill models, carrying 69--89\% of their original
kept-set weight), so each filter is scored on its own, easier subset. On these subsets H1 still holds for all seven
filter models, splitting the attempts lowers held-out accuracy by 8.2 points (H2), and a hinge persists (flat at
10.8\%, slope 1.00, leave-one-model-out error 4.7 points), with a higher floor: held-out models weaker than the filter
model score 2.4--20.2\%. Because of the changed pools this check is weak; Section~\ref{sec:budget} removes most
truncation instead, by raising the token budget, with the full pool.

\paragraph{Problems no model solves.} 56 problems (5.2\%) are never solved by any of the seven models in 16 attempts
at 8k: 0.6\% of MATH-500, 20--27\% of AIME and 5.7\% of DAPO. They make up 8.6--38.5\% of the single-model kept sets
(38.5\% for Qwen3-4B-Instruct-2507, the strongest filter model) and 43--52\% of the 10\% sets of
Section~\ref{sec:h2}. We checked all 56 answer keys: 48 with one runnable check per problem that computes the answer from the problem
statement, then rerun by us; two by a short exact derivation recorded in the audit notes; and six AIME 2025 keys against
MathArena's independent copy of the answers (all 30 AIME 2025 keys agree with it). Every verdict other than a correct key was checked against the problem statement (no
second independent method was applied). Judged by what the code itself verifies, 30 of the 48 checks compute the
asked quantity exactly (exact arithmetic, symbolic algebra or exhaustive enumeration of a finite space), three evaluate
a uniquely determined quantity in floating point, and 15 only corroborate it (a finite search over an infinite domain,
a structure law or bound checked on small cases, a numerical scan or optimum, a figure reading, a dynamic program with
an assumed value cap, or a bound stated in a comment but not checked by the code); among the 40 correct keys checked
by code or derivation the split is 29 exact (one a derivation), three numerical and eight corroborated. 46 keys are correct by these checks (eight only corroborated). Four DAPO keys
are wrong by our checks (the answers our checks give are 2015 for a key of 0, 5 for 2, 147556443853 for 3980000000000, and 2414 for 2141, the
last a transposition; a few attempts gave the correct answer to each of the last two; for these two the checks attain
the value by a construction but only state the matching upper bound, though by our checks both keys are wrong whichever bound is used, the first
exceeding a trivial bound and the second beaten by the construction), and four DAPO problems have no
single integer answer as stated (two have non-integer answers, one of whose keys matches an integer conversion the
statement does not ask for; one admits infinitely many answers; one leaves a parameter undefined), and two keys match the natural reading of a
statement that admits other integers (an answer $a+b$ for $M = a^b$, where $4^{255} = 2^{510} = 8^{170}$; and a
statement with a typo in an exponent and a counting convention for an integer component). A consensus screen
(at least three models agreeing on another answer given in at least half of all parsed answers) flagged eight of the
56, of which five have correct keys, and missed three of the four wrong keys, so it is weak evidence in both
directions; the looser rule used for the second group below (another answer given by at least three models and at
least ten times) flags 26, eight of them invalid, and misses two invalid problems. By these checks, ten of these 56 problems are invalid or ambiguous. A further problem lies outside both audited groups: MATH-500's key ``$-2,1$'' is a correct pair of solutions, but our integer parser admits it as $-21$ (eight attempts matched it by writing ``$-2,1$''), so problems invalid for our integer pool also exist among those solved more often. The parser strips commas from model
answers too, and in the main 8k runs these eight are the only correct attempts whose boxed answer has a comma other
than a thousands separator.

Problems that models solve only rarely carry almost as much of the kept sets' weight (those solved by 1--5 of the 112
attempts make up 8.2--29.4\% of the single-model kept sets, 29.4\% for the strongest filter model, which with the
problems no model solves is 68\% of its kept set), and a wrong key there can be matched by chance, so we
audited the 56 keys of problems solved by 1--5 of the 112 attempts at 8k in the same way (55 runnable checks; the
remaining problem depends on a figure missing from its text). 45 keys are correct by these checks (by the same standard, 32 computed
exactly, two numerically, and eleven only corroborated: a figure reading, a numerical optimum, an upper bound taken from
the published olympiad solution, checks on small analogs or a finite range, and bounds or lemmas stated but not
checked by the code). Three of these keys read DAPO's conversion phrasing, which states the form of the original answer and asks for a sum of its parameters (such as $m+n$; about 70--80 of the pool's 700 DAPO problems, depending on the search pattern), as the reduced form, the reading under which the keys
were written but which the statement does not force (for $\frac{\sqrt{m}}{n} = \frac{\sqrt{3}}{3}$, also $\frac{\sqrt{12}}{6}$); we count such keys as correct because the reduced form is the convention of the whole conversion rather than a reading of one statement (unlike the distinct-indices key below, which we count as ambiguous); treating them as ambiguous too (25 problems in all) and dropping them as well moves any
residual accuracy by at most 0.4 points. Two DAPO keys are
wrong by our checks (an index sum of $-3$ with a key of 3, and 1598 for a key of 1458; no attempt gave $-3$, and one at 8k
gave 1598), eight problems have no single integer answer as stated (five depend on a figure or image missing from the
text, though their keys match the source figures; two have non-integer answers; one has a premise no function
satisfies, with the key matching the intended answer), and one key needs a reading of the statement that it does not
force (distinct indices). In 25 of these 56 problems another answer is given by at least three models and at least ten
times; eight of the 25 are invalid, and three invalid problems were not among them (the stricter rule of the first
group flags eight, four of them invalid, and misses seven). In all, by our checks, 22 problems are invalid or ambiguous for our integer-answer pool (2.1\% of the pool, including the ``$-2,1$'' problem, invalid only under our parser; a lower bound, since only the 112 rarely or never solved problems were fully audited); a string screen of all keys flagged only the ``$-2,1$'' key, and the other 960 keys were not audited. Dropping all 22
leaves H1--H4 and the predictors' errors in place (we reran the split-sample equal-yield comparison and the frontier
forecast on this set, but not the family analyses or those across token budgets): H1 holds on point estimates for all seven filter models at both token budgets
(Qwen3-4B-Instruct-2507 at 8k: 2.0 points [$-0.6$, 4.8]; R1-Distill-Qwen-7B at 32k: 2.8 [0.3, 5.5]; 10,000 resamples), H2 reductions are 6.33 and 8.64 points, H3 holds, H4 gives $\rho = 0.60$ and 0.77,
the hinge error is 4.6 and 3.7 points and the Rasch error 3.0 and 3.0. Because the dropped problems are mostly hard,
the transfer bands rise by up to 2.2 points at 8k (the range of stronger held-out models; at most 1.5 elsewhere) and 2.7 at 32k (the residual-accuracy ranges of pairs up to ten points weaker and within five points; pairs more than ten points weaker: 2.5--10.9\% at both token budgets;
within five points 3.3--11.1 points more at 8k and 8.8--15.8 at 32k), and single residual accuracies move by up to 2.8
and 3.5 points (H1 differences by up to 1.3 and 1.7). The split-sample comparison keeps its pattern (at matched share against the fine-grid mixture reference with any split, at 32k
$-1.7$, $-1.0$, $-0.9$, $-1.3$, $-1.2$ and $+1.7$ points, the last with a percentile interval above zero [0.3, 1.9]; at 8k
$-1.5$ [$-2.1$, $-0.3$] at 20\% and $+0.4$ [0.03, 1.0] at 40\%, the other percentile intervals including zero), and the frontier forecast over-predicts by
4.6 and 7.5 points without the filter model's filtering outcomes and errs by $+0.6$ and $-0.3$ (mean absolute 1.7 and
2.9) with them. Correcting the six wrong keys instead of dropping them changes
any residual accuracy by at most 0.5 points and any H1 difference by at most 0.3 relative to dropping them (H1 for
Qwen3-4B-Instruct-2507 at 8k: 1.8 [$-0.8$, 4.5]; R1-Distill-Qwen-7B at 32k: 2.7 [0.3, 5.4]). Dropping only the
ten problems of the first audit and the ``$-2,1$'' key moves single residual accuracies by up to 1.4 points at 8k and 1.5 at 32k, and
leaves R1-Distill-Qwen-7B's 32k interval just including zero (2.4 [$-0.04$, 5.1]). Dropping the five invalid problems found in an earlier, partial check also left the split-sample equal-yield comparison unchanged (mean
differences over the six targets of $-0.6$ to $+1.2$ points at 8k, against $-0.4$ to $+1.3$ on the full pool with the same
200 halvings and equal attempts).

As a stress test that conditions on the outcomes, dropping every problem that no model solves (56 at 8k, 34 at 32k)
keeps H1 for all seven, H2 (6.4 and 8.5 points) and H3, gives a Rasch error of 3.6 and 3.4 points and a hinge error
of 6.3 points at 8k, leaves the split-sample comparison as before (mean differences of $-0.5$ to $+1.9$ points at 8k
and $-2.3$ to $+2.1$ at 32k, against $-0.4$ to $+1.3$ and $-1.6$ to $+2.4$ on the full pool with the same 200 halvings and equal attempts), and H4 then holds at 8k
too ($\rho = 0.77$, with Olmo-3-7B-Instruct as the best filter). It raises every residual accuracy, since these
problems count as failures for every model: at 8k the filter models' own residual accuracy becomes 4.4--10.1\%, the
pairs more than ten points weaker score 2.7--15.3\% (mean 8.0\%), those up to ten points weaker again 1.2--3.2 times
the filter model's own, and models within five points 3.7--12.1 points more (10.2--17.7 at 32k). The strongest
filter model's H1 difference becomes 2.7 points [$-1.1$, 6.5] at 8k and 7.0 [3.2, 10.8] at 32k (10,000 resamples), as
on the full pool an interval including zero at 8k only, and the second model's reduction near the smallest set persists
(Section~\ref{sec:h2}).

\paragraph{Parsing.} Format failures (a finished attempt without a boxed integer) are 17\% of Qwen2.5-1.5B-Instruct's failed attempts and at most 11\% for the other models at 8k (10--19\% for every model at 32k, where truncations fall to 0--15\% of failed attempts); the other failures are mostly truncations or wrong integers. With
lenient parsing of boxed answers (Section~\ref{sec:setup}), H1 still holds for all seven filter models and H4's
Spearman correlation rises from 0.60 to 0.71, just above its threshold. A more lenient fallback that takes the last
integer of a finished attempt without a boxed one (which can also admit numbers that are not the answer) turns 9--162
attempts per model correct at 8k (36--194 at 32k); H1 then holds for six of seven at 8k, the exception being Qwen3-4B-Instruct-2507 ($-0.5$
points), already the smallest difference, and for all seven at 32k, and H4 gives $\rho = 0.54$ at 8k and 1.00 at 32k.
Some strongest-filter neighbor contrasts (Section~\ref{sec:h1}) also depend on parsing: rescoring every model's finished attempts leniently (or with the last-integer fallback) credits R1-Distill-Qwen-7B with more solved problems, which shrinks its 32k kept set (from 12.3\% to 11.6\% of the pool, 11.4\% with the fallback) and removes problems the other models solve, so Qwen3-1.7B's advantage over it falls from 7.2 to 2.0 points [$-0.4$, 4.9] (2.4 [$-0.1$, 5.4]) and Olmo-3-7B-Instruct's from 4.6 to 3.0 (3.8), while R1-Distill-Qwen-7B's own accuracy on the set moves only from 8.8\% to 9.2\% (9.5\%); the other contrasts that stay within five points move by at most 2.5 points (Olmo-3.1-32B-Instruct's exception is 2.6, against 2.4), and which pairs fall within five points changes. H1 for the strongest filter model, H4 and these contrasts are therefore sensitive to answer parsing; we keep the strict result as primary.

\paragraph{Choice of models.} Dropping each model in turn, the H2 reduction ranges from 5.4 to 7.2 points and
the hinge's leave-one-model-out error from 3.3 to 4.9 points. The knot is the least stable quantity: it lies 8 points
below the filter model's accuracy with all seven models, and between 2 (without Qwen2.5-1.5B-Instruct, the weakest
model) and 9 points when one model is dropped (profile range 3--11 points; at 32k, 14 points, and
10--15 when one model is dropped). The Rasch model's error stays below the hinge's whichever model is dropped (by 0.7--1.7
points).

\paragraph{Equal-yield selection.} The full-sample equal-yield intervals of Appendix~\ref{app:design} are
approximate: the selected filter is a minimum over many candidates, for which percentile bootstrap intervals can be
unreliable \citep{andrews2000inconsistency,fang2019inference}, and in a simulation calibrated to our data the selected-filter
difference is pulled toward zero (Appendix~\ref{app:sim}). Two checks address this. Choosing each filter on a random
half of the problems and scoring it on the other half removes any advantage the selected filter borrows from noise in
the problems it is scored on. Averaged over 1,000 halvings, the unmatched differences at 8k are $-0.5$ to $+1.2$ points
with equal attempts per filter model and $-1.5$ to $+0.5$ with any split. We bootstrap the whole procedure with 1,000
resamples of problems, every copy of a resampled problem kept on one side, each averaging 200 halvings (the halvings
then contribute 2--12\% of the replicate variance, so no correction is needed; an earlier version with 4--20 halvings
per replicate had wider intervals and needed one), and report percentile intervals, with basic intervals and
simultaneous max-$|t|$ intervals over the six targets computed as checks. Unmatched, at 8k every percentile interval
includes zero except at 40\% with equal attempts (the two-model filter leaves held-out accuracy 1.2 points higher [0.7, 2.0]) and at 20\% with any
split (1.5 lower [0.1, 2.7]); matched against the fine-grid reference (Section~\ref{sec:h2}), every interval at 8k includes zero, with either
allocation. Bootstrap replicate
means differ from the point estimates by up to 0.9 points (at 32k and 30\% with equal attempts, $+0.5$ against $+1.3$),
the selection-induced shift of Appendix~\ref{app:sim}; the simulation there shows that the percentile intervals
nonetheless cover the procedure's own target at close to the nominal rate, whereas basic intervals, which re-center
on the point estimate, do not.

\paragraph{Matched comparison at 32k.} At an equal kept-set size, in the full-sample comparison two-model filters leave held-out accuracy up to 2.5 points lower (2.7 with
three models), with one of twelve intervals excluding zero. In the split-sample procedure at matched scoring-half
share (Table~\ref{tab:matched}), the chosen two-model filter leaves held-out accuracy 1.4--1.5 points lower at 15\% and 20\%
with either allocation, lower for every held-out model at both targets ($-0.5$ to $-2.4$ points), 0.6--1.5 points lower
at 25--35\% (at 25\% the three strongest held-out models, Qwen3-4B-Instruct-2507, R1-Distill-Qwen-7B and
Olmo-3-7B-Instruct, favor the single-model mixture by 0.1--2.3 points, and the average is carried by the weaker ones),
and 1.0--1.4 points higher at 40\%, with intervals including zero. At 40\% about five held-out models contribute on
average, Qwen2.5-1.5B-Instruct never and Qwen2.5-7B-Instruct rarely, and weighting the contributing models equally gives
$+0.8$ and $+0.5$ (at 35\%, $-1.3$ and $-1.1$). Simultaneous intervals over the six targets, with critical values calibrated in simulation (3.76 with
any split and 3.20 with equal attempts, against bootstrap max-$|t|$ values near 2.7, which jointly cover only
77--89\%), exclude zero at 20\% and 35\% with any split and at 15\% (only just), 20\%, 30\% and 35\% with equal
attempts. At 8k the per-model signs are mixed (at 20\% most held-out models are negative, the count depending on the halvings), and the paired
32k$-$8k differences include zero at five of six targets with any split and at three of six with equal attempts. Unmatched, the differences at 25--35\% are larger (up to 2.7
points at 35\%, where the two-model filter keeps 35.5\% of the scoring half against 37.9\%), so part of the apparent reduction there is the smaller set. The pattern repeats on the replication's new attempts ($-1.4$, $-1.1$, $-0.8$, $-0.8$, $-1.8$
and $+1.5$ points at the six targets, any split), which tests attempt noise but reuses the problems, and on the audited
pool ($-1.7$, $-1.0$, $-0.9$, $-1.3$, $-1.2$ and $+1.7$). In this exploratory comparison of selection procedures under a
minimum yield, the chosen two-model filter therefore lowered held-out accuracy at 32k by about 1.5 points for small kept
sets (15--20\% of the pool) and by 0.6--1.5 points on average at 25--35\%, and raised it at 40\% on part of the held-out
models; at 8k the differences were within noise.

\paragraph{Design and checks at 32k.} At a total of eight
failed attempts, two filter models keep 13\% of the pool and one keeps 21\%. At an equal kept-set size, the best
two-model filter is again not reliably better than the best single-model filter in the full-sample comparison: for kept shares of 15--40\% the
differences are at most 2.5 points in either direction, with intervals (1,000 resamples) including zero and lying within
3.7 points in favor of the two-model filter and 5.0 against it (at 35\% and 40\%, a two-model filter of that size exists for six and five of the seven held-out
models, and each difference is averaged over those). With any split of attempts between the two filter models, the
two-model filter is slightly better at five of the six targets (by 0.7--2.1 points), reliably so only at 35\% (2.0
points [1.1, 4.2]). The split-sample procedure of Section~\ref{sec:h2} gives unmatched two-model minus single-model differences of
$-1.5$, $-1.6$, $-1.4$, $-0.7$, $-2.7$ and $+1.1$ points at the six targets with any split (percentile intervals
excluding zero at the first five) and $-1.2$, $-1.2$, $-1.0$, $+1.3$, $-1.6$ and $+2.2$ with equal attempts. On the
scoring half, the selected filters keep the same share at 15\% and 20\%, but with any split the two-model filters keep
0.8--2.4 points less at 25--35\% (35.5\% against 37.9\% at 35\%), and with equal attempts the shares differ by up to
2.2 points (at 30\%, where the two-model filter keeps more and leaves held-out accuracy higher). At matched share the differences are those of Table~\ref{tab:matched}; on the replication's new attempts (fine-grid
reference, any split) they are $-1.4$, $-1.1$, $-0.8$, $-0.8$, $-1.8$ and $+1.5$, and on the audited pool $-1.7$, $-1.0$,
$-0.9$, $-1.3$, $-1.2$ and $+1.7$. At 8k the replication's matched differences are $-1.2$ to $+0.3$, every percentile
interval including zero.
Counting only finished
wrong attempts as failures changes little (an H2 reduction of 8.6 points; hinge error 3.5). The 34 problems (3.2\%)
that no model solves at 32k do not drive the results: without them H1 holds for all seven and the hinge persists.
Dropping each model in turn, the H2 reduction ranges from 7.3 to 9.7 points and the hinge error from 2.6 to 4.1, and the
Rasch error is never above the hinge's (equal without Qwen2.5-1.5B-Instruct). By
source, H1 holds for all seven filter models on MATH-500 and DAPO and for five on the 60 AIME problems, as at 8k.

\paragraph{Rasch predictor.} The error is 2.6--3.6 points for ridge penalties from 0.005 to 0.5 (fixed at 0.05
before this sweep) and 5.9 at 2.0. The standard Rasch fit is converged (in a check of 12 pairs, ten times more iterations change no prediction
by more than 0.05 points; the frontier-configuration fits, on two to six models, converge more slowly and are iterated to convergence), and estimating a Gaussian prior on the difficulties from the data instead of fixing the
penalty gives 2.9 points. The held-out model's accuracy enters both predictors and is computed on a pool that includes
its kept set; setting $\theta_h$ from a random half of the problems and predicting on the other half raises the error
only to 3.0 points (hinge: 4.1), and setting it from MATH-500 alone to predict on AIME and DAPO gives 3.3 points. Two
item-level baselines do worse: the kept-set accuracy of the model nearest in strength, rescaled by the accuracy ratio
(3.8 points), and the other models' mean solve rates on the kept set, rescaled (7.5).

\paragraph{Strongest-filter neighbors.} At 8k none of the three strongest of the seven has a neighbor
within five points. At 32k, Qwen3-4B-Instruct-2507, the strongest of the seven, leaves R1-Distill-Qwen-7B 9.5 points
[5.8, 13.6] more, and R1-Distill-Qwen-7B, the second strongest, leaves its three neighbors 4.6, 7.2 and 10.9 points
more. With the eighth model, Qwen3-4B-Instruct-2507 leaves Olmo-3.1-32B-Instruct 9.1 points [5.5, 13.1] more at 8k and
21.6 [16.8, 26.4] more at 32k, where Olmo-3.1-32B-Instruct is 1.9 points stronger, and Olmo-3.1-32B-Instruct, the
second strongest at 8k, leaves its two neighbors 5.0 and 13.6 points more. Eight of the nine intervals lie above zero
(4.6--21.6 points), though the largest values come from neighbors stronger than the filter model (21.6, 13.6 and
10.9 points, for gaps of $+1.9$, $+5.0$ and $+3.8$); for neighbors up to five points weaker the values are 4.6, 5.0,
7.2, 9.1 and 9.5 points, and the exception is also a weaker neighbor. The nine come from four analyses that share
data (two pairs appear at both token budgets), so they are not independent. The exception is the strongest model of all: at 32k the one model within five points of
Olmo-3.1-32B-Instruct scores only 2.4 points [$-0.8$, 6.2] more on its kept set (4.0 [$-0.5$, 8.8] when every model's
attempts are fresh; Appendix~\ref{app:olmo32}). The cut is also
knife-edge at both ends (Olmo-3-7B-Instruct and R1-Distill-Qwen-7B differ by 5.4 points and are excluded;
Qwen3-4B-Instruct-2507 and Olmo-3.1-32B-Instruct differ by 5.0 and are included, though in 49\% of resamples
Qwen3-4B-Instruct-2507 has no model within five points; 10,000 resamples).

\paragraph{Failure similarity.} Measuring the similarity on a random half of the
problems and the held-out accuracy on the other half (100 halvings), which removes any mechanical link between the
two, gives 1.4 points (bootstrap of the whole procedure, with every copy of a resampled problem kept on one side,
[0.6, 2.1]; 1.4 [0.6, 2.2] at 32k), positive whichever model
is dropped. By the model-level standard applied to family in Section~\ref{sec:h3}, however, the evidence is only suggestive: the estimate is 0.9
jackknife standard errors over models at 8k (1.4 against 1.6), 1.7 at 32k (1.4 against 0.85) and 1.6 with eight models
at 32k (0.98 against 0.60); a second similarity measure we tried, agreement in which problems each model mostly fails
(Cohen's $\kappa$ of the indicators that a model's solve rate is below one half), gives 0.45 standard errors at 8k (2.42 points against 5.36) and 1.3 at 32k (3.87 against 2.97).

\paragraph{Frontier forecast.} The pairs with gaps above 15 points all have one of the four weakest filter models at 8k (accuracy 24--49\%, kept
sets of 34--61\% of the pool) or of the three weakest at 32k (24--59\%), so the roughly two-point forecast error there is shown only on large, moderately hard sets, and the difficulty fit always includes models stronger than the filter model. A
builder of a frontier benchmark has no such models. To emulate that case we refit the difficulties only on the other
models no stronger than the filter model (where there are at least two) and predict every held-out model stronger than
the filter model. With the penalty fixed when the predictor was written, the forecast then overstates their accuracy by 4.8 points on
average at 8k (10 pairs, every one over-predicted; 4.3 for the six with gaps above 15 points) and by 8.0 at 32k (10
pairs, all over-predicted), against errors of 2.7 and 2.9 for the standard fit on the same pairs and 2.5 and 2.8 for
fits on equally many models that include at least one stronger than the filter model (over the nine pairs where
such a fit exists); with eight models the mean over-prediction is 4.2 and 5.5 points (14 and 13 of 15 pairs
over-predicted; mean absolute errors 4.2 and 6.1), against errors of 2.1 and 4.0 for the standard fit on the same pairs,
so there fitting only weaker models adds about two points of error at both token budgets.
Far more than the standard fit (whose mean absolute error on the same pairs is 2.3--5.0 points at 8k and 2.5--5.9 at
32k over penalties of 0.005--0.5), this one depends on the penalty: without stronger models, many kept problems are solved by no
model in the fit, so the penalty sets their difficulty, and the mean over-prediction is 2.7 and 4.9 points at a penalty
of 0.005 (one pair under-predicted at 8k) and 10.5 and 15.8 at 0.5. It also depends on leaving the filter model out of
the fit, which a builder need not do: the builder has the filter model's four filtering outcomes on every candidate,
failures on the kept problems and at least one success on each discarded one. Adding those outcomes to the fit (a
random draw of four attempts per problem defines the kept set and enters the fit, the prediction and the observation
are averaged over the kept problems, and the signed error over 20 draws) removes most of the over-prediction on
average: the mean error becomes $+0.9$ and $+0.5$ points (mean absolute errors 1.5 and 2.2 after averaging over draws,
1.6 and 2.4 over single draws; with eight models $+0.5$ and $-1.4$, mean absolute errors 1.4 and 3.2, or 1.5 and 3.4),
though it still moves with the penalty ($-1.3$ and $-2.9$ at 0.005, $+7.3$ and $+10.1$ at 0.5). These averages mix
over- and under-predictions: with eight models at 32k, all five forecasts for the strongest held-out model,
Olmo-3.1-32B-Instruct, fall short of the observed accuracy, by 1.2--8.8 points (mean 5.1). Adding all 16 of the filter
model's attempts, which a builder would not have, under-predicts on average ($-1.3$ and $-1.9$). Fitted on models no
stronger than the filter model, the Rasch forecast therefore had a mean signed error near zero here when the filter
model's filtering outcomes entered the fit and the penalty was the one fixed when the predictor was written, but under-predicted the
strongest held-out model, and it overstated stronger models' accuracy by 4--8 points when those outcomes were left out;
this is an exploratory check on 10--15 pairs from four or five filter models, its error depends on these choices, the
fits use only two to six models, and it predicts accuracy given a model's
overall accuracy, not when such models will appear.

\paragraph{One draw of filter attempts.} The estimate averages over every choice of filter attempts; a builder draws
one. Replaying 2,000 random draws, the kept share varies by about $\pm1$ point around its expectation (5th--95th
percentile; Qwen3-4B-Instruct-2507: 13.0--14.3\%), the mean held-out accuracy by about $\pm1$ point (6.9--8.7\%
around 7.8\%), the strongest held-out model's by about $\pm2$ points and the filter model's own by about $\pm1.5$; for
the smallest kept set in the equal-yield and eight-model analyses (the best two-model filter with eight models at 32k, about 60 problems), the mean
held-out accuracy ranges over 2.0--4.5\% around 3.2\%. The mean over draws equals the estimate to within 0.1 points.

\paragraph{Filter rule.} Allowing at most one success in eight attempts, instead of requiring every attempt to fail,
keeps H1 for all seven filter models at both token budgets, and at the same kept share gives sets slightly harder than three
failed attempts (held-out accuracy lower by 0--2.2 points). At most one success in four attempts behaves like one or
two failed attempts: H1 fails at 8k for Qwen3-4B-Instruct-2507 ($-4.0$ points [$-6.4$, $-1.5$]) and, with an interval
including zero, Olmo-3-7B-Instruct ($-1.0$ [$-2.4$, 0.6]), and at 32k for R1-Distill-Qwen-7B ($-1.2$ [$-3.3$, 0.8]). What matters is how
many attempts inform the filter.

\paragraph{Rankings.} Kept sets largely preserve the order of the held-out models (Kendall $\tau$ between their overall
and kept-set rankings 0.33--1.00, mean 0.75 at 8k and 0.87 at 32k), but the filter model falls on its own kept set
(Qwen3-4B-Instruct-2507 from first to fifth of seven at 8k), and the weaker models are compressed toward the floor: of
the 35 pairs of held-out models weaker than the filter model, 21 differ beyond their 95\% interval on the kept set (20 with another bootstrap seed),
against 32 on the full pool, partly because the kept sets are smaller.

\paragraph{Problem sources.} H1 holds for all seven filter models on MATH-500 and on DAPO alone, and for five of seven
on AIME (60 problems, on which every filter keeps a very hard set). A hinge fits every source, with floors of 19\%
(MATH-500), 5\% (DAPO) and about 1\% (AIME 2025 and 2026, and AIME 2026 alone); its leave-one-model-out error is
largest on MATH-500 (8.8 points). The floor is therefore a property of the pool: held-out models weaker than the filter
model score 6.7\% on average [5.5, 8.0] on DAPO, 0.9\% on AIME and 20.8\% [12.0, 31.1] on MATH-500, where the kept
sets are small (9--77 problems), and 9.5\% [7.9, 11.0] on the full pool once the problems no model solves are removed
(2.7--18.0\% by pair).

\section{Implementation details}
\label{app:impl}

\paragraph{Pool.} MATH-500 problems are kept when their answer string parses as an integer under the rule below (313
of 500); AIME 2025 and 2026 contribute all 30 problems each. DAPO-Math-17k prompts are stripped of their fixed opening
instruction and closing ``Answer:'' instruction, deduplicated by exact text within the dataset and against the
MATH-500 and AIME problems, shuffled with Python's \texttt{random.Random(1)}, and the first 700 are kept.

\paragraph{Prompt and generation.} The single user message is \texttt{Solve the following problem. Put the final
answer in \textbackslash boxed\{\}.} followed by a blank line and the problem, formatted with the model's chat template
(generation prompt added; Qwen3-1.7B in its default thinking mode). vLLM 0.33.0, bfloat16, maximum model length
9,216 tokens at 8k, one request per problem with 16 samples and a fixed per-request seed (0 in the main runs, 100 in the
replication; vLLM gives sample $i$ the stream of seed $s+i$, so the replication's streams, 100--115, are disjoint from
the main runs' 0--15). Sampling parameters are passed to vLLM explicitly (temperature 0.6, with vLLM's neutral defaults for the rest: no
nucleus or top-k truncation, no repetition penalty), so the models' generation configurations are not applied, except
in the decoding check of Section~\ref{sec:decoding}, which reads them. Continuations to 32k use a separate fixed seed for each attempt ($1{,}000{,}003 + 16i + j$ for attempt $j$ of
problem $i$, so their streams are disjoint from those of every sampled run) and the whole context up to 32,768 tokens. They
start from the re-tokenized 8k text, because sampled token ids were not stored; the re-tokenized length equals the
8,192 sampled tokens for 93--100\% of each model's truncated attempts and is within 1\% of it for at least 99.7\%. All models share the per-attempt seeds; two models solve attempts with the same index together no more often than attempts with
different indices, beyond chance (largest difference 0.15 points; one of the 21 pair intervals excludes zero), so the
shared seeds do not measurably couple outcomes. Sampling from
scratch ran in batches of 50 problems and continuations in chunks of 500 attempts; each batch or chunk was generated
whole on one H100 GPU (two, with tensor parallelism, for Olmo-3.1-32B-Instruct's continuations and replication attempts),
and batches were split across GPUs and machines and resumed after a session ended, with the same settings
throughout. Some runs, including Qwen3-1.7B's and
Olmo-3.1-32B-Instruct's replication attempts (whose compiled two-GPU communication kernel could not be built on the
machine), used vLLM's eager mode, which is meant to change speed, not the sampling distribution, though different kernels can change
logits slightly. GPU sampling is not bitwise
reproducible, so rerunning a batch can give different text; we treat every attempt as a sample from the same
distribution, an approximation that the replication supports in aggregate.

\paragraph{Runs.} One run
(R1-Distill-Qwen-7B) was interrupted and rerun from scratch; no partial output was reused. For the token-budget sensitivity analysis
(Section~\ref{sec:budget}), every attempt that reached the 8,192-token budget was continued, with the same temperature,
until it finished or the context reached 32,768 tokens; generation there was cached in chunks, and runs interrupted
by the end of a GPU session resumed from the last complete chunk with the same settings (Olmo-3.1-32B-Instruct, whose
32k sequences do not fit on one GPU, was continued on two with tensor parallelism).

\paragraph{Parsing.} The answer is the content of the last \verb|\boxed{...}| in a finished attempt; \verb|\text{}|,
\verb|\mathrm{}| and \verb|\textbf{}| wrappers, surrounding dollar signs and spaces, and commas are removed, and the
result must be an optional minus sign followed by digits. The same rule parses the gold answers. The regular
expression that finds the boxes allows one level of braces inside a box, so a box with deeper nesting (such as
\verb|\boxed{\dfrac{50}{1-2^{-98}}}|) is skipped and an earlier box can be taken as the last, and a box that directly
wraps another returns the outer content. Re-parsing the 94,656 finished attempts of the main 8k runs with balanced
braces changes 4 parsed answers and turns two failures into correct answers (no correct answer becomes wrong), which
moves no residual accuracy by more than 0.06 points; in the stored texts of the 32k fresh-attempt runs it changes 20 of
125,930, one becoming correct and four wrong; and in all 117,413 finished attempts of the main 32k runs (the 8k text
joined to its stored continuation where one was run) it changes 18 parsed answers, three becoming correct and four
wrong, which moves no residual accuracy of a single-model filter with four attempts by more than 0.10 points. We report the
results as parsed.

\paragraph{Curves.} With $g$ the gap (held-out minus filter model's overall accuracy) and $y$ the held-out residual
accuracy, the hinge is $y = a + b\max(0, g - c)$, fitted by least squares for each knot $c$ on a grid of gaps from
$-0.2$ to $0.2$ in steps of $0.01$ (a grid of $-0.5$ to $0.5$ gives the same knots at four attempts, and is used for
the knot at one attempt at 32k, where the narrower grid reaches its edge). The
smooth alternatives are a softplus, $y = a + bs\log(1 + e^{(g-c)/s})$; a four-parameter logistic,
$y = a + (b-a)\,\sigma((g-c)/s)$; and a straight line on the logit scale, $y = \sigma(a + bg)$; all fitted by nonlinear
least squares, with leave-one-model-out errors of 3.65, 3.73 and 3.79 points at 8k (3.15, 3.24 and 3.27 at 32k).
Leave-one-model-out error: for each model $m$, the curve is fitted to the pairs in which $m$ is neither the filter nor
the held-out model and scored on the six pairs in which $m$ is the held-out model; the error is the mean absolute
error over the 42 scored pairs (scoring all twelve pairs that involve $m$ gives 4.1, maximum 13.9, for the hinge and
6.9 for the straight line at 8k). The
profile range for the knot is $\{c : (\mathrm{SSE}(c) - \mathrm{SSE}_{\min}) / (\mathrm{SSE}_{\min}/(N-3)) \le
3.84\}$ over the wide grid, with $N = 42$ pairs; it treats the pairs as independent although they share models and
problems, so it is anti-conservative (and the $\chi^2_1$ reference is not exact for a change-point parameter even under independence), and the drop-one-model ranges of Appendix~\ref{app:robust} are the more honest
measure of the knot's uncertainty. After eight failed attempts the profile range is $-2$ to 5 points below the filter
model's accuracy at 8k and 2 to 12 at 32k (drop-one ranges 0 to 2 and 1 to 10). Leave-one-model-out errors differ by predictor: for the curves, every pair
involving the held-out model is removed from the fit before its pairs are predicted; the Rasch model never uses the
held-out model's item-level results (its difficulties come from the other models and its ability from its overall
accuracy), so its error needs no refit.

\paragraph{Curve alternatives.} The hinge shape was chosen after seeing interim results from five of the seven
models (so this is exploratory validation and its leave-one-model-out errors, as well as those of the alternatives below, are optimistic), and smooth convex curves describe the data as well: a softplus, a four-parameter logistic curve in the gap, or a
straight line on the logit scale (two parameters) has a leave-one-model-out error of 3.6--3.8 points. The knot is
therefore weakly identified (a profile range, which treats the 42 pairs as independent and so is too narrow,
spans 3--11 points below the filter model's accuracy, and 10--18 at
32k), and we use the hinge as a description, not as a model. Measuring the gap on a random half of the problems and the
residual accuracy on the other half, so that the gap does not contain the kept set, changes the hinge's
leave-one-model-out error by $+0.05$ points at 8k and $+0.12$ at 32k (200 halvings, against the same fit with both on
one half).

\paragraph{Rasch model.} Fitted by alternating Newton steps (200 iterations) on the penalized log-likelihood of the
binomial counts, with ridge penalty 0.05 on the difficulties and the abilities (we maximize the summed binomial
log-likelihood $- 0.025(\sum_i b_i^2 + \sum_m \theta_m^2)$), and $\theta_h$ found by root-finding.
The empirical-Bayes variant replaces the fixed penalty on the difficulties by a normal prior $b_i \sim
\mathcal{N}(\mu, \tau^2)$ whose mean and variance are re-estimated every five iterations after the first 20 (a Laplace
approximation to EM); on average it gives $\mu = -0.24$ and $\tau = 3.2$, equivalent to a ridge of 0.10. Which models
enter the difficulty fit: for a single-model filter $j$ and held-out model $h$, the five models other than $j$ and
$h$; for a two-model filter, the four models outside the pair and $h$; for the strength-matched contrast of
Section~\ref{sec:h1}, the six models other than $j$, with ability set so that the mean predicted accuracy equals
$j$'s overall accuracy. In every case the prediction averages $\sigma(\theta - b_i)$ over the problems, weighted by the
filter's keep weights $\hat u$. In the frontier forecast with the filter model's filtering outcomes, a random draw of
four of its attempts per problem defines the kept set, and the filter model enters the difficulty fit as one more
model with those four attempts per problem (iterated to convergence); errors are averaged over 20 draws. The two
item-level baselines, for filter $j$ and held-out $h$, are (i) the residual
accuracy on $j$'s kept set of the model $g \ne j, h$ nearest to $h$ in overall accuracy, multiplied by
$\mathrm{acc}_h / \mathrm{acc}_g$, and (ii) the mean per-problem solve rate of the five other models, rescaled to have
mean $\mathrm{acc}_h$, clipped to $[0, 1]$ and averaged with the keep weights.

\paragraph{Design comparisons.} Equal generated-token count: the count of a filter is $\sum_j n_j \bar t_j$ per problem, with $\bar
t_j$ model $j$'s mean generated tokens per attempt over all its attempts (783--6,304 at 8k); each two-model filter with
four attempts per model is compared with the single-model filter of each of its models whose number of attempts,
$\mathrm{round}(T/\bar t_j)$, brings its token count closest to the pair's token count $T$, and the 10 of 42 single-model
comparisons that would need more than 15 attempts are left out, leaving 32. Small sets: for each held-out model, the
filter models are the strongest other model, the two strongest, or all six others, each with the same number of
attempts per model, the largest number that keeps at least the target share; at a 10\% target these keep 10.4\%, 10.1\% and 10.9\% of the pool on average (1,000 paired resamples, the number of attempts re-chosen in each). Rankings: for each pair of held-out models weaker
than the filter model, the difference of their kept-set residual accuracies is tested with a 95\% bootstrap interval
(1,000 resamples of problems), as is the difference of their overall accuracies.

\paragraph{Split-sample selection.} For held-out model $h$, the candidates are every filter on one or two of the other
six models with 1--15 attempts per filter model (90 single-model filters; 225 two-model filters with equal attempts and
3,375 with any split), enumerated in a fixed order (single models, then pairs, in model order, attempts in increasing
order). On the selection half, a candidate's kept share is its expected kept share (the mean of its keep weights) and its
score is the unweighted mean, over the remaining held-out models (those outside the filter and $h$), of their residual
accuracies on its kept set; for each target, the candidate with the lowest score among those keeping at least the target
share is chosen, ties going to the first in that order. On the scoring half, the chosen filters' expected kept shares
and $h$'s residual accuracies are recomputed. For the matched contrast, single-model filters are also chosen on the selection half, by the same rule,
at each target share from 0.10 to 0.50 in steps of 0.01; their (share, accuracy) pairs on the scoring half are sorted by
share, and the reference at the two-model filter's share $q$ is the kept count (share times accuracy) interpolated
linearly between the two pairs that bracket $q$, divided by $q$: the residual accuracy of a randomized mixture of the two
bracketing filters, with probabilities in $[0, 1]$, that keeps share $q$. If $q$ lies outside the range of these shares,
$h$ is left out of that halving's average, and the contrast averages the held-out models available. The earlier
``six-target'' reference does the same with only the six filters chosen at the targets of the comparison, extrapolating
along the end segment by at most 0.01 of share.

\paragraph{Resamples.} Intervals are percentile bootstraps over problems (1,000 resamples unless stated; the strength-matched H1 intervals and the family regression use 2,000, the token-matched H2 interval and the token-budget counterfactual 500, and, for Monte Carlo precision only, the
H1 differences (mean held-out minus own) and differences between token budgets whose interval ends lie near zero use 10,000). They resample problems from the pooled mixture of sources; stratifying by source changes the two intervals we
checked by at most 0.1 points (the strongest filter model's H1 difference and H2, at both token budgets).

\paragraph{Jackknife.} The models were chosen, not sampled from a population, so we treat drop-one ranges and
jackknife standard errors as influence diagnostics rather than calibrated tests. For a quantity $x$ computed with all $M$ models and $x_{(i)}$ with model $i$ dropped from
filters and held-out sets alike, the jackknife standard error is $\{(M-1)/M \sum_i (x_{(i)} - \bar x_{(\cdot)})^2\}^{1/2}$
\citep{shao1995jackknife}, with $\bar x_{(\cdot)}$ the mean of the $x_{(i)}$. With seven or eight models it is itself
imprecise, and we use it only as a rough guide to whether a model-level effect stands out from model-to-model
variation.

\paragraph{Plans.} The analysis plan of the main study was dated but not registered, and has an erratum. It was
written after generation had started on the first model but before any output had been copied off the generation
machine or inspected (only a progress count had been seen): the plan's last modification time before the erratum, as
recorded in the erratum, and the first output chunk's modification time are within seconds of each other, on the
clocks of two different machines, so the timestamps alone cannot order the two, and the claim rests on no output
having been copied or inspected. The plan's first version stated that it was written before any data; the erratum,
added later, corrects this to the account given here. The decoding
plan and its three addenda were each written before the runs they cover and hashed locally (SHA-256, with the time
recorded alongside; the hashes are not externally timestamped): the plan at 22:37 UTC on 18 November 2026, before the decoding runs were launched at 22:40; the first addendum at 22:41, before
its own runs began on 19 November (the time written in its header, 22:45, was approximate); and the second at 22:51 on
19 November, before the runs of the five other models began on 20 November (the second addendum was re-hashed
19 seconds later after correcting the time written in its header from 23:00 to 22:50 UTC). The third addendum, for the
replication, is a separate file, hashed at 21:05:03 UTC on 22 November 2026, before the seed-100 runs
started at about 21:09 UTC (Appendix~\ref{app:rep}). The plan file was extended in
place, and each recorded hash is reproduced exactly by the current file cut before the later addenda (and, for the
third hash, the second addendum's first, with the uncorrected header time), so the current file is consistent with every recorded hash: apart from
that header correction, which was itself re-hashed, no part of the plan differs from what was hashed. The hashes
establish content; the times rest on the local records.

\section{Revisions}
\label{app:revs}

All runs used vLLM 0.33.0 and the following Hugging Face revisions, asserted against the Hub before generation (for
the datasets, the run script checked that the current Hub revision was the one listed and then loaded the current
version; rebuilding the problem list offline from the listed revisions reproduces the stored problem identifiers,
order and keys exactly, and reproducing the runs later requires loading these revisions explicitly):
Qwen2.5-1.5B-Instruct \texttt{989aa79}, Qwen2.5-7B-Instruct \texttt{a09a354}, Qwen3-1.7B \texttt{70d244c},
Qwen3-4B-Instruct-2507 \texttt{cdbee75}, DeepSeek-R1-Distill-Qwen-1.5B \texttt{ad9f0ae},
DeepSeek-R1-Distill-Qwen-7B \texttt{916b56a}, Olmo-3-7B-Instruct \texttt{6e5971d}, Olmo-3.1-32B-Instruct
\texttt{ac0587e}; datasets
\texttt{HuggingFaceH4/MATH-500} (\texttt{6e4ed1a}), \texttt{math-ai/aime25} (\texttt{563bb84}),
\texttt{MathArena/aime\_2026} (\texttt{d61f486}) and \texttt{BytedTsinghua-SIA/DAPO-Math-17k} (\texttt{6587709}),
and, for the answer-key check only, \texttt{MathArena/aime\_2025} (fetched without a pinned revision; Hub revision
\texttt{c94da77} at the time of the check).
Model licenses: Apache-2.0 (Qwen, Olmo) and MIT (R1-Distill, fine-tuned from the Apache-2.0 Qwen2.5-Math). Dataset-card
licenses: \texttt{math-ai/aime25} and DAPO-Math-17k Apache-2.0, \texttt{MathArena/aime\_2026} and
\texttt{MathArena/aime\_2025} CC BY-NC-SA 4.0; the MATH-500 card states none, and MATH,
from which it is drawn, was released under the MIT license. Licenses are as labeled on the dataset cards. The underlying problems come from their original publishers (the Mathematical Association of America for AIME, the original competitions, among them AMC
and AIME, for MATH, and the original sources, collected from the web and competition sites, for DAPO-Math-17k). The Olmo model cards state that the models are intended for research and educational use in accordance with Ai2's Responsible Use Guidelines; we used them only to answer the math problems of this evaluation. All models were run on self-hosted GPUs for inference only; the data were used for research evaluation; and the paper redistributes no complete
problem statement or model output (it quotes only a few answer keys and short excerpts in the answer-key audit).

\section{Use of AI tools}
\label{app:ai}
The author used AI coding and writing assistants to help write the analysis code (including the per-problem answer-key checks), run consistency checks, and draft
and revise the text. The model-evaluation results are computed by that code from the saved model outputs; the answer-key audit also uses
the problem statements and cited answer sources, and the simulation results use the stated synthetic distributions.
The numbers, quotations and references were checked against the corresponding outputs and cited sources.

\end{document}